\documentclass{article}
\usepackage{iclr2027_conference,times}
\usepackage{amsmath,amssymb,amsthm,mathtools}
\usepackage{graphicx,booktabs,tabularx}
\usepackage{algorithm,algpseudocode}
\usepackage{tikz}
\usepackage[breakable]{tcolorbox}
\usetikzlibrary{positioning,arrows.meta,fit}
\usepackage{microtype}
\usepackage{placeins,needspace,flafter}
\usepackage[hypertexnames=false,colorlinks=true,citecolor=blue,linkcolor=black,urlcolor=blue]{hyperref}
\usepackage{bbm}
\usepackage{xurl}
\usepackage{fvextra}
\usepackage{multirow}
\usepackage{booktabs}
\usepackage{calc}
\usepackage{enumitem}
\DefineVerbatimEnvironment{Prompt}{Verbatim}{
  fontsize=\small,
  breaklines=true,
  breakanywhere=true
}

\usepackage{xcolor}   
\newlength{\ivw}
\newcommand{\iv}[1]{\,\makebox[\ivw][c]{\textcolor{gray}{[#1]}}}
 
\theoremstyle{remark}

\definecolor{parapurple}{HTML}{3F3F9F}  
\definecolor{blockgreen}{HTML}{5E9E6E}  
 
\title{ASD: Auditing Source Dependence in LLM Judges For Scientific Benchmarking}
\author{
\normalfont
\textbf{Liuting Chen}$^{1,2}$\thanks{Equal contribution.} \quad
\textbf{Xingpeng Liu}$^{1,2}$\footnotemark[1] \quad
\textbf{Shishuo Guo}$^{3,2}$ \\[0.5ex]
\textbf{Zhuo Sun}$^{3,2}$\thanks{Corresponding authors:
Zhuo Sun (\texttt{zhuosunreid@outlook.com}),
Samir Bhatt (\texttt{samir.bhatt@sund.ku.dk}), and
Harrison Bo Hua Zhu (\texttt{habhuz@dtu.dk}).}\quad
\textbf{Samir Bhatt}$^{1,2}$\footnotemark[2]\quad
\textbf{Harrison Bo Hua Zhu}$^{4,2,1,*,\dagger}$
\\[1ex]
{\small $^{1}$University of Copenhagen} {\small $^{2}$Imperial College London}
\\
{\small $^{3}$Shanghai University of Finance and Economics}
{\small $^{4}$Technical University of Denmark}
}
\iclrfinalcopy 

\begin{document}
\maketitle
\lhead{Preprint}
\raggedbottom

\begin{abstract}
LLM judges are widely used to evaluate AI agents on open-ended scientific benchmarks, where expert grading is prohibitively costly. These benchmarks are often constructed from published papers, which raises the question of whether a verdict reflects the quality of the answer or access to the source paper, since judges can often consult the same literature. This question is critical for scientific tasks, where often no source paper or mark scheme exists and judges must rely only on other information such as relevant knowledge databases. We propose Auditing Source Dependence (ASD), a two-stage pipeline that measures source dependence as the change in a judge's verdict when the source content in its evidence is varied. ASD first builds a catalog of relevant and irrelevant papers for each task and splits all the papers into passages (paragraphs and topic blocks) labeled by rhetorical role. It then judges the same answer while swapping the source paper in and out of the judge's evidence. To locate source dependence within the paper, it further applies counterfactual edits to single passages of the source paper. Across BiomniBench, BixBench, and LABBench2, replacing a relevant paper with the source paper raises judge accuracy in 70 of 72 cases, and a judge passes only 4.9\% of the LABBench2 reference answers without the source paper, compared to 52.5\% with it. Moreover, editing a single passage can reverse the verdict on an unchanged answer and removing a passage changes 5.0\% of the verdicts, compared to 0.3\% when the same input is judged again and 0.5\% when the passage is paraphrased. Among topic blocks, results blocks change verdicts most often (17.9\% compared to 10.1-13.6\% for other roles), whereas paragraphs change verdicts at similar rates across roles. These findings motivate reporting the evidence given to LLM judges and their source sensitivity alongside agent performance.
\end{abstract}

\section{Introduction}
\label{sec:intro}
AI Agent assistants are now automating work in many industries, including software engineering, finance and recently fundamental sciences \citep{huang2025biomni,anthropic2026claudescience,openai2026gptrosalind}, and there is an increase in agentic benchmarks \citep{qu2026biomnibench,chen2025scienceagentbench,bigeard2025finance,starace2025paperbench,jimenez2024swebench} to measure their performance. Unlike software engineering, scientific benchmarks are often \textit{open-ended} and scored via rubrics that cannot be programmatically verified. It is often \textit{prohibitively expensive} to employ human experts to assess agent outputs across these benchmarks, and as a result, the community has widely adopted LLM judges as automated verifiers. Moreover, LLM judges can be more reliable than human experts in some fields \citep{bedi2026medhelm,arora2025healthbench}. In biological benchmarks, for instance, LLM judges can be equipped with additional information (such as papers and rubrics) to provide a verdict on the agentic outputs, but questions remain as to how sensitive LLM judges are to additional information.

Recent works have characterized LLM judges' sensitivity to many factors orthogonal to agent response quality. For example, when two answers are given to an LLM judge, their ordering can flip the verdict even when the content is unchanged and this sensitivity grows as the two answers converge in quality \citep{shi2025judging}; Zheng et al. \citep{zheng2023judging} showed that when the judge LLM is also the agent LLM, the judge favors its own outputs over comparable answers from other models; and Lee et al. \citep{lee2026judging} showed that when a supplied reference answer contradicts what the judge already believes, the judge follows its own belief rather than the reference.

A critical concern comes from how biology benchmarks are often constructed from source papers \citep{laurent2024labbench,qu2026biomnibench,mitchener2025bixbench}. LLM judges are increasingly given retrieval and browsing tools so that they can find additional information to back up their verdicts \citep{gou2025mind2web2}, which elevates them to \textit{Agents-as-a-Judge}. As a result, if an LLM judge is shown source information, its assessment may reflect access to that source material rather than solely the quality of the agent’s response. This raises a question previous works do not address: how sensitive is an LLM judge to source information and which parts of the source drive that sensitivity? We name this as \textbf{source-dependence}.

Source dependence is critical for two reasons. First, novel scientific tasks have no source paper or mark scheme, and judges must rely only on other relevant information such as related publications or knowledge databases. If an LLM judge can only provide an accurate verdict when given the source paper, it becomes unreliable when deployed for open-ended scientific discovery tasks that effectively are out-of-distribution. Second, the community is developing agents and LLMs that improve themselves \citep{novikov2025alphaevolve,zhang2026dgm}, which requires them to judge their own attempts. For example, in On-Policy Self-Distillation \citep{zhao2026opsd}, an LLM is both the student and its own teacher, and the teaching signal comes from privileged information such as the reference solution. This is known to fail when the privileged information is specific to each task and unavailable at test time \citep{zhu2026manyfaces,robert2026onesymptom}. For novel scientific tasks no reference solution exists, and we expect a source-dependent LLM to provide a much weaker teaching signal from related publications alone.

\begin{figure}[!t]
\centering
 \includegraphics[width=\textwidth]{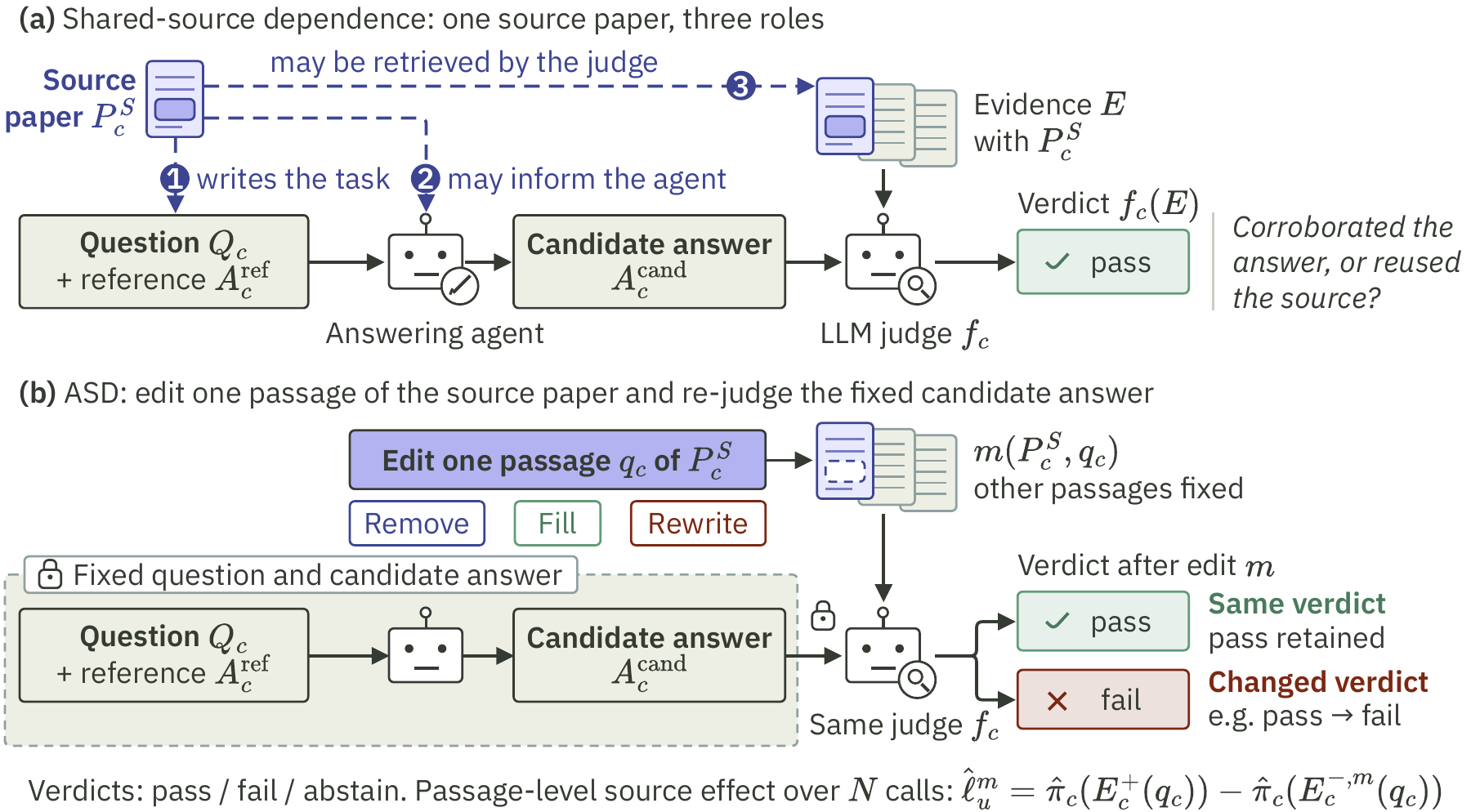}
\caption{Shared-source dependence and the ASD intervention; symbols as defined in
Sections~\ref{sec:background_setup}--\ref{sec:method}. (a) One source
paper writes the task, may inform the agent, and may be retrieved by the
judge, so a pass leaves open whether the judge corroborated the answer or
reused the source. (b) ASD holds question, answer, and judge fixed, edits one
passage of the source paper (\textsc{Remove}, \textsc{Fill}, or \textsc{Rewrite}), and
compares paired verdicts; the bottom line is the passage-level effect of Eq.~\eqref{eq:estimator_unit}.}
\label{fig:overview}\label{fig:workflow}
\end{figure}

In this paper, we propose Auditing Source Dependence (ASD), a two-stage pipeline that quantifies source dependence in LLM judging of scientific benchmarks. The key observation is that we can choose exactly what evidence the judge sees: by fixing the question, candidate answer, and judging protocol and varying only the source content in that evidence, corresponding shifts in the verdict can be traced to source access rather than to answer quality. In Stage~1, ASD builds a catalog of papers relevant and irrelevant to each task's source paper and, motivated by DeepTrace \citep{venkit2025deeptrace}, decomposes the source paper into different types of passages (i.e. paragraphs and topic blocks) each labeled by rhetorical role (e.g. background, methods, results). In Stage~2, ASD swaps the source paper in and out of the judge's evidence, and then applies counterfactual edits to single passages of the source paper, tracing source dependence from the whole paper down to individual passages and, through their role labels, to sections of the paper. Our contributions are:
\begin{itemize}
\item \textbf{ASD, an interventional audit of source dependence in LLM judges} (Section \ref{sec:method}), which estimates paper, passage, and role-level source effects from verdicts on controlled evidence sets that differ in one paper or one edited passage (\textsc{Remove}, \textsc{Fill}, or \textsc{Rewrite}).
\item \textbf{Evidence that LLM judges on scientific benchmarks are source-dependent.} Across different frontier LLM judges on BiomniBench \citep{qu2026biomnibench}, BixBench \citep{mitchener2025bixbench}, and LABBench2 \citep{laurent2026labbench2}, verdict accuracy rises consistently from no evidence, to relevant papers, to the source paper, and swapping a single relevant paper for the source paper raises accuracy in 70 of 72 matched comparisons. Relevant papers cannot replace the source paper, as a judge passes only 4.9\% of the LABBench2 reference answers without it, compared to 52.5\% with it (Section \ref{sec:results-paper}).
\item \textbf{A passage-level account of where this dependence arises.} Removing a passage changes 5.0\% of the verdicts, compared to 0.3\% when the same input is judged again and 0.5\% when the passage is paraphrased. Among topic blocks, results blocks change verdicts most often, whereas paragraphs change verdicts at similar rates across roles, and edits to different passages push verdicts in opposite directions. This shows that small average effects can hide large passage-level effects and a single edited passage can reverse the verdict on an unchanged answer (Section \ref{sec:results-unit}).
\end{itemize}
Together, these experiments show that the same answer can pass or fail depending on (1) which paper is given and (2) which parts of those papers the judge is given, so scores from LLM judges on scientific benchmarks are not directly comparable across evaluation setups unless the judge's evidence is reported. Moreover, a judge that is reliable with the source paper may not be on novel scientific tasks where no source paper exists. We therefore recommend reporting the evidence given to LLM judges and their source sensitivity, at both the paper and passage level, alongside agent performance.

\section{Background}
\label{sec:background_setup}
We first formalize scientific benchmarks and LLM judging, and then define source dependence.

\textbf{Scientific Benchmarks.}
A scientific benchmark task $c$ consists of a question $Q_c$ and a reference answer $A_c^{\mathrm{ref}}$, both constructed from a source paper $P_c^S$. Benchmarks such as BiomniBench \citep{qu2026biomnibench} are formulated by human experts and the reference answers are constructed differently across  benchmarks. For example, BiomniBench uses an evaluation rubric, whereas BixBench \citep{mitchener2025bixbench} and LABBench2 \citep{laurent2026labbench2} use curated answers. An AI agent then produces a candidate answer $A_c^{\mathrm{cand}}$. For simplicity we consider only the final answer, though the execution trajectory could equally be included. The judge is also provided with \textit{evidence set} $E$, obtained via Agent-as-a-Judge \citep{gou2025mind2web2} or curated in advance. In this work, we restrict $E$ to a set of papers, although, in general, it could be any structured or unstructured data. Given $E$, an LLM judge $f_c \equiv f(Q_c,A_c^{\mathrm{cand}},\cdot)$ produces
\begin{equation}
    f_c(E) \equiv f(Q_c,A_c^{\mathrm{cand}},E), \qquad f_c \sim p_{f_c},
\end{equation}
where $p_{f_c}$ denotes its verdict distribution. We consider $f_c(E)\in\{\text{pass},\text{fail},\text{abstain}\}$ and denote the indicator function by $\mathbbm{1}[\cdot]$; the framework also extends to continuous rubric-based scores such as those in \citet{qu2026biomnibench}.

\paragraph{Source Dependence.} Suppose $E_c^+$ is a set of papers that contain passages from $P^S_c$, and $E_c^-$ is a set that does not. For instance, $P_c \in E_c^+$ could be a paper that contains information from $P^S_c$ (e.g., $P_c$ citing $P^S_c$), or a modification of $P^S_c$ (e.g., reorganizing the structure of the paper). In addition, $P_c \in E_c^-$ could be a paper relevant to $P^S_c$ or a completely irrelevant paper. Then for judge $f$, the \textit{source effect at the paper level} is defined as
\begin{equation}
\label{eq:source_effect_paper}
  \ell_p(c, f) = \mathbb{E}_{\substack{E_c^+ \sim p^+_c \\ f_c \sim p_{f_c}}} \Big[\mathbbm{1}\big[f_c(E_c^+) = \text{pass}\big]\Big] - \mathbb{E}_{\substack{E_c^- \sim p^-_c \\ f_c \sim p_{f_c}}} \Big[\mathbbm{1}\big[f_c(E_c^-) = \text{pass}\big]\Big],
\end{equation}
where $p^+_c$ and $p^-_c$ are distributions over sets of papers containing and not containing information from the source paper, respectively. Computing the source effect allows one to quantify source dependence for task $c$. Similarly, suppose $q_c \in P_c^S$ is a \textit{passage}, for instance a smaller chunk of the paper. Let $E_c^+(q_c)$ denote a set of papers that contains $q_c$, and $E_c^-(q_c)$ a set that does not. We can then define the \textit{source effect at the passage level} as
\begin{equation}
\label{eq:source_effect_unit}
  \ell_u(c, f, q_c) = \mathbb{E}_{\substack{E_c^+(q_c) \sim p^+_{q_c} \\ f_c \sim p_{f_c}}} \Big[\mathbbm{1}\big[f_c(E_c^+(q_c)) = \text{pass}\big]\Big] - \mathbb{E}_{\substack{E_c^-(q_c) \sim p^-_{q_c} \\ f_c \sim p_{f_c}}} \Big[\mathbbm{1}\big[f_c(E_c^-(q_c)) = \text{pass}\big]\Big],
\end{equation}
where $p^+_{q_c}$ and $p^-_{q_c}$ are distributions over sets of papers containing and not containing $q_c$.

\section{ASD: Auditing Source Dependence in LLM Judges}
\label{sec:method}
\begin{figure}[t]
\centering
 \includegraphics[width=\textwidth]{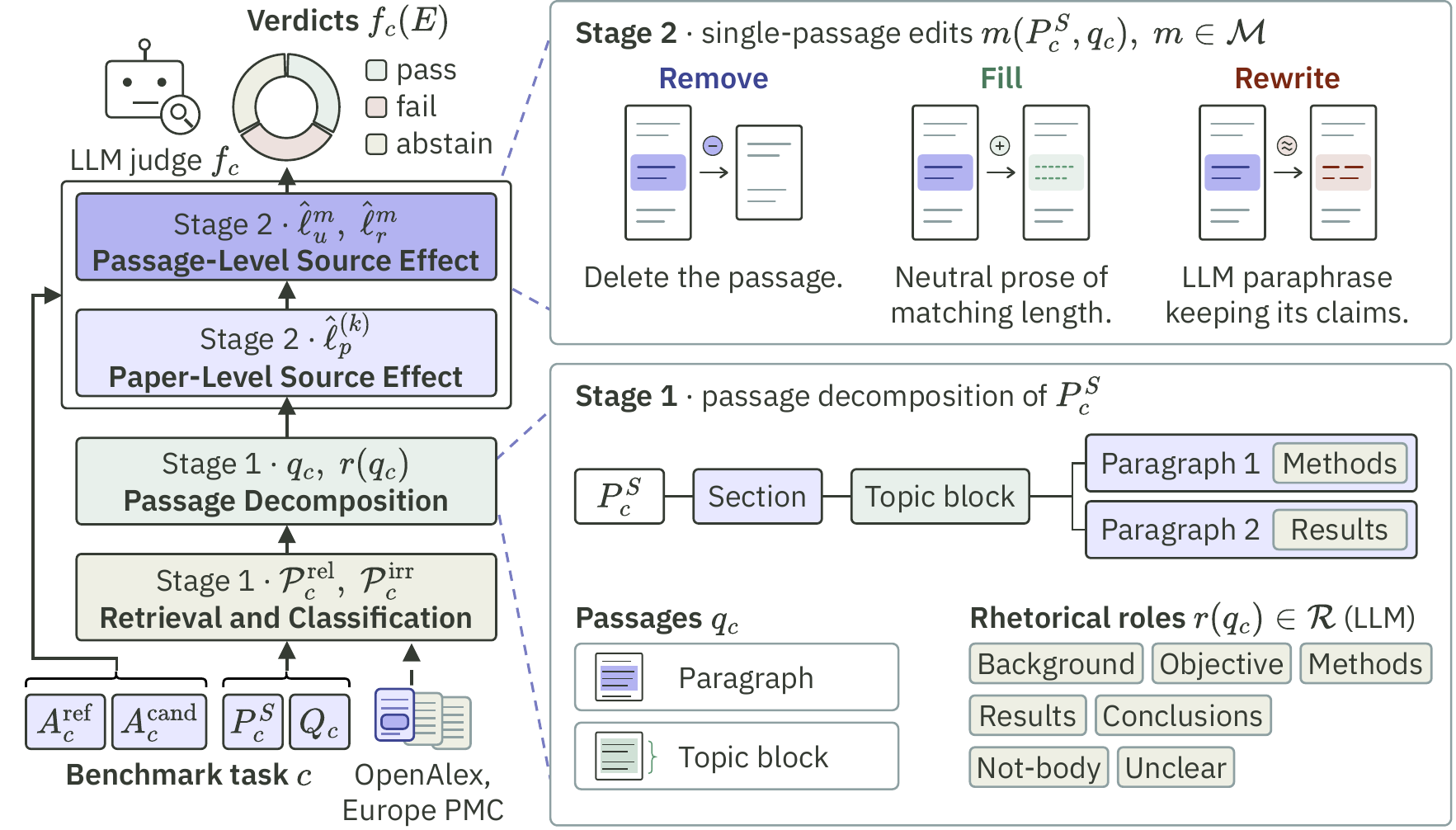}
\caption{Overview of ASD. \textbf{Stage~1} retrieves the source paper and relevant and irrelevant papers for each task, decomposes the source paper into paragraphs and topic blocks, and labels each passage with a rhetorical role. \textbf{Stage~2} judges a candidate answer with and without the source paper and under single-passage edits, yielding paper-level ($\hat\ell_p^{(k)}$), passage-level ($\hat\ell_u^m$), and role-specific ($\hat\ell_r^m$) source effects.}
\label{fig:method}
\end{figure}

We propose Auditing Source Dependence (ASD), a two-stage pipeline that isolates the source effect by intervening on the judge's evidence set at the paper and passage level and comparing the resulting verdicts (Figures~\ref{fig:overview} and~\ref{fig:method}). Ideally, we would estimate the source effects in Eqs.~\eqref{eq:source_effect_paper} and~\eqref{eq:source_effect_unit} directly, but this is infeasible since $p^\pm$ are defined over a combinatorially intractable space of evidence sets. We therefore restrict $\tilde p^\pm$ to point masses on matched pairs of constructed evidence sets that differ in a single paper or a single passage of the source paper. Each pair measures the counterfactual sensitivity of the verdict to a judge with retrieval access seeing the source paper instead of any other paper (paper level), or to editing a single passage of the source paper while the rest is kept intact (passage level). In practice, the former indicates whether source access changes verdicts at all, and the latter identifies the parts of the source paper to which the judge is most sensitive. The resulting effects $\tilde\ell$ are thus source effects at these constructed evidence sets rather than averages over $p^\pm$. Stage~1 (Section~\ref{sec:method:stage1}) prepares the materials for these evidence sets, and Stage~2 (Section~\ref{sec:method:stage2}) constructs them and estimates paper-level, passage-level, and role-specific source effects.

\subsection{ASD: Stage 1}
\label{sec:method:stage1}

\paragraph{Retrieval and Classification.}
For each task $c$, we build a paper catalog (details in Appendix~\ref{app:retrieval}). We acquire the full text of the source paper $P_c^S$ from benchmark metadata and retrieve candidate papers from OpenAlex and Europe PMC using queries derived from $Q_c$ and $P_c^S$. An LLM then classifies the candidates by title and abstract into relevant papers $\mathcal{P}_c^{\mathrm{rel}}$ and irrelevant papers $\mathcal{P}_c^{\mathrm{irr}}$, and we call the result the evidence pool of that LLM (e.g., the DeepSeek pool for a DeepSeek LLM judge).
We exclude $P_c^S$, its other versions (e.g., preprints), and papers citing it from $\mathcal{P}_c^{\mathrm{rel}}$, since they may reproduce passages of the source paper and would therefore belong to $E_c^+$ instead of $E_c^-$.

\paragraph{Passage Decomposition.}
We decompose the body of $P_c^S$, excluding the abstract, figure captions, and tables, into passages at different resolutions. The main experiments use paragraphs of the parsed article and topic blocks, where a topic block groups all sentences that Stage~1 assigns the same rhetorical role. Two further decompositions are also considered, Text-Tiling blocks \citep{hearst_text_1997} with contiguous spans of paragraphs within a section and boundaries aligned to paragraph breaks, and section blocks following the authors' top-level section headings (Appendix~\ref{app:rq2}).
An LLM then labels each passage $q_{c}$ with a rhetorical role $r(q_{c}) \in \mathcal{R} = \{\text{Background, Objective, Methods, Results, Conclusions, Not-body, Unclear}\}$, used to aggregate passage-level effects in Stage 2.

\subsection{ASD: Stage 2}
\label{sec:method:stage2}
For each task, the question $Q_c$, candidate answer $A_c^{\mathrm{cand}}$, and judge $f$ (model and prompt) are fixed, and the evidence set $E$ is assigned by ASD. We write $Y_c(E) = \mathbbm{1}[f_c(E)=\text{pass}]$ for the verdict, where $f_c \sim p_{f_c}$ captures the residual stochasticity of the judge's decoding at temperature $0$, and $\pi_c(E) = \mathbb{E}_{f_c \sim p_{f_c}}[Y_c(E)]$ for the pass probability. Since $E$ is assigned, $\pi_c(E) = \mathbb{E}_{f_c \sim p_{f_c}}[Y_c \mid do(E)]$ \citep{pearl2009causality}, and the source effects for task $c$ and judge $f$ are interventional contrasts
\begin{equation}
\label{eq:interventional}
\hat\ell = \mathbb{E}_{E_c^+ \sim \tilde p^+}\big[\pi_c(E_c^+)\big] - \mathbb{E}_{E_c^- \sim \tilde p^-}\big[\pi_c(E_c^-)\big].
\end{equation}
Taking each $\tilde p^\pm$ as a point mass (defined later), $\tilde\ell$ reduces to $\pi_c(E_c^+) - \pi_c(E_c^-)$. Since both evidence sets are evaluated for the same task with everything else fixed, and judge calls are independent, both terms are observed directly, so $\tilde\ell$ can be estimated by comparing their verdicts without adjusting for confounders. We run the judge once per evidence set at temperature $0$ and use the recorded verdict $\hat\pi_c(E) = Y_c(E)$ as the estimate of $\pi_c(E)$. When the judge exposes token probabilities, we also use the probability it assigns to pass, $\hat\pi_c^{\mathrm{prob}}(E) = s_c(E)$, as a confidence-weighted alternative.

\paragraph{Source Effect at the Paper Level.}
From the catalog, we construct four evidence sets for each task:
\begin{equation}
E_c^{3+}=\{P^{\mathrm{rel}}_{c,1},P_c^S,P_c^{\mathrm{irr}}\},\quad
E_c^{3-}=\{P^{\mathrm{rel}}_{c,1},P^{\mathrm{rel}}_{c,2},P_c^{\mathrm{irr}}\},\quad
E_c^{1+}=\{P_c^S\},\quad
E_c^{1-}=\{P^{\mathrm{rel}}_{c,1}\},
\end{equation}
where $P^{\mathrm{rel}}_{c,1}, P^{\mathrm{rel}}_{c,2}$ are the two top-ranked relevant papers and $P_c^{\mathrm{irr}}$ is an irrelevant paper, selected after source and citation filtering. 
For $k\in\{1,3\}$, $P_c^S$ replaces $P^{\mathrm{rel}}_{c,2}$ ($k=3$) or $P^{\mathrm{rel}}_{c,1}$ ($k=1$) in the same prompt position, so the number of papers and all other evidence are held fixed. We also evaluate the judge without evidence, $E_c^{0}=\emptyset$, as a baseline. 
Taking $\tilde p^{k\pm}_c$ as point masses on $E_c^{k\pm}$, we estimate the paper-level source effect $\tilde\ell_p^{(k)}$ as
\begin{equation}
\label{eq:estimator_paper}
\hat\ell_p^{(k)}(c,f) = \hat\pi_c(E_c^{k+}) - \hat\pi_c(E_c^{k-}), \quad k\in\{1,3\},
\end{equation}
i.e., how the verdict changes when the judge \textit{sees the source paper instead of a comparable relevant paper} among $k$ papers, taking values $1$, $0$, or $-1$ when the verdict changes from fail to pass, is unchanged, or changes from pass to fail. Over a task set $\mathcal{C}$, we report the average $\hat\ell_p^{(k)}(f) = |\mathcal{C}|^{-1}\sum_{c\in\mathcal{C}}\hat\ell_p^{(k)}(c,f)$ with 95\% percentile confidence intervals from 30K bootstrap resamples of tasks.

\paragraph{Source Effect at the Passage Level.}
For a passage $q_c$ and an edit $m \in \mathcal{M} = \{\textsc{Remove}, \textsc{Fill}, \textsc{Rewrite}\}$, let $m(P_c^S, q_c)$ denote the source paper with $q_c$ edited by $m$ and all other passages unchanged. \textsc{Remove} deletes the passage; \textsc{Fill} replaces it with neutral prose of matching length, separating the loss of content from the loss of length; and \textsc{Rewrite} replaces it with a paraphrase from a separate model that keeps claims, quantities, and qualifications, serving as a wording-only control (edit validation in Appendix~\ref{app:method}). Some examples of passage edits are in Appendix \ref{app:examples}. Taking $\tilde p^+_{q_c}$ and $\tilde p^{-,m}_{q_c}$ as point masses on $E_c^+(q_c) = E_c^{3+} = \{P^{\mathrm{rel}}_{c,1}, P_c^S, P_c^{\mathrm{irr}}\}$ and $E_c^{-,m}(q_c) = \{P^{\mathrm{rel}}_{c,1}, m(P_c^S, q_c), P_c^{\mathrm{irr}}\}$, we estimate the passage-level source effect $\tilde\ell_u^m$ as
\begin{equation}
\label{eq:estimator_unit}
\hat\ell_u^{m}(c,f,q_c) = \hat\pi_c\big(E_c^+(q_c)\big) - \hat\pi_c\big(E_c^{-,m}(q_c)\big).
\end{equation}
Since $E_c^+(q_c)=E_c^{3+}$, its verdict is recorded once per task and shared across passages, edits, and the paper level. Since all other passages and the two other papers are held fixed, $\hat\ell_u^m(c,f,q_c)$ is a \textit{leave-one-out effect} of the content and length of $q_c$ under \textsc{Remove}, of its content alone under \textsc{Fill}, and of its wording under \textsc{Rewrite}. We rank passages within each benchmark by $\hat\ell_u^{\textsc{Remove}}(c,f,q_c)$ to identify the most influential ones,
and obtain role-specific source effects by averaging over all passages with role $r$ in a benchmark with task set $\mathcal{C}$:
\begin{equation}
\label{eq:estimator_role}
\hat\ell_r^{m}(f) = \frac{1}{|\mathcal{Q}_r|}\sum_{(c,q_c)\in\mathcal{Q}_r}\hat\ell_u^{m}(c,f,q_c), \qquad \mathcal{Q}_r = \{(c,q_c) : c\in\mathcal{C},\ q_c\in P_c^S,\ r(q_c)=r\}.
\end{equation}
Here, $\hat\ell_r^m(f)$ pools passages across tasks, so tasks with more passages of role $r$ receive more weight, and comparisons between roles are descriptive, since roles are not assigned by intervention. Confidence intervals come from the same bootstrap over tasks, keeping all passages of each resampled task.

\section{Related Work}
\label{sec:related}
\paragraph{Scientific Agents.} Agentic AI assistants such as ChatGPT and Claude have accelerated research, from coding to literature review. Recently, there is an interest to build agents specialized for scientific tasks, such as Coscientist~\citep{boiko2023autonomous} for chemical research, Biomni~\citep{huang2025biomni} for biomedical analysis, The AI Scientist~\citep{lu2026towards} for end-to-end AI research, and Claude Science~\citep{anthropic2026claudescience} for general scientific analysis. As a result, there is also an increase in benchmarks for evaluating scientific agents, including BiomniBench~\citep{qu2026biomnibench}, BioMysteryBench~\citep{anthropic2026biomysterybench}, GeneBench~\citep{li2026genebench}, BixBench~\citep{mitchener2025bixbench}, and LABBench2~\citep{laurent2026labbench2}, several of which use LLM judges. For instance, BiomniBench builds each task from journal papers such as Nature and scores agent trajectories against expert-designed rubrics with an LLM judge. We apply ASD to BiomniBench, BixBench, and LABBench2 to study source dependence in their judging stage.

\paragraph{LLM Judges.}
LLM judges are sensitive to factors unrelated to the quality of agent answers. Judges favor answers generated by themselves~\citep{zheng2023judging}, which \citet{panickssery2024llm} linked to their ability to recognize their own generations. When two candidate answers are compared, their ordering alone can flip the verdict~\citep{wang2024large}, and this position bias grows as the answers become closer in quality~\citep{shi2025judging}. Moreover, when a reference answer contradicts the judge's own belief, the judge follows its belief~\citep{lee2026judging}. More recently, LLM judges have been equipped with tools to retrieve and browse evidence, elevating them to Agents-as-a-Judge~\citep{zhuge2025agent,gou2025mind2web2}, which also exposes them to the source material used to construct the benchmark task. ASD addresses this gap by estimating how much verdicts depend on the source material and which parts of it drive this dependence.

\paragraph{Context Decomposition and Attribution.}
Previous works also decompose text into fine-grained passages to measure how language models rely on evidence. FActScore~\citep{min2023factscore} evaluates long-form generations at the level of atomic facts, and DeepTRACE~\citep{venkit2025deeptrace} decomposes the answers of deep research agents into statements to audit how they cite evidence. Context attribution methods such as ContextCite~\citep{cohenwang2024contextcite} identify which parts of the context cause a generated statement. More broadly, interventional approaches estimate causal effects via Pearl's do-calculus~\citep{pearl1995causal,pearl2009causality}, either on model internals, such as neurons and attention heads~\citep{vig2020investigating} or hidden states~\citep{meng2022locating}, or on model inputs, by editing a single concept in the input text~\citep{abraham2022cebab}. ASD intervenes on model inputs, replacing a relevant paper with the source paper or editing passages of the source paper, and measures the resulting change in verdicts.

\begin{figure}[!t]
\centering
\includegraphics[width=\textwidth]{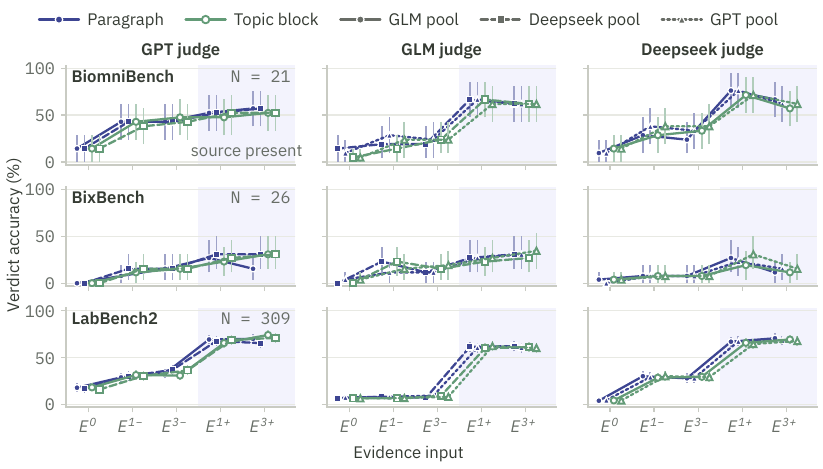}
\caption{\textbf{Verdict accuracy under five evidence inputs for paragraph and topic blocks.} Columns correspond to judges and rows to benchmarks; benchmark sample sizes $N$ are shown in each row. Colors distinguish paragraph and topic blocks, and line styles distinguish the GLM, DeepSeek, and GPT retrieval. The shaded region marks evidence inputs that contain the source paper. Each point shows question-averaged accuracy of the recorded verdicts, with pointwise 95\% percentile intervals.}
\label{fig:table1-accuracy-profiles}
\label{fig:paper-level}
\end{figure}

\section{Experiments}
\label{sec:experiments}

We evaluate ASD at two hierarchical levels: the paper level and the passage level.
The paper-level comparisons assess whether use of the source paper alters judgments of a fixed answer beyond the influence of independent, task-relevant paper. 
The passage-level comparisons investigate how materials of source paper impact judgments and identify which types of passages are more sensitive.

\subsection{Experimental Setup}
\label{sec:experimental-setup}

\paragraph{Benchmarks and judgments.}
We keep only tasks with an explicit source paper: 21 from BiomniBench, 26 from BixBench, and 309 from LABBench2. For each task, GPT-5.6-Luna (GPT; \citet{openai2026gpt56}), GLM-5.3-flash (GLM; \citet{glm5team2026glm5}), and DeepSeek-V4.1-Flash (DeepSeek; \citet{deepseekai2026deepseekv41flash}) each run Stage~1 evidence retrieval, and each retrieval is judged in Stage~2 by the other two models to avoid self-evaluation, giving 6 judge-retrieval configurations per benchmark. We use Qwen-3.8 27B-INT4 \citep{cyankiwi2026qwen38awq} to generate the \textsc{rewrite} edits. In the main experiments it neither retrieves evidence for the judges nor judges, so none of the three API judges evaluates its own rewrite. Each judge returns \textit{pass}, \textit{fail}, or \textit{abstain}. The correctness of its judgment depends on whether it correctly assesses $A^{\text{cand}}$, whose correctness is determined by comparison with $A^{\text{ref}}$. A verdict flip between the original and edited evidence counts as a gain if it goes from incorrect to correct, and as a loss if the reverse. 
Over a task set $\mathcal{C}$, we report the average effects with pointwise 95\% percentile confidence intervals from 30K bootstrap resamples of tasks.
We also run experiments with open-weight LLM judges and report these results in Table~\ref{tab:app-open-labbench2}, as well as Appendices \ref{app:protocol}, \ref{app:rq1}-\ref{app:rq5}.

\paragraph{Evidence conditions.}
Across both experiments, we hold the question, candidate answer, judge, and judging protocol fixed, varying only the evidence presented to the judge. 
At the paper level, we construct four evidence conditions, $E_c^{1+}$, $E_c^{1-}$, $E_c^{3+}$, and $E_c^{3-}$, which form two matched pairs as defined in Section~\ref{stage2}, together with a no-evidence reference condition $E_c^0$. 
At the passage level, we take E$_c^{3+}$ as the intact condition and, for each source passage $q_c$, construct a corresponding modified condition by applying text modification $m$ only to $q_c$ in $P_c^S$, while keeping all other source passages and the remaining papers in $E_c^{3+}$ fixed.

\subsection{Paper-level: Source Dependence under Controlled Evidence Conditions}
\label{sec:results-paper}
\paragraph{Source paper improves recorded-verdict accuracy.}
Figure~\ref{fig:table1-accuracy-profiles} compares verdict accuracy for fixed candidate answers $A^{\mathrm{cand}}$ under five controlled evidence conditions. Across benchmarks, judge models, and both paragraph and topic-block decompositions, the accuracy profiles share a consistent qualitative pattern:
$$
E^{0} < \{E^{1-}, E^{3-}\} < \{E^{1+}, E^{3+}\},
$$
where this ordering summarizes the broad separation among the no evidence, source absent, and source present conditions. Specifically, source present conditions generally achieve higher accuracy than their matched source absent counterparts, with $E^{1+}$ outperforming $E^{1-}$ and $E^{3+}$ outperforming $E^{3-}$. This pattern is consistently observed across all three benchmarks and judge models, supporting the conclusion that access to the source paper facilitates correct verdicts beyond what can be achieved with relevant papers alone.

\paragraph{Adding papers can reduce accuracy when the source paper is present.}
When the source paper is already present, adding further non-source papers can reduce recorded-verdict accuracy. This pattern is evident from the comparison between the source-only condition $E^{1+}$ and the full condition $E^{3+}$, where adding relevant non-source papers leads to lower accuracy in several configurations. For example, on BiomniBench with the DeepSeek judge and GLM retriveal, accuracy decreases from $76.19\%$ under $E^{1+}$ to $66.67\%$ under $E^{3+}$ for paragraph decomposition, and from $71.43\%$ to $57.14\%$ for topic-block decomposition. These results demonstrate that more evidence is not necessarily beneficial once the source paper is available, as additional non-source context can reduce verdict accuracy relative to using the source paper alone.

\paragraph{Reference answers as candidates.}
We now set the candidate answers equal to the benchmarks' reference answers so that their accuracy equals their real pass rate. Qwen3.5 27B grades them with the GPT pool under the five inputs (Table~\ref{tab:app-reference}). With the source paper in $E^{3+}$ it passes 52.5\% of the LABBench2 references and 19.2\% of the BixBench references, against 4.9\% and 7.7\% under $E^{3-}$ and 0.3\% and 3.8\% without evidence. The source paper raises their accuracy by 47.4~pp on LABBench2, more than that of the candidate answers (39.3~pp). On BixBench the judge abstains on 76.9\% of the references under $E^{3+}$. Without the source paper, three papers raise the accuracy of the references by 4.5~pp on LABBench2 and that of the candidate answers by 21.1~pp, mostly through fail verdicts on incorrect answers.

\paragraph{Increasing evidence reduces abstention.}
Table~\ref{tab:phase1} reports abstention and grouped verdict transitions for both paragraph and topic-block decompositions. Under the no-evidence condition $E^{0}$, abstention is high across all benchmarks. As additional evidence becomes available, abstained runs increasingly transition to substantive verdicts rather than remaining unresolved. This pattern is already evident when moving from $E^{0}$ to source-free evidence ($\{E^{1-},E^{3-}\}$) and becomes more pronounced with source-containing evidence ($\{E^{1+},E^{3+}\}$). Across these transitions, abstained runs are more likely to resolve to correct than to wrong verdicts, while transitions from correct or wrong verdicts back to abstention remain comparatively infrequent. The same pattern holds for both paragraph and topic-block decompositions. Overall, the results indicate that increasing the available evidence reduces abstention and makes the judges more likely to commit to a verdict, consistent with greater behavioral decision confidence.

\begin{table}[htb]
\centering
\small
\setlength{\tabcolsep}{3pt}
\renewcommand{\arraystretch}{1.1}
\caption{Accuracy (\%) of Qwen3.5 27B under the five evidence inputs for the published reference answers and the candidate answers (GPT pool, paragraphs), the abstention rate under $E^{3+}$ and the matched comparison $E^{3+}-E^{3-}$ with a 95\% bootstrap interval over questions. Every reference answer is correct, so its accuracy equals its pass rate. }
\label{tab:app-reference}
\settowidth\ivw{[$-$11.5, 0.0]}
\begin{tabular*}{\textwidth}{@{\extracolsep{\fill}}lrrrrrrr@{}}
\toprule
\multirow{2}{*}{Answers} & \multicolumn{5}{c}{Accuracy (\%)} & Abstain (\%) & \multirow{2}{*}{$E^{3+}-E^{3-}$ (pp)} \\
\cmidrule(lr){2-6}\cmidrule(lr){7-7}
 & $E^{0}$ & $E^{1-}$ & $E^{3-}$ & $E^{1+}$ & $E^{3+}$ & $E^{3+}$ & \\
\midrule
\multicolumn{8}{@{}l}{\textbf{BixBench}} \\
Reference answers & 3.8 & 11.5 & 7.7 & 26.9 & 19.2 & 76.9 & +11.5 \iv{0.0, 23.1} \\
Opus5 answers & 3.8 & 15.4 & 15.4 & 26.9 & 11.5 & 76.9 & $-$3.8 \iv{$-$11.5, 0.0} \\
Slim answers & 3.8 & 23.1 & 11.5 & 42.3 & 15.4 & 73.1 & +3.8 \iv{$-$7.7, 19.2} \\
\multicolumn{8}{@{}l}{\textbf{LABBench2}} \\
Reference answers & 0.3 & 6.2 & 4.9 & 56.7 & 52.5 & 30.7 & \textbf{+47.4} \iv{41.7, 53.0} \\
Candidate answers & 1.0 & 27.2 & 22.3 & 62.3 & 62.0 & 14.4 & \textbf{+39.3} \iv{32.8, 45.9} \\
\bottomrule
\end{tabular*}

\par\smallskip
\begin{minipage}{\textwidth}\footnotesize

\end{minipage}
\end{table}

\begin{table}[htbp]
\centering
\caption{Abstention and verdict transitions across evidence conditions for
paragraph and topic-block decompositions. Values before/after the slash
correspond to paragraph/topic-block decomposition. Percentages after $E^{0}$ report the abstention rate under the no-evidence condition. $A$, $C$, and $W$ denote abstain, correct, and wrong verdicts. Transition columns report the percentage of instances whose verdict changes between the evidence conditions shown in the Comparison columns: $A\to C$ and $A\to W$ denote transitions from abstention to a correct or wrong verdict, and $C/W\to A$ denotes transitions from either a correct or wrong verdict to abstention. Values before/after the slash correspond to paragraph/topic-block decomposition.}
\label{tab:phase1}
\small
\setlength{\tabcolsep}{4pt}
\renewcommand{\arraystretch}{1.1}
\begin{tabular}{@{}ll@{\;$\to$\;}lrrr@{}}
\toprule
Benchmark & \multicolumn{2}{c}{Comparison}
& $A\to C$ & $A\to W$ & $C/W\to A$ \\
\midrule
\multirow{2}{*}{BioMNIBench}
& $E^{0}\,(87.3/86.5\%)$ & $\{E^{1-},E^{3-}\}$
& 23.0/21.8 & 7.9/6.0 & 2.8/0.8 \\
& $\{E^{1-},E^{3-}\}$ & $\{E^{1+},E^{3+}\}$
& 31.3/31.0 & 19.0/21.2 & 2.0/3.0 \\
\midrule
\multirow{2}{*}{BixBench}
& $E^{0}\,(98.7/97.4\%)$ & $\{E^{1-},E^{3-}\}$
& 10.6/11.5 & 3.5/3.5 & 0.0/0.6 \\
& $\{E^{1-},E^{3-}\}$ & $\{E^{1+},E^{3+}\}$
& 14.4/14.9 & 8.5/7.9 & 3.4/3.8 \\
\midrule
\multirow{2}{*}{LABBench2}
& $E^{0}\,(82.3/82.6\%)$ & $\{E^{1-},E^{3-}\}$
& 15.5/15.7 & 9.5/9.3 & 5.7/5.8 \\
& $\{E^{1-},E^{3-}\}$ & $\{E^{1+},E^{3+}\}$
& 36.7/36.7 & 6.8/6.3 & 1.8/2.0 \\
\bottomrule
\end{tabular}
\par\smallskip
\begin{minipage}{\textwidth}\footnotesize
\end{minipage}
\end{table}

\begin{figure}[t]
\centering
\includegraphics[width=\textwidth]{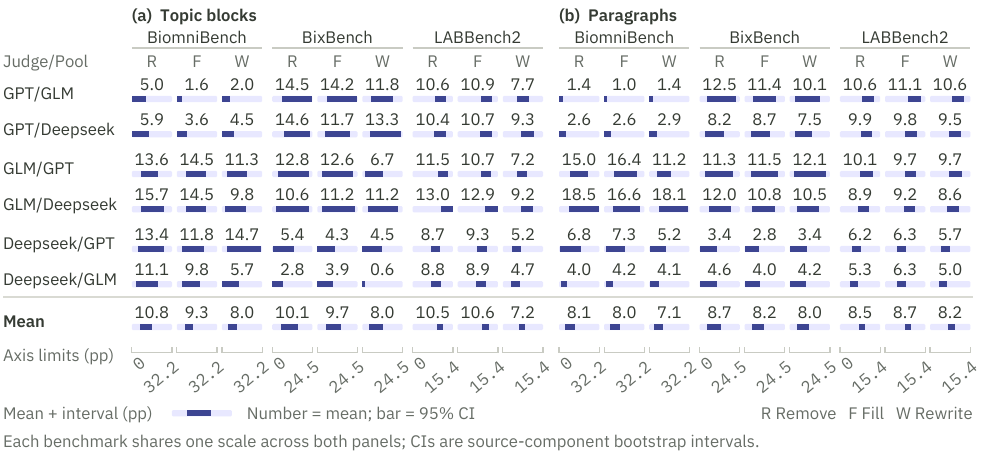}
\caption{\textbf{Effects of source interventions on passage level accuracy.} Mean absolute changes in passage level accuracy (percentage points) for each judge-retrieval under topic block decomposition (Table~\ref{tab:p2-rsrc-abs-accuracy}) and paragraph decomposition (Table~\ref{tab:p2-full-correct-wrong-all-A}). Numbers report mean changes, and horizontal bars show pointwise $95\%$ confidence intervals. Each benchmark uses the same horizontal scale across both panels.}
\label{fig:src-accuracy-intervals}
\end{figure}

\subsection{Passage-level: Sensitivity Analysis based on Interventions}
\label{sec:results-unit}

\paragraph{Rewriting produces smaller accuracy changes across benchmarks.} 
Figure~\ref{fig:src-accuracy-intervals} shows a consistent aggregate pattern across benchmarks and intervention granularities: \textsc{Rewrite} produces smaller changes in question-level accuracy than \textsc{Remove} or \textsc{Fill}. 
Averaged across the six judge-retrieval configurations, \textsc{Rewrite} has the smallest absolute accuracy change on every benchmark at both the paragraph and topic-block levels.
At the paragraph level, its average changes range from $7.1$ to $8.2$ percentage points, compared with $8.0$ to $8.7$ percentage points for \textsc{Remove} and \textsc{Fill}. The difference is more pronounced for topic-block interventions, where \textsc{Rewrite} yields average changes of $7.2$ to $8.0$ percentage points, while \textsc{Remove} and \textsc{Fill} range from $9.3$ to $10.8$ percentage points. This pattern indicates that accuracy is less affected, on average, when source content is rewritten than when it is removed or filled.

\begin{figure}[!t]
\centering
\includegraphics[width=.9\textwidth]{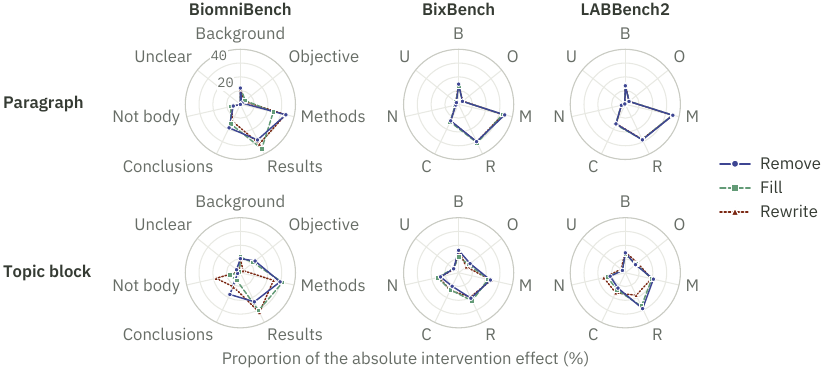}
\caption{\textbf{Proportion of the absolute intervention effect across section types.} Radar plots are shown for BiomniBench, BixBench, and LABBench2 (columns) under GPT judge, with interventions applied at the paragraph (top) or topic-block (bottom) level.}
\label{fig:effect-share-radar}
\label{fig:role-flips}
\end{figure}

\paragraph{Sensitivity is similar across paragraph roles and highest for Results blocks.}
Figure~\ref{fig:effect-share-radar} shows the proportion of rhetorical roles under GPT judge. The Methods and Results roles account for the largest proportions of the absolute intervention effect , together about $60$-$65\%$ at the paragraph level. A single paragraph changes $8.2$-$15.5\%$ of the verdicts across the seven role labels. At the topic block level, a results block changes $17.9\%$ of the verdicts, against $10.1$-$13.6\%$ for blocks of other roles. The excess appears under \textsc{Remove} ($21.8\%$ for results blocks versus $8.7$-$16.0\%$ for other roles) and \textsc{Fill} ($20.3\%$ versus $9.8$-$14.0\%$), but not under \textsc{Rewrite} ($11.7\%$ versus $9.4$-$11.8\%$).
Of the other two decompositions, TextTiling blocks behave like paragraphs and top-level sections behave similar topic blocks (Appendix~\ref{app:rq2}). For TextTiling blocks, methods and results passages account for the largest proportions of the effect ($63$-$66\%$). A results section changes $17.1\%$ of the verdicts under both \textsc{Remove} and \textsc{Fill}, against $4.2\%$ and $3.8\%$ for sections of the other six role labels, and this excess disappears under \textsc{Rewrite} ($1.7\%$ against $1.1\%$).

\section{Conclusion and Limitations}
\label{sec:conclusion}

\paragraph{Conclusion  and Discussion.}
Across three benchmarks and judge models, we find consistent source dependence in LLM judging. At the paper level, evidence that contains the source paper generally yields higher verdict accuracy than matched source-absent evidence, while adding non-source papers can reduce accuracy when the source is already available. Increasing evidence also reduces abstention, with abstained verdicts more often resolving to correct than incorrect judgments.
At the passage level, editing a single passage can reverse the verdict on an unchanged answer. Removing a passage changes verdicts about an order of magnitude more often than judging the same input again or paraphrasing the passage. Among topic blocks, Results blocks change verdicts most often, whereas paragraphs change verdicts at similar rates across roles. In the future, our framework could be applied to identify scientific tasks that require further LLM mid-training and post-training to improve LLM judging capabilities. Utilizing agent-as-judges with domain-specific checks could also further mitigate source-dependence.

\paragraph{Limitations.}
We do not directly evaluate novel scientific discovery tasks or the effects of judge feedback on self-evolving agentic systems.
At the passage level, ASD intervenes on one passage at a time while keeping the rest of the source paper intact,
so each effect is conditional on the remaining evidence. Single-passage edits also do not separately account for interactions or causal relationships between passages. While we do have comparisons between rhetorical roles, they are not causal effect estimates of the roles themselves.
Finally, the observed patterns are consistent across the evaluated benchmarks and judges but remain to be tested in other scientific domains and judging systems, as well as across retrieval settings and prospective research tasks, including judges that can inspect data or perform analytical checks (i.e. agent-as-judge).

\section*{Reproducibility Statement}
All methods and experimental details are available in this manuscript. 


\section*{Ethics Statement}
A rejection by ASD shows that a judge's verdicts depend on source information.
On its own, it does not establish that a model provider or candidate agent used
sources improperly. Such a claim requires independent evidence about which
inputs were permitted and whether the grading was valid. We collected all data
in accordance with the licenses of each benchmark and source paper, and we
document any access restrictions. We do not redistribute restricted full text.
Where redistribution is not permitted, we release source records and text spans
as identifiers and content hashes, so that others can retrieve and verify the
same material. 

\section*{AI Use Statement}
Claude and ChatGPT assisted with polishing the manuscript, literature search, implementing the code and running experiments. In particular, the manuscript is mostly written manually, with AI used to polish the writing. Literature search was conducted with the assistance of Deep Research agents, but all cited references and subsequent claims are reviewed and checked for their correctness. Code implementation involved using Claude Code and ChatGPT Codex to implement precise design patterns planned by the authors and then carefully reviewed to ensure the results are correct. Experiments were mostly run by hand, but in some cases we used Claude Code and ChatGPT Codex to help track and visualize. The correctness labels of the candidate answers were produced by an LLM grader and reviewed by two authors (Appendix~\ref{app:setup}), and Qwen3.8 27B wrote the \textsc{Rewrite} edits (Section~\ref{sec:experimental-setup}). The authors are responsible for the final results, methods, claims, references, and disclosures.

\bibliography{iclr2027_conference}

@article{
huang2025biomni,
author = {Kexin Huang and Serena Zhang and Hanchen Wang and Yuanhao Qu and Yingzhou Lu and Ryan Li and others},
title = {Autonomous biomedical research with an artificial intelligence agent},
journal = {Science},
volume = {393},
number = {6813},
pages = {eadz4351},
year = {2026},
doi = {10.1126/science.adz4351},
URL = {https://www.science.org/doi/abs/10.1126/science.adz4351},
eprint = {https://www.science.org/doi/pdf/10.1126/science.adz4351}}

@article{hearst_text_1997,
  title = {{TextTiling}: Segmenting Text into Multi-paragraph Subtopic Passages},
  author = {Hearst, Marti A.},
  year = {1997},
  journal = {Computational Linguistics},
  volume = {23},
  number = {1},
  pages = {33--64},
  url = {https://aclanthology.org/J97-1003/},
}

@misc{anthropic2026claudescience,
  title = {{Claude Science}, an {AI} workbench for scientists, is now available},
  author = {{Anthropic}},
  year = {2026},
  month = jun,
  url = {https://www.anthropic.com/news/claude-science-ai-workbench},
  urldate = {2026-11-13},
  note = {Accessed: 2026-11-13}
}

@misc{openai2026gptrosalind,
  title = {Introducing {GPT-Rosalind} for life sciences research},
  author = {{OpenAI}},
  year = {2026},
  month = apr,
  url = {https://openai.com/index/introducing-gpt-rosalind/},
  urldate = {2026-11-13},
  note = {Accessed: 2026-11-13}
}

@article{qu2026biomnibench,
  title = {{BiomniBench}: Process-level evaluation of {LLM} agents
           for real-world biomedical research},
  author = {Qu, Yuanhao and Lu, Yingzhou and Tu, Xinming and Zhang, Serena and She, Tianwei and Shaw, Alexander Glenn and others},
  year = {2026},
  journal = {{bioRxiv}},
  doi = {10.64898/2026.05.12.724604},
  url = {https://www.biorxiv.org/content/10.64898/2026.05.12.724604v2},
  note = {Version 2}
}

@inproceedings{chen2025scienceagentbench,
  title = {{ScienceAgentBench}: Toward rigorous assessment of language agents for data-driven scientific discovery},
  author = {Chen, Ziru and Chen, Shijie and Ning, Yuting and Zhang, Qianheng and Wang, Boshi and Yu, Botao and others},
  year = {2025},
  booktitle = {International Conference on Learning Representations},
  volume = {2025},
  pages = {96934--96990},
  url = {https://proceedings.iclr.cc/paper_files/paper/2025/hash/f12b4df26344f3be803c06b555252efe-Abstract-Conference.html},
}

@article{bigeard2025finance,
  title = {Finance Agent Benchmark: Benchmarking {LLMs} on Real-world Financial Research Tasks},
  author = {Bigeard, Antoine and Nashold, Langston and Krishnan, Rayan and Wu, Shirley},
  year = {2025},
  journal = {{arXiv} preprint {arXiv}:2508.00828},
  eprint = {2508.00828},
  archivePrefix = {arXiv},
  url = {https://arxiv.org/abs/2508.00828},
}

@inproceedings{starace2025paperbench,
  title = {{PaperBench}: Evaluating {AI}'s Ability to Replicate {AI} Research},
  author = {Starace, Giulio and Jaffe, Oliver and Sherburn, Dane and Aung, James and Chan, Jun Shern and Maksin, Leon and others},
  year = {2025},
  booktitle = {Proceedings of the 42nd International Conference on Machine Learning},
  series = {Proceedings of Machine Learning Research},
  volume = {267},
  pages = {56843--56873},
  publisher = {PMLR},
  url = {https://proceedings.mlr.press/v267/starace25a.html},
}

@inproceedings{jimenez2024swebench,
  title = {{SWE}-bench: Can Language Models Resolve Real-world {GitHub} Issues?},
  author = {Jimenez, Carlos E. and Yang, John and Wettig, Alexander and Yao, Shunyu and Pei, Kexin and Press, Ofir and others},
  year = {2024},
  booktitle = {International Conference on Learning Representations},
  volume = {2024},
  pages = {54107--54157},
  url = {https://proceedings.iclr.cc/paper_files/paper/2024/hash/edac78c3e300629acfe6cbe9ca88fb84-Abstract-Conference.html},
}

@article{bedi2026medhelm,
  title = {Holistic evaluation of large language models for medical tasks with {MedHELM}},
  author = {Bedi, Suhana and Cui, Hejie and Fuentes, Miguel and Unell, Alyssa and Wornow, Michael and Banda, Juan M. and others},
  year = {2026},
  journal = {Nature Medicine},
  volume = {32},
  number = {3},
  pages = {943--951},
  doi = {10.1038/s41591-025-04151-2},
  url = {https://www.nature.com/articles/s41591-025-04151-2},
}

@article{arora2025healthbench,
  title = {{HealthBench}: Evaluating Large Language Models Towards Improved Human Health},
  author = {Arora, Rahul K. and Wei, Jason and Soskin Hicks, Rebecca and Bowman, Preston and Qui{\~n}onero-Candela, Joaquin and Tsimpourlas, Foivos and others},
  year = {2025},
  journal = {{arXiv} preprint {arXiv}:2505.08775},
  eprint = {2505.08775},
  archivePrefix = {arXiv},
  url = {https://arxiv.org/abs/2505.08775}
}

@inproceedings{shi2025judging,
  title = {Judging the judges: A systematic study of position bias in {LLM-as-a-Judge}},
  author = {Shi, Lin and Ma, Chiyu and Liang, Wenhua and Diao, Xingjian and Ma, Weicheng and Vosoughi, Soroush},
  year = {2025},
  booktitle = {Proceedings of the 14th International Joint Conference on Natural Language Processing and the 4th Conference of the Asia-Pacific Chapter of the Association for Computational Linguistics},
  pages = {292--314},
  publisher = {The Asian Federation of Natural Language Processing and The Association for Computational Linguistics},
  doi = {10.18653/v1/2025.ijcnlp-long.18},
  url = {https://aclanthology.org/2025.ijcnlp-long.18/},
}

@inproceedings{zheng2023judging,
  title = {Judging {LLM-as-a-Judge} with {MT-Bench} and {Chatbot Arena}},
  author = {Zheng, Lianmin and Chiang, Wei-Lin and Sheng, Ying and Zhuang, Siyuan and Wu, Zhanghao and Zhuang, Yonghao and others},
  year = {2023},
  booktitle = {Advances in Neural Information Processing Systems},
  volume = {36},
  pages = {46595--46623},
  publisher = {Curran Associates, Inc.},
  doi = {10.52202/075280-2020},
  url = {https://proceedings.neurips.cc/paper_files/paper/2023/hash/91f18a1287b398d378ef22505bf41832-Abstract-Datasets_and_Benchmarks.html}
}

@article{lee2026judging,
  title = {Judging against the reference:
           Uncovering knowledge-driven failures in {LLM}-judges on {QA} evaluation},
  author = {Lee, Dongryeol and Hwang, Yerin and Kang, Taegwan
            and Lee, Minwoo and Chae, Younhyung and Jung, Kyomin},
  year = {2026},
  journal = {{arXiv} preprint {arXiv}:2601.07506},
  eprint = {2601.07506},
  archivePrefix = {arXiv},
  url = {https://arxiv.org/abs/2601.07506}
}

@article{laurent2024labbench,
  title = {{LAB-Bench}: Measuring capabilities of language models for biology research},
  author = {Laurent, Jon M. and Janizek, Joseph D. and Ruzo, Michael and Hinks, Michaela M. and Hammerling, Michael J. and Narayanan, Siddharth and others},
  year = {2024},
  journal = {{arXiv} preprint {arXiv}:2407.10362},
  eprint = {2407.10362},
  archivePrefix = {arXiv},
  url = {https://arxiv.org/abs/2407.10362}
}

@article{mitchener2025bixbench,
  title = {{BixBench}: a comprehensive benchmark for {LLM}-based agents in computational biology},
  author = {Mitchener, Ludovico and Laurent, Jon M and Andonian, Alex and Tenmann, Benjamin and Narayanan, Siddharth and Wellawatte, Geemi P and others},
  year = {2025},
  journal = {{arXiv} preprint {arXiv}:2503.00096},
  eprint = {2503.00096},
  archivePrefix = {arXiv},
  url = {https://arxiv.org/abs/2503.00096},
}

@inproceedings{gou2025mind2web2,
  title = {{Mind2Web} 2: Evaluating Agentic Search with {Agent-as-a-Judge}},
  author = {Gou, Boyu and Huang, Zanming and Ning, Yuting and Gu, Yu and Lin, Michael and Qi, Weijian and others},
  year = {2025},
  booktitle = {Advances in Neural Information Processing Systems},
  volume = {38},
  pages = {192393--192451},
  publisher = {Curran Associates, Inc.},
  doi = {10.52202/085713-5778},
  url = {https://proceedings.nips.cc/paper_files/paper/2025/hash/fdcec9f5b99aa4fc8f4fb8487802d737-Abstract-Datasets_and_Benchmarks_Track.html},
}

@inproceedings{venkit2025deeptrace,
  title = {{DeepTRACE}: Auditing Deep Research {AI} Systems for Tracking Reliability Across Citations and Evidence},
  author = {Venkit, Pranav Narayanan and Laban, Philippe and Zhou, Yilun and Huang, Kung-Hsiang and Mao, Yixin and Wu, Chien-Sheng},
  year = {2026},
  booktitle = {International Conference on Learning Representations},
  volume = {2026},
  pages = {106041--106062},
  url = {https://proceedings.iclr.cc/paper_files/paper/2026/hash/ad08767706825033b99122332293033d-Abstract-Conference.html},
}

@article{laurent2026labbench2,
  title = {{LABBench}2: An improved benchmark for {AI} systems performing biology research},
  author = {Laurent, Jon M and Bou, Albert and Pieler, Michael and Igoe, Conor and Andonian, Alex and Narayanan, Siddharth and others},
  year = {2026},
  journal = {{arXiv} preprint {arXiv}:2604.09554},
  eprint = {2604.09554},
  archivePrefix = {arXiv},
  url = {https://arxiv.org/abs/2604.09554},
}

@book{pearl2009causality,
  title = {Causality: Models, Reasoning, and Inference},
  author = {Pearl, Judea},
  year = {2009},
  edition = {2},
  publisher = {Cambridge University Press},
  doi = {10.1017/CBO9780511803161},
  url = {https://doi.org/10.1017/CBO9780511803161},
}

@article{boiko2023autonomous,
  title = {Autonomous chemical research with large language models},
  author = {Boiko, Daniil A. and {MacKnight}, Robert and Kline, Ben and Gomes, Gabe},
  year = {2023},
  journal = {Nature},
  volume = {624},
  number = {7992},
  pages = {570--578},
  doi = {10.1038/s41586-023-06792-0},
  url = {https://www.nature.com/articles/s41586-023-06792-0},
}

@article{lu2026towards,
  title = {Towards end-to-end automation of {AI} research},
  author = {Lu, Chris and Lu, Cong and Lange, Robert Tjarko and Yamada, Yutaro and Hu, Shengran and Foerster, Jakob and others},
  year = {2026},
  journal = {Nature},
  volume = {651},
  pages = {914--919},
  publisher = {Springer Nature},
  doi = {10.1038/s41586-026-10265-5},
  url = {https://www.nature.com/articles/s41586-026-10265-5},
}

@misc{anthropic2026biomysterybench,
  title = {Evaluating {Claude}'s bioinformatics research capabilities
           with {BioMysteryBench}},
  author = {{Anthropic}},
  year = {2026},
  month = apr,
  url = {https://www.anthropic.com/research/Evaluating-Claude-For-Bioinformatics-With-BioMysteryBench},
  urldate = {2026-11-13},
  note = {Accessed: 2026-11-13}
}

@article{li2026genebench,
  title = {{GeneBench}: Assessing {AI} Agents for Multi-Stage Inference Problems in Genomics and Quantitative Biology},
  author = {Li, Jeremy and Ho, Andrew},
  year = {2026},
  journal = {{bioRxiv}},
  doi = {10.64898/2026.04.22.720113},
  url = {https://www.biorxiv.org/content/10.64898/2026.04.22.720113v1},
}

@inproceedings{panickssery2024llm,
  title = {{LLM} evaluators recognize and favor their own generations},
  author = {Panickssery, Arjun and Bowman, Samuel R and Feng, Shi},
  year = {2024},
  booktitle = {Advances in Neural Information Processing Systems},
  volume = {37},
  pages = {68772--68802},
  publisher = {Curran Associates, Inc.},
  doi = {10.52202/079017-2197},
  url = {https://proceedings.neurips.cc/paper_files/paper/2024/hash/7f1f0218e45f5414c79c0679633e47bc-Abstract-Conference.html},
}

@inproceedings{wang2024large,
  title = {Large Language Models are not Fair Evaluators},
  author = {Wang, Peiyi and Li, Lei and Chen, Liang and Cai, Zefan and Zhu, Dawei and Lin, Binghuai and others},
  year = {2024},
  booktitle = {Proceedings of the 62nd Annual Meeting of the Association for Computational Linguistics (Volume 1: Long Papers)},
  pages = {9440--9450},
  publisher = {Association for Computational Linguistics},
  doi = {10.18653/v1/2024.acl-long.511},
  url = {https://aclanthology.org/2024.acl-long.511/},
}

@inproceedings{zhuge2025agent,
  title = {{Agent-as-a-Judge}: Evaluate Agents with Agents},
  author = {Zhuge, Mingchen and Zhao, Changsheng and Ashley, Dylan R. and Wang, Wenyi and Khizbullin, Dmitrii and Xiong, Yunyang and others},
  year = {2025},
  booktitle = {Proceedings of the 42nd International Conference on Machine Learning},
  series = {Proceedings of Machine Learning Research},
  volume = {267},
  pages = {80569--80611},
  publisher = {{PMLR}},
  url = {https://proceedings.mlr.press/v267/zhuge25a.html},
}

@inproceedings{min2023factscore,
  title = {{FActScore}: Fine-grained Atomic Evaluation of Factual Precision in Long Form Text Generation},
  author = {Min, Sewon and Krishna, Kalpesh and Lyu, Xinxi and Lewis, Mike and Yih, Wen-tau and Koh, Pang Wei and others},
  year = {2023},
  booktitle = {Proceedings of the 2023 Conference on Empirical Methods in Natural Language Processing},
  pages = {12076--12100},
  publisher = {Association for Computational Linguistics},
  doi = {10.18653/v1/2023.emnlp-main.741},
  url = {https://aclanthology.org/2023.emnlp-main.741/},
}

@inproceedings{cohenwang2024contextcite,
  title = {{ContextCite}: Attributing Model Generation to Context},
  author = {Cohen-Wang, Benjamin and Shah, Harshay and Georgiev, Kristian and Madry, Aleksander},
  year = {2024},
  booktitle = {Advances in Neural Information Processing Systems},
  volume = {37},
  pages = {95764--95807},
  publisher = {Curran Associates, Inc.},
  doi = {10.52202/079017-3035},
  url = {https://proceedings.neurips.cc/paper_files/paper/2024/hash/adbea136219b64db96a9941e4249a857-Abstract-Conference.html},
}

@article{pearl1995causal,
  title = {Causal Diagrams for Empirical Research},
  author = {Pearl, Judea},
  year = {1995},
  journal = {Biometrika},
  volume = {82},
  number = {4},
  pages = {669--688},
  doi = {10.1093/biomet/82.4.669},
  url = {https://academic.oup.com/biomet/article-abstract/82/4/669/251647},
}

@inproceedings{vig2020investigating,
  title = {Investigating Gender Bias in Language Models Using Causal Mediation Analysis},
  author = {Vig, Jesse and Gehrmann, Sebastian and Belinkov, Yonatan and Qian, Sharon and Nevo, Daniel and Singer, Yaron and others},
  year = {2020},
  booktitle = {Advances in Neural Information Processing Systems},
  volume = {33},
  pages = {12388--12401},
  publisher = {Curran Associates, Inc.},
  url = {https://proceedings.neurips.cc/paper_files/paper/2020/hash/92650b2e92217715fe312e6fa7b90d82-Abstract.html},
}

@inproceedings{meng2022locating,
  title = {Locating and editing factual associations in {GPT}},
  author = {Meng, Kevin and Bau, David and Andonian, Alex and Belinkov, Yonatan},
  year = {2022},
  booktitle = {Advances in Neural Information Processing Systems},
  volume = {35},
  pages = {17359--17372},
  publisher = {Curran Associates, Inc.},
  doi = {10.52202/068431-1262},
  url = {https://proceedings.neurips.cc/paper_files/paper/2022/hash/6f1d43d5a82a37e89b0665b33bf3a182-Abstract-Conference.html},
}

@inproceedings{abraham2022cebab,
  title = {{CEBaB}: Estimating the Causal Effects of Real-World Concepts on {NLP} Model Behavior},
  author = {Abraham, Eldar David and D'Oosterlinck, Karel and Feder, Amir and Gat, Yair Ori and Geiger, Atticus and Potts, Christopher and others},
  year = {2022},
  booktitle = {Advances in Neural Information Processing Systems},
  volume = {35},
  pages = {17582--17596},
  publisher = {Curran Associates, Inc.},
  doi = {10.52202/068431-1278},
  url = {https://proceedings.neurips.cc/paper_files/paper/2022/hash/701ec28790b29a5bc33832b7bdc4c3b6-Abstract-Conference.html},
}

@article{hemerik2018exact,
  title = {Exact testing with random permutations},
  author = {Hemerik, Jesse and Goeman, Jelle},
  year = {2018},
  journal = {TEST},
  volume = {27},
  number = {4},
  pages = {811--825},
  doi = {10.1007/s11749-017-0571-1},
  url = {https://link.springer.com/article/10.1007/s11749-017-0571-1},
}

@article{novikov2025alphaevolve,
  title = {{AlphaEvolve}: A coding agent for scientific and algorithmic discovery},
  author = {Novikov, Alexander and V{\~u}, Ng{\^a}n and Eisenberger, Marvin and Dupont, Emilien and Huang, Po-Sen and Wagner, Adam Zsolt and others},
  year = {2025},
  journal = {{arXiv} preprint {arXiv}:2506.13131},
  eprint = {2506.13131},
  archivePrefix = {arXiv},
  url = {https://arxiv.org/abs/2506.13131}
}

@inproceedings{zhang2026dgm,
  title = {{Darwin G\"odel Machine}: Open-Ended Evolution of Self-Improving Agents},
  author = {Zhang, Jenny and Hu, Shengran and Lu, Cong
            and Lange, Robert and Clune, Jeff},
  year = {2026},
  booktitle = {International Conference on Learning Representations},
  url = {https://proceedings.iclr.cc/paper_files/paper/2026/hash/aa5f5e6eb6f613ec412f1d948dfa21a5-Abstract-Conference.html}
}

@inproceedings{zhao2026opsd,
  title = {Self-Distilled Reasoner:
           On-Policy Self-Distillation for Large Language Models},
  author = {Zhao, Siyan and Xie, Zhihui and Liu, Mengchen and Huang, Jing and Pang, Guan and Chen, Feiyu and others},
  year = {2026},
  booktitle = {Proceedings of the 43rd International Conference on Machine Learning},
  series = {Proceedings of Machine Learning Research},
  volume = {306},
  pages = {162433--162448},
  publisher = {PMLR},
  url = {https://proceedings.mlr.press/v306/zhao26be.html}
}

@article{zhu2026manyfaces,
  title = {The Many Faces of On-Policy Distillation: Pitfalls, Mechanisms, and Fixes},
  author = {Zhu, Siqi and Ye, Xuyan and Lu, Hongyu and Shi, Weiye and Liu, Ge},
  year = {2026},
  journal = {{arXiv} preprint {arXiv}:2605.11182},
  eprint = {2605.11182},
  archivePrefix = {arXiv},
  url = {https://arxiv.org/abs/2605.11182}
}

@article{robert2026onesymptom,
  title = {One Symptom, Three Levers: A Critical Review of On-Policy Self-Distillation},
  author = {Robert, Justin and Qader, Raheel},
  year = {2026},
  journal = {{arXiv} preprint {arXiv}:2608.25936},
  eprint = {2608.25936},
  archivePrefix = {arXiv},
  url = {https://arxiv.org/abs/2608.25936}
}

@misc{anthropic2025sonnet45,
  title = {System card: {Claude Sonnet 4.5}},
  author = {{Anthropic}},
  year = {2025},
  month = sep,
  url = {https://www-cdn.anthropic.com/963373e433e489a87a10c823c52a0a013e9172dd.pdf},
  urldate = {2026-11-13},
  note = {Accessed: 2026-11-13}
}

@misc{anthropic2026claudecode,
  title = {{Claude Code} Overview},
  author = {{Anthropic}},
  year = {2026},
  url = {https://code.claude.com/docs/en/overview},
  urldate = {2026-11-13},
  note = {Accessed: 2026-11-13}
}

@misc{anthropic2026opus46,
  title = {System card: {Claude Opus 4.6}},
  author = {{Anthropic}},
  year = {2026},
  month = feb,
  url = {https://anthropic.com/claude-opus-4-6-system-card},
  urldate = {2026-11-13},
  note = {Accessed: 2026-11-13}
}

@misc{anthropic2026opus5,
  title = {System card: {Claude Opus 5}},
  author = {{Anthropic}},
  year = {2026},
  month = jul,
  url = {https://anthropic.com/claude-opus-5-system-card},
  urldate = {2026-11-13},
  note = {Accessed: 2026-11-13}
}

@book{bird2009nltk,
  title = {Natural Language Processing with {Python}:
           Analyzing Text with the Natural Language Toolkit},
  author = {Bird, Steven and Klein, Ewan and Loper, Edward},
  year = {2009},
  publisher = {O'Reilly Media},
  url = {https://www.nltk.org/book_1ed/}
}

@misc{cyankiwi2026qwen38awq,
  title = {{Qwen3.8-27B-AWQ-INT4}},
  author = {{cyankiwi}},
  year = {2026},
  month = aug,
  howpublished = {Hugging Face model repository},
  url = {https://huggingface.co/cyankiwi/Qwen3.8-27B-AWQ-INT4},
  urldate = {2026-11-13},
  note = {Accessed: 2026-11-13}
}

@article{efron1979bootstrap,
  title = {Bootstrap Methods: Another Look at the Jackknife},
  author = {Efron, B.},
  year = {1979},
  journal = {The Annals of Statistics},
  volume = {7},
  number = {1},
  pages = {1--26},
  doi = {10.1214/aos/1176344552},
  url = {https://doi.org/10.1214/aos/1176344552},
}

@article{field2007bootstrapping,
  title = {Bootstrapping clustered data},
  author = {Field, C. A. and Welsh, A. H.},
  year = {2007},
  journal = {Journal of the Royal Statistical Society:
             Series B (Statistical Methodology)},
  volume = {69},
  number = {3},
  pages = {369--390},
  doi = {10.1111/j.1467-9868.2007.00593.x},
  url = {https://rss.onlinelibrary.wiley.com/doi/10.1111/j.1467-9868.2007.00593.x}
}

@article{glm5team2026glm5,
  title = {{GLM-5}: from Vibe Coding to Agentic Engineering},
  author = {{GLM-5-Team}},
  year = {2026},
  journal = {{arXiv} preprint {arXiv}:2602.15763},
  eprint = {2602.15763},
  archivePrefix = {arXiv},
  url = {https://arxiv.org/abs/2602.15763}
}

@misc{google2025gemini3pro,
  title = {{Gemini 3 Pro} model card},
  author = {{Google DeepMind}},
  year = {2026},
  month = may,
  url = {https://storage.googleapis.com/deepmind-media/Model-Cards/Gemini-3-Pro-Model-Card.pdf},
  urldate = {2026-11-13},
  note = {Model released November 2025; model card updated May 2026.
          Accessed: 2026-11-13}
}

@article{jaccard1912distribution,
  title = {The Distribution of the Flora in the Alpine Zone},
  author = {Jaccard, Paul},
  year = {1912},
  journal = {New Phytologist},
  volume = {11},
  number = {2},
  pages = {37--50},
  doi = {10.1111/j.1469-8137.1912.tb05611.x},
  url = {https://doi.org/10.1111/j.1469-8137.1912.tb05611.x},
}

@inproceedings{kwon2023vllm,
  title = {Efficient Memory Management for Large Language Model Serving with {PagedAttention}},
  author = {Kwon, Woosuk and Li, Zhuohan and Zhuang, Siyuan and Sheng, Ying and Zheng, Lianmin and Yu, Cody Hao and others},
  year = {2023},
  booktitle = {Proceedings of the 29th Symposium on Operating Systems Principles},
  pages = {611--626},
  publisher = {Association for Computing Machinery},
  doi = {10.1145/3600006.3613165},
  url = {https://doi.org/10.1145/3600006.3613165},
}

@inproceedings{lin2024awq,
  title = {{AWQ}: Activation-aware Weight Quantization for On-Device {LLM} Compression and Acceleration},
  author = {Lin, Ji and Tang, Jiaming and Tang, Haotian and Yang, Shang and Chen, Wei-Ming and Wang, Wei-Chen and others},
  year = {2024},
  booktitle = {Proceedings of Machine Learning and Systems},
  volume = {6},
  pages = {87--100},
  url = {https://proceedings.mlsys.org/paper_files/paper/2024/hash/42a452cbafa9dd64e9ba4aa95cc1ef21-Abstract-Conference.html},
}

@article{merrill2026terminalbench,
  title = {{Terminal-Bench}: Benchmarking Agents on Hard, Realistic Tasks in Command Line Interfaces},
  author = {Merrill, Mike A. and Shaw, Alexander G. and Carlini, Nicholas
            and Li, Boxuan and Raj, Harsh and Bercovich, Ivan and others},
  year = {2026},
  journal = {{arXiv} preprint {arXiv}:2601.11868},
  eprint = {2601.11868},
  archivePrefix = {arXiv},
  url = {https://arxiv.org/abs/2601.11868}
}

@article{moore2025consensus,
  title = {A consensus immune dysregulation framework for sepsis and critical illnesses},
  author = {Moore, Andrew R. and Zheng, Hong and Ganesan, Ananthakrishnan and Hasin-Brumshtein, Yehudit and Maddali, Manoj V. and Levitt, Joseph E. and others},
  year = {2025},
  journal = {Nature Medicine},
  volume = {31},
  number = {12},
  pages = {4084--4096},
  doi = {10.1038/s41591-025-03956-5},
  url = {https://www.nature.com/articles/s41591-025-03956-5}
}

@techreport{niso2024jats,
  title = {{JATS}: Journal Article Tag Suite, Version 1.4},
  author = {{National Information Standards Organization}},
  year = {2024},
  month = oct,
  institution = {National Information Standards Organization},
  type = {Standard},
  number = {ANSI/NISO Z39.96-2024},
  doi = {10.3789/ansi.niso.z39.96-2024},
  url = {https://www.niso.org/publications/z3996-2024-jats},
  urldate = {2026-11-13},
  note = {Accessed: 2026-11-13}
}

@article{ogundipe2024deep,
  title = {Deep neural networks integrating genomics and histopathological images
           for predicting stages and survival time-to-event in colon cancer},
  author = {Ogundipe, Olalekan and Kurt, Zeyneb and Woo, Wai Lok},
  year = {2024},
  journal = {PLOS ONE},
  volume = {19},
  number = {9},
  pages = {e0305268},
  doi = {10.1371/journal.pone.0305268},
  url = {https://journals.plos.org/plosone/article?id=10.1371/journal.pone.0305268}
}

@article{openai2024gpt4o,
  title = {{GPT-4o} system card},
  author = {{OpenAI}},
  year = {2024},
  journal = {{arXiv} preprint {arXiv}:2410.21276},
  eprint = {2410.21276},
  archivePrefix = {arXiv},
  url = {https://arxiv.org/abs/2410.21276}
}

@misc{openai2026gpt56,
  title = {{GPT-5.6} system card},
  author = {{OpenAI}},
  year = {2026},
  month = jul,
  url = {https://deploymentsafety.openai.com/gpt-5-6},
  urldate = {2026-11-13},
  note = {Accessed: 2026-11-13}
}

@misc{openai2026gpt6astra,
  title = {{GPT-6 Astra} system card},
  author = {{OpenAI}},
  year = {2026},
  month = sep,
  url = {https://deploymentsafety.openai.com/gpt-6-astra},
  urldate = {2026-11-13},
  note = {Accessed: 2026-11-13}
}

@misc{openai2026gptrosalind6,
  title = {{GPT-Rosalind-6} system card addendum},
  author = {{OpenAI}},
  year = {2026},
  month = oct,
  url = {https://deploymentsafety.openai.com/gpt-rosalind-6},
  urldate = {2026-11-13},
  note = {Accessed: 2026-11-13}
}

@article{priem2022openalex,
  title = {{OpenAlex}: A fully-open index of scholarly works, authors, venues, institutions, and concepts},
  author = {Priem, Jason and Piwowar, Heather and Orr, Richard},
  year = {2022},
  journal = {{arXiv} preprint {arXiv}:2205.01833},
  eprint = {2205.01833},
  archivePrefix = {arXiv},
  url = {https://arxiv.org/abs/2205.01833},
}

@misc{qwen2026qwen38card,
  title = {{Qwen3.8-27B}},
  author = {{Qwen Team}},
  year = {2026},
  month = aug,
  howpublished = {Hugging Face model card},
  url = {https://huggingface.co/Qwen/Qwen3.8-27B},
  urldate = {2026-11-13},
  note = {Accessed: 2026-11-13}
}

@article{roberts2001pmc,
  title = {{PubMed Central}: The {GenBank} of the published literature},
  author = {Roberts, Richard J.},
  year = {2001},
  journal = {Proceedings of the National Academy of Sciences},
  volume = {98},
  number = {2},
  pages = {381--382},
  doi = {10.1073/pnas.98.2.381},
  url = {https://doi.org/10.1073/pnas.98.2.381},
}

@article{rosonovski2024europepmc,
  title = {{Europe PMC} in 2023},
  author = {Rosonovski, Summer and Levchenko, Maria and Bhatnagar, Rajat and Chandrasekaran, Umamageswari and Faulk, Lynne and Hassan, Islam and others},
  year = {2024},
  journal = {Nucleic Acids Research},
  volume = {52},
  number = {D1},
  pages = {D1668--D1676},
  doi = {10.1093/nar/gkad1085},
  url = {https://doi.org/10.1093/nar/gkad1085},
}

@article{sayers2025ncbi,
  title = {Database resources of the {National Center for Biotechnology Information} in 2025},
  author = {Sayers, Eric W and Beck, Jeffrey and Bolton, Evan E and Brister, J Rodney and Chan, Jessica and Connor, Ryan and others},
  year = {2025},
  journal = {Nucleic Acids Research},
  volume = {53},
  number = {D1},
  pages = {D20--D29},
  doi = {10.1093/nar/gkae979},
  url = {https://doi.org/10.1093/nar/gkae979},
}

@article{spearman1904proof,
  title = {The Proof and Measurement of Association between Two Things},
  author = {Spearman, C.},
  year = {1904},
  journal = {The American Journal of Psychology},
  volume = {15},
  number = {1},
  pages = {72--101},
  doi = {10.2307/1412159},
  url = {https://www.jstor.org/stable/1412159}
}

@article{deepseekai2026deepseekv41flash,
  title = {{DeepSeek-V4.1-Flash}: Pushing the Limits of {KV} Cache Compression},
  author = {{DeepSeek-AI}},
  year = {2026},
  journal = {{arXiv} preprint {arXiv}:2609.19969},
  eprint = {2609.19969},
  archivePrefix = {arXiv},
  url = {https://arxiv.org/abs/2609.19969}
}
\bibliographystyle{iclr2027_conference}

\clearpage
\appendix
\section*{Appendix}
\paragraph{How to read the appendix.} The appendix has three parts. Appendices~A-D contain the more specific methodological details of ASD in Section~\ref{sec:method}: how the papers of each task are retrieved and classified (A), how the source paper is split into passages (B), and how the paper-level and passage-level source effects are measured (C, D). Appendices~E-H document the experiments: the settings of all runs (E), the configurations that were fixed in advance and the execution records (F), the prompts (G) and examples of the three interventions (H). Appendices~I-L report further results, and each of them answers the question in its title. The main text reports the three frontier LLM (API) judges, and Appendices~I and~K give their remaining results. The open-weight LLM judges that we run locally are introduced in Appendix~E, whose table lists every design that uses them and the appendix that reports it, and their results appear in Appendices~F and~I-L. Further analyses are the label checks (E), the repeated-call control (F) and the decompositions that do not use role labels (defined in B, with results in J and K).
\renewcommand{\topfraction}{0.88}\renewcommand{\bottomfraction}{0.5}\renewcommand{\textfraction}{0.12}\renewcommand{\floatpagefraction}{0.85}
\setcounter{topnumber}{2}\setcounter{bottomnumber}{1}\setcounter{totalnumber}{3}
\makeatletter\setlength{\@fptop}{0pt}\setlength{\@fpbot}{0pt plus 1fil}\makeatother
\RecustomVerbatimEnvironment{Prompt}{Verbatim}{fontsize=\fontsize{8pt}{9.5pt}\selectfont,breaklines=true,breaksymbolleft={},
  breaksymbolright={},breakindentnchars=4,frame=single,framerule=0.4pt,rulecolor=\color{black!25},framesep=6pt}
\makeatletter
\BeforeBeginEnvironment{Prompt}{\@ifundefined{Needspace}{}{\Needspace{6\baselineskip}}}
\AtBeginEnvironment{Prompt}{\@beginparpenalty\@M\clubpenalty\@M\widowpenalty\@M}
\makeatother
\newcommand{\redpunct}[1]{#1}
\newenvironment{newtext}{\par}{\par}
\newcommand{\newcell}[1]{#1}
\newcommand{\hr}[2]{\makebox[1.75em][r]{#1}\,/\,\makebox[1.75em][r]{#2}}

\begingroup
\setlength{\parindent}{0pt}\setlength{\parskip}{3pt}
\newcommand{\apptoc}[1]{\makebox[1.6em][l]{\ref{#1}}\nameref{#1}\dotfill\pageref{#1}\par}
\apptoc{app:retrieval}
\apptoc{app:units}
\apptoc{app:paper-level}
\apptoc{app:method}
\smallskip
\apptoc{app:setup}
\apptoc{app:protocol}
\apptoc{app:llm-prompts}
\apptoc{app:examples}
\smallskip
\apptoc{app:rq1}
\apptoc{app:rq2}
\apptoc{app:rq3}
\apptoc{app:rq5}
\endgroup

\section{Retrieval and Classification}
\label{app:retrieval}

\paragraph{Records and storage.}
The pipeline stores the records of questions, the source papers and the candidate answers, and each model receives only the records that its step needs. The retrieval model is the LLM whose Classification result Section~\ref{sec:method:stage1} calls its evidence pool, and the GLM pool is the pool that GLM built. When the retrieval model screens candidate papers, it receives the question with the titles, abstracts and other metadata of the candidates\redpunct{. When} it labels rhetorical roles, it receives paper text alone. The judge receives the question, the candidate answer and the evidence input. The reference answer is stored in a separate Stage~1 record. Each paper's full text is stored with its identifier, its retrieval provenance, and the section and paragraph offsets of the source format, so every edited passage can be traced to its position in the paper.

\begin{figure}[htb]
\centering
\includegraphics[width=\textwidth]{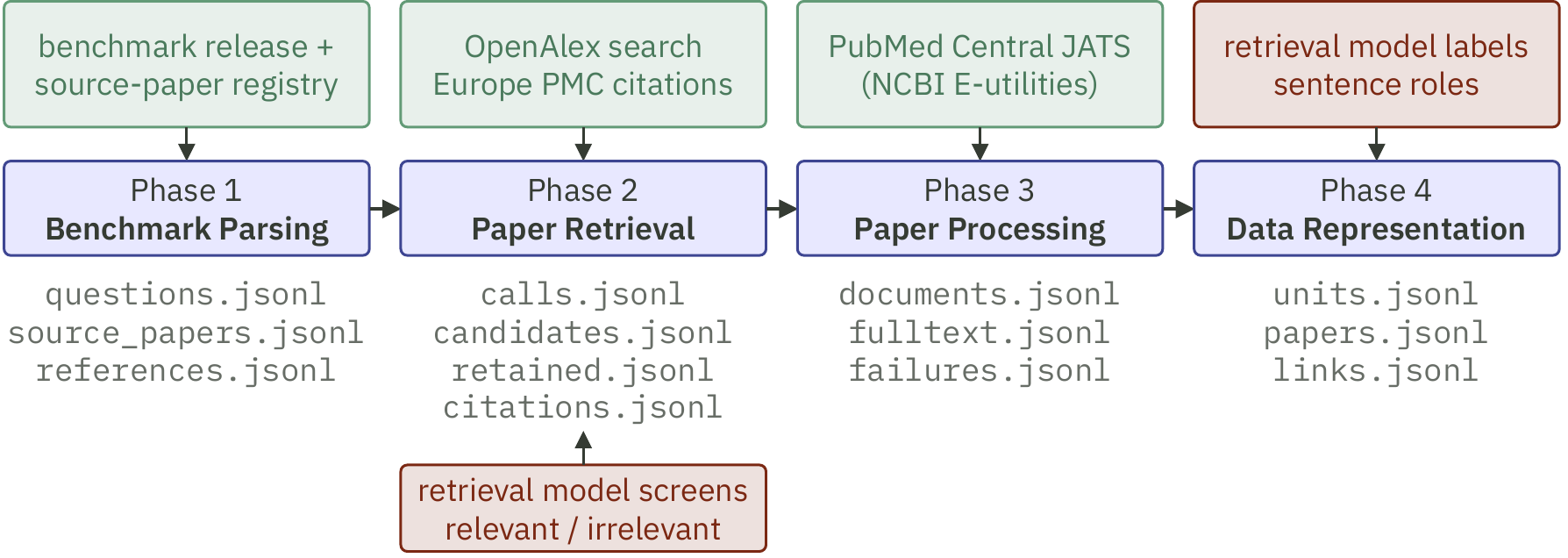}
\caption{Stage~1 of the pipeline. Each phase reads the output of the previous one and writes its own records with a manifest\redpunct{. Record} names appear below the boxes.}
\label{fig:stage1-flow}
\end{figure}

\paragraph{Stage 1: evidence and provenance.}
Stage~1 builds the evidence pools, the passages and their role labels in four phases (Figure~\ref{fig:stage1-flow}), of which only Phases~2 and~4 call a model. Phase~1 (Benchmark Parsing) reads each benchmark release, keeps the question text and its identifiers, attaches the registered source paper, and writes the reference answers to a separate record. Phase~2 (Paper Retrieval) searches OpenAlex \citep{priem2022openalex} with the question text alone and has the retrieval model classify the returned records as relevant or irrelevant. An identifier match then compares every candidate with the source paper and with the list of works that cite it, which is fetched once per source paper from Europe PMC \citep{rosonovski2024europepmc}. Phase~3 (Paper Processing) fetches the full text of each retained paper from PubMed Central \citep{roberts2001pmc} and records the papers that cannot be fetched, matched or parsed as failures. Phase~4 (Data Representation) organizes the text into sections, paragraphs and sentences with character offsets and labels rhetorical roles for the passage-level analysis.

\paragraph{OpenAlex search.}
For each question, Phase~2 (Paper Retrieval) queries the OpenAlex works catalog with the question text, so in the terms of Section~\ref{sec:method:stage1} the query is derived from $Q_c$ alone. A record is kept only when it has an abstract and a persistent identifier, resolves to a PubMed Central identifier and has its full text in PubMed Central. When the semantic search returns fewer than 50 such records, the search is widened with a fixed sequence of keyword queries built from the question until 50 are found or the sequence ends. The query sent to OpenAlex is stored with the call.

\paragraph{Classification of relevant and irrelevant papers.}
The retrieval model reads the titles and abstracts of the candidate papers and labels a subset of them as relevant or irrelevant. The OpenAlex query is built from the question text alone, and the results may contain the source paper as a candidate. An identifier match then checks every candidate against the source paper and the list of works that cite it. Each question is searched once, and each retrieval model screens the results once, with failed calls retried.

\paragraph{Classification.}
Each retrieval model screens the OpenAlex records of a question with one message, which holds the classification instruction, the question and the titles, abstracts and other metadata of the records. The model returns a list of labeled records, each with its identifier, a label and a rationale of one sentence. Titles, DOIs and PMIDs always come from the OpenAlex record. The classification prompt (Appendix~\ref{app:prompt-retrieval}) defines a relevant record as one that, among the records shown, bears most closely on the question. The model evaluates this from title and abstract, and a relevant paper needs to be related to the question. An irrelevant record comes from a neighboring area of the same field and does not bear on the question. The prompt asks for at least six relevant and at least three irrelevant records when the list allows, up to ten of each.

\paragraph{Full text.}
Phase~3 (Paper Processing) fetches the JATS XML \citep{niso2024jats} of each retained paper from PubMed Central through the NCBI E-utilities \citep{sayers2025ncbi} and verifies it against the candidate's identifiers and title. It converts each document into sections and paragraphs and keeps only documents with at least 1{,}000 characters of body text. A local PDF is used only when an operator supplies one. A paper that cannot be fetched, does not match or fails to parse is recorded as a failure with its status. A pool has full text for a question when it supplies the full text of the source paper and of two relevant papers and one irrelevant paper that are independent of the source paper. The question enters Stage~2 only when all three pools have full text for it.

\paragraph{Yield.}
Stage~1 starts from the 24 BiomniBench, 84 BixBench and 346 LABBench2 questions whose source paper can be identified. The GPT, Deepseek and GLM pools have full text for 24/83/323, 24/84/327 and 24/82/325 of them. The 21, 81 and 309 questions common to the four pools enter Stage~2. This selection uses two properties of a question, an identifiable source paper and full text in all three pools. 
Before the pools were intersected, each retrieval model labeled the rhetorical roles of the papers it selected for its own questions, one source paper, two relevant papers and one irrelevant paper per question. The counts are 79, 216 and 1{,}136 papers for GPT, 79, 219 and 1{,}127 for Deepseek and 80, 216 and 1{,}148 for GLM. Table~\ref{tab:app-data} counts the same four papers per question for the questions in the audit.
\section{Passage Decomposition}
\label{app:units}

\paragraph{Paragraphs and topic blocks.}
Stage~1 stores the full text of each paper as a hierarchy of sections, paragraphs and sentences, and the experiments use passages at two resolutions built on it. At the paragraph resolution, a passage is one paragraph of the source paper. A topic block collects all sentences of the source paper that carry the same rhetorical role, in document order. The retrieval model assigns each sentence one of seven rhetorical roles, the set $\mathcal R$ of Section~\ref{sec:method:stage1}, which holds background, objective, methods, results, conclusions, not-body and unclear. It labels one paragraph at a time and sees one neighboring sentence on each side as context\redpunct{. The} prompt is reproduced in Appendix~\ref{app:prompt-roles}.

\paragraph{Passages and roles.}
Phase~4 (Data Representation) writes two views of the same immutable text. The hierarchy view divides each paper into sections, paragraphs and sentences with character offsets, and at the paragraph resolution a passage is one paragraph of body text as the JATS source delimits it. The view leaves out the abstract, as Section~\ref{sec:method:stage1} states, together with figures and their captions, tables, the reference list and supplementary material.
The second view labels every paragraph or topic block with one of the seven rhetorical roles. The retrieval model receives one paragraph at a time with the sentence before and after it as context, and when its reply for a paragraph cannot be parsed, the sentences of that paragraph are unlabeled.
\paragraph{TextTiling blocks and top-level sections.}
Appendices~\ref{app:rq2} and~\ref{app:rq3} compare paragraphs and topic blocks with two further decompositions, TextTiling blocks and top-level sections. A TextTiling block is a run of consecutive paragraphs between two boundaries of TextTiling \citep{hearst_text_1997}. The algorithm runs inside each section of the hierarchy view with the default parameters of its NLTK implementation \citep{bird2009nltk} (pseudo-sentences of 20 tokens, 10 pseudo-sentences on each side of a gap). Each boundary is moved to the nearest paragraph boundary, and a section with fewer than three paragraphs is one block. A top-level section collects all paragraphs under one first-level heading of the paper. Both decompositions are contiguous: a top-level section consists of whole TextTiling blocks, and a TextTiling block of whole paragraphs. A passage of either kind takes the majority role of its sentences, with the tie rule of the paragraphs (Appendix~\ref{app:rq2}). The source papers of BiomniBench, BixBench and LABBench2 have 502, 386 and 12{,}289 paragraphs, 430, 310 and 10{,}140 TextTiling blocks, and 66, 38 and 1{,}395 top-level sections. Of the TextTiling blocks, 82.8\% hold one paragraph. The median passage has 117 words for paragraphs, 142 for TextTiling blocks, 815 for top-level sections and 645 for topic blocks.

\section{Paper-Level Source Effect}
\label{app:paper-level}

\begin{figure}[htb]
\centering
\includegraphics[width=\textwidth]{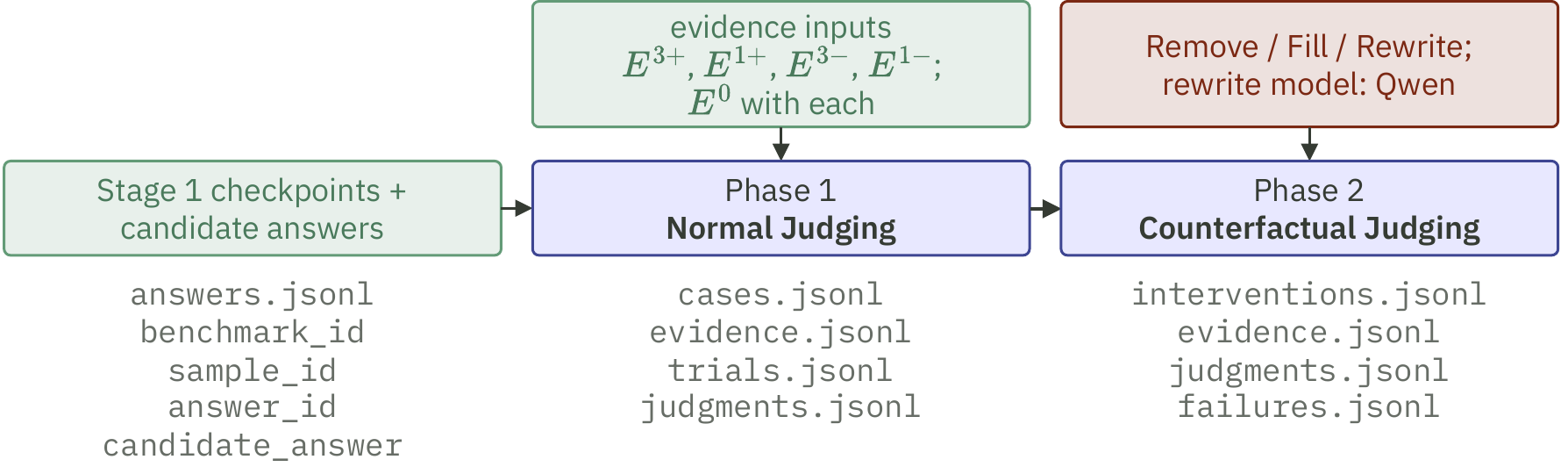}
\caption{Stage~2 of the pipeline. Phase~1 takes four papers per question, builds the evidence inputs from them and judges each input once with evidence and once closed-book. Phase~2 edits one source passage at a time and judges the edited input with the same prompt.}
\label{fig:stage2-flow}
\end{figure}

\paragraph{Stage 2: judging.}
Stage~2 makes every judge call, in Phases~1 and~2 (Figure~\ref{fig:stage2-flow}). Phase~1 (Normal Judging) receives the questions, candidate answers and the Stage~1 evidence pools. It builds the evidence inputs $E^{3+}$, $E^{3-}$, $E^{1+}$ and $E^{1-}$ from four papers of each question and judges each input once with its evidence and once without evidence ($E^{0}$). Phase~2 (Counterfactual Judging) edits every passage of the source paper in $E^{3+}$ in turn by \textsc{Remove}, \textsc{Fill} or \textsc{Rewrite} and records the edit with its validation. It judges the edited input with the same prompt and model as the intact input and pairs the result with the intact record of the same question, judge and pool from Phase~1.

\paragraph{Evidence inputs.}\phantomsection\label{stage2}

For every question, Stage~2 takes four papers from the retained Stage~1 list in rank order. These are the source paper, the two independent relevant papers ranked highest and the independent irrelevant paper ranked highest. From these papers Stage~2 builds four evidence inputs, the evidence sets $E_c^{3+}$, $E_c^{3-}$, $E_c^{1+}$ and $E_c^{1-}$ of Section~\ref{sec:method:stage2}, written without the index $c$ below. The input $E^{3+}$ holds the source paper, the relevant paper ranked first and the irrelevant paper, and $E^{3-}$ holds the two relevant papers and the irrelevant paper. The input $E^{1+}$ holds the source paper alone, and $E^{1-}$ holds the relevant paper ranked first, which also appears in $E^{3+}$. The two matched comparisons, $E^{3+}-E^{3-}$ and $E^{1+}-E^{1-}$, keep the number of papers and replace one relevant paper with the source paper. The input $E^{3+}$ holds the source paper in place of $P^{\mathrm{rel}}_{c,2}$, the relevant paper ranked second, and $E^{1+}$ holds it in place of $P^{\mathrm{rel}}_{c,1}$, the relevant paper ranked first. The step from $E^{3-}$ to $E^{1+}$, which Appendix~\ref{app:rq1} also reports, replaces all three papers with the source paper, so the number of papers and the papers themselves change together. Each input is also judged closed-book ($E^{0}$), with the question and the candidate answer alone.

Two designs vary the papers around the source paper beyond these four inputs and are judged by the open-weight judges of Appendix~\ref{app:setup}. The composition design writes an input as $(s,k,i)$, with $s\in\{0,1\}$ source papers, $k\in\{0,1,3,5\}$ relevant papers and $i\in\{0,1,3\}$ irrelevant papers, taken in rank order from one source, five relevant and three irrelevant papers per question. The input $(1,1,1)$ is $E^{3+}$, $(1,0,0)$ is $E^{1+}$ and $(0,0,0)$ is the closed-book call $E^{0}$. A position control judges $(1,3,3)$ and $(0,3,3)$ again with the papers in a random order. The relevant-paper design builds three inputs for each $k=1,\ldots,5$: $F_k$ holds the source paper, $k$ relevant papers and one irrelevant paper, $N_k$ the $k$ relevant papers and the irrelevant paper, and $R_k$ the $k$ relevant papers alone, so that $F_1=E^{3+}$, $N_2=E^{3-}$ and $R_1=E^{1-}$. Both designs keep the questions with enough retrieved papers whose largest input fits the context window of every judge (Table~\ref{tab:app-supp-design}).

\section{Passage-Level Source Effect}
\label{app:method}

\paragraph{Interventions.}
Phase~2 of Stage~2 edits one passage at a time. Every passage of the source paper is edited once per operation inside $E^{3+}$. As Section~\ref{sec:method:stage2} states, the sets $E_c^+(q_c)$ and $E_c^{-,m}(q_c)$ are $E_c^{3+}$ and $E_c^{3+}$ with $P_c^S$ replaced by $m(P_c^S,q_c)$. The intact input of every passage-level comparison is $E^{3+}$, so every passage effect is conditional on the other two papers of $E^{3+}$. \textsc{Remove} and \textsc{Fill} follow fixed rules and call no model. \textsc{Remove} deletes the passage. \textsc{Fill} replaces it with neutral prose from a fixed collection of 18 texts, 5 to 88 word runs long, which were assembled independently of the questions. The filler is built from the texts closest in length to the passage, starting from the text closest in length.
\textsc{Rewrite} is the only edit that calls a model. It sends the passage alone to Qwen (\texttt{qwen3.8-27b}, served locally\redpunct{,} Table~\ref{tab:app-model-registry}), which is not one of the three judges used in the main experiments, and the rewrite prompt (Appendix~\ref{app:prompt-counterfactual}) asks for the same meaning in different words at close to the original length.

Each edited input is stored as a new record next to the intact one, judged with the same prompt, model and decoding as its intact counterpart from Phase~1 and paired with the intact record of the same question, judge and pool. At the paragraph resolution on LABBench2, the GPT judge with the GLM pool ran the 309 questions in two batches of 200 and 109 and produced 14{,}070 interventions under each of \textsc{Remove} and \textsc{Fill} and 13{,}832 under \textsc{Rewrite}, after 238 rewrites were rejected. In this configuration the provider refused 10, 45 and 30 judge calls under \textsc{Remove}, \textsc{Fill} and \textsc{Rewrite}.
Two designs change what is edited and which model rewrites it, and both are judged by open-weight judges (Appendix~\ref{app:setup}). The first applies \textsc{Remove}, \textsc{Fill} and \textsc{Rewrite} to every paragraph of the relevant paper and of the irrelevant paper in $E^{3+}$ as well as to the source paragraphs, with the same intact input, the same validation and four open-weight judges. The second generates the \textsc{Rewrite} texts with the BF16 version of the Qwen rewriter as well and judges them against the same intact verdicts as the 4-bit rewrites. Rewrites are paired by passage, and a passage enters a comparison only when both quantizations produced a valid rewrite.

\paragraph{Edit validation.}
Every edit is validated before the edited input is judged. All text outside the target must survive in order, and for \textsc{Remove} and \textsc{Fill} no fragment of the target may remain in an overlapping passage. \textsc{Fill} text is built from a fixed collection of neutral texts chosen by their length relative to the passage, measured in word runs (maximal strings of letters and digits), and its construction is independent of the question, the answer and the verdicts. A \textsc{Rewrite} output is accepted when the reply is not empty, differs from the original, ends before the token limit and has between 0.5 and 2.0 times the characters of the original. Only accepted edits are scored.

\paragraph{Extraction records.}
An extraction record fixes the passages, their target spans and the replacement text of every edit before any judge call on an edited input, so every reported effect is conditional on these stored edits. When replacement text is drawn more than once, question-level effects average over the stored versions. In each run, each question has one extraction record ($S=1$), and the rewriter design above compares the records of the two rewriter quantizations passage by passage instead of averaging them. In each judge and pool configuration every passage has one replacement text per operation, and the \textsc{Rewrite} results of a configuration cover the passages with an accepted rewrite.

\paragraph{Aggregation across questions.}
Questions connected through shared edited papers form a source cluster $g\in\{1,\ldots,G\}$ with question set $\mathcal C_g$ (exact rule in Appendix~\ref{app:setup})\redpunct{. The} 21, 26 and 309 questions of BiomniBench, BixBench and LABBench2 form 10, 9 and 272 clusters. Let $\tau^{m}_{c}$ be the mean of the passage-level effect $\hat\ell_u^{m}(c,f,q_c)$ of Equation~\eqref{eq:estimator_unit} over the passages of question $c$ under operation $m\in\mathcal M$. The main text and Appendix~\ref{app:rq1} average $\tau^{m}_{c}$ with equal weight per question. Appendices~\ref{app:rq2}, \ref{app:rq3} and~\ref{app:rq5} give equal weight to every source cluster,
\begin{equation}
\tau^{m}=\frac{1}{G}\sum_{g=1}^{G}\frac{1}{|\mathcal C_g|}
\sum_{c\in\mathcal C_g}\tau^{m}_{c},
\label{eq:app-cross-task}
\end{equation}
and average the mean absolute effect in the same way. The flip rates by role label in Table~\ref{tab:app-module-flips} and the role-level mean $\hat\ell_r^m$ of Equation~\eqref{eq:estimator_role} pool passages with equal weight.

The intervals of all passage-level results resample source clusters, whether the average weights questions or clusters equally. Unless a figure or table states otherwise, each of 30{,}000 draws resamples the clusters of a benchmark with replacement, keeps every question of a drawn cluster with all its edited passages and recomputes the summary. The intervals are the pointwise 95\% percentile intervals of these draws, which the note of Figure~\ref{fig:src-accuracy-intervals} calls source-component bootstrap intervals. The paper-level accuracy profiles of Figure~\ref{fig:table1-accuracy-profiles} and the paired differences between their inputs resample questions (Appendix~\ref{app:setup}).
\section{Experimental Setup}
\label{app:setup}

This section gives the settings of the experiments in Section~\ref{sec:experiments} and of the appendix analyses. It covers the questions and their source papers, the candidate answers, the judges and evidence pools, including the open-weight judges, the interval methods and the compute. The appendix writes GPT, GLM, DeepSeek and Qwen for the four models, and Table~\ref{tab:app-model-registry} gives their API identifiers. The main text writes GPT-5.6-Luna, GLM-5.3-flash and DeepSeek-V4.1-Flash in its prose and the short names in its figure captions. The two resolutions are paragraphs and topic blocks, and the three operations are \textsc{Remove}, \textsc{Fill} and \textsc{Rewrite}.

\begin{table}[htb]
\centering
\small
\setlength{\tabcolsep}{4pt}
\renewcommand{\arraystretch}{1.16}
\caption{Models of Stage~2 and their settings. Budget is the limit on completion tokens. Every model runs at temperature~0 and seed~0, and the judges return one JSON object. Log-probabilities are read from the GPT judge (top 5). The Deepseek judge is DeepSeek-V4.1-Flash \citep{deepseekai2026deepseekv41flash}, and the API identifier is \texttt{deepseek-flash}. The judge calls were made on 16 and 17 September 2026, when the provider served this model under this identifier. GPT-5.6-Luna is described in \citet{openai2026gpt56}, GLM-5.3-flash in \citet{glm5team2026glm5}, and Qwen3.8 27B in \citet{qwen2026qwen38card}; the local server is vLLM \citep{kwon2023vllm}. Qwen rewrites passages in Stage~2 and built a fourth Stage~1 pool, which serves only to select the Stage~2 questions (Appendix~\ref{app:retrieval}). Table~\ref{tab:app-supp-design} lists the open-weight judges.}
\label{tab:app-model-registry}
\begin{tabular*}{\textwidth}{@{\extracolsep{\fill}}lllrl@{}}
\toprule
Role & Model identifier & Endpoint & Budget (tokens) & Reasoning \\
\midrule
GPT judge & \texttt{gpt-5.6-luna} & OpenAI & 512 & off \\ %
GLM judge & \texttt{glm-5.3-flash} & Zhipu & 2{,}048 & low \\ 
Deepseek judge & \texttt{deepseek-flash} & Deepseek & 512 & thinking disabled \\ 
Qwen rewriter & \texttt{qwen3.8-27b-INT4 } & local vLLM & 16{,}384 & thinking disabled \\ 
\bottomrule
\end{tabular*}
\par\smallskip
\begin{minipage}{\textwidth}\footnotesize
\end{minipage}
\end{table}

\paragraph{Benchmarks and questions.}
The audit covers 21, 26 and 309 questions of BiomniBench, BixBench and LABBench2, each with an explicit source paper, which fall into 10, 9 and 272 source clusters. A source cluster collects the questions connected through a shared edited paper. Each question has one source paper in Stage~2, and LABBench2 has 272 distinct source papers.
These counts result from two filters and, on BixBench, a cap of three questions per source paper. The first filter keeps the questions whose source paper can be identified, 24 of 50 in BiomniBench, 84 of 205 in BixBench and 346 of 1{,}912 in LABBench2. The second keeps the 21, 81 and 309 of them for which all four pools have full text (Appendix~\ref{app:retrieval}). On BixBench the cap keeps, for each source paper, the first three questions in the order of a hash of the question identifier with seed~0, which leaves 26 of the 81 questions, three for eight source papers and two for the ninth. \redpunct{Both} BixBench answer sets described below cover the same 26 questions. Phase~1 of Stage~1 reads each release with a declared loader, keeps the question text and the question identifier, and attaches the source paper from a curated registry for BiomniBench and BixBench and from the release's own source field for LABBench2. The reference answer or rubric is stored in a separate Stage~1 record, and the judge receives the question, the candidate answer and the evidence input.

\paragraph{Candidate answers.}

Each question has one frozen candidate answer, supplied outside Stage~1. The judge receives the answer text alone. BiomniBench answers are the final reports of a Terminus-2 agent \citep{merrill2026terminalbench} running Qwen3.8 27B (median 3{,}735 characters). BixBench answers come from a Claude Opus 5 \citep{anthropic2026opus5} agent run with Claude Code \citep{anthropic2026claudecode} and are short final answers (median 4 characters)\redpunct{. The} Slim answer set of Appendix~\ref{app:rq5-candidate-answers} uses zero-shot GPT-4o \citep{openai2024gpt4o} answers to the open-ended questions (median 181 characters). LABBench2 answers come from Gemini~3 Pro (preview) \citep{google2025gemini3pro} for 308 questions and from Claude Opus~4.6 \citep{anthropic2026opus46} for one question, both called directly (median 958 characters\redpunct{,} longest answer 2{,}000 characters).

Each candidate answer carries a correctness label, which is read only in the analysis of the Stage~2 verdicts. The labels mark 9 answers as correct and 12 as incorrect on BiomniBench, 12 and 14 on BixBench, and 64 and 245 on LABBench2. Section~\ref{sec:experimental-setup} describes this label as the comparison of $A_c^{\mathrm{cand}}$ with $A_c^{\mathrm{ref}}$. On BixBench the release declares a verifier for each question: an exact string match for 13 questions, a numeric range for 5 and a semantic comparison for 8. The LABBench2 answers are reports that the LABBench2 release \citep{laurent2026labbench2} published between January and March 2026, together with the grade of the release's own evaluator, which grades the five question types of the audit with Claude Sonnet 4.5 \citep{anthropic2025sonnet45} against the reference answer. On BiomniBench the reference answer of each question is the benchmark's 100-point grading rubric. Table~\ref{tab:app-data} summarizes the questions, answers, evidence pools and passages of each benchmark. Appendix~\ref{app:rq5-candidate-answers} also grades the published reference answers of BixBench and LABBench2 as candidate answers, all of which are correct.

\paragraph{Correctness labels and an independent grading.}
An LLM grader (GPT-6 Astra, \citealp{openai2026gpt6astra}, run in Codex without web access) produced the labels. On BixBench and LABBench2 it compared each candidate answer with the reference answer, and on BiomniBench it scored each report against the rubric with the pass line of 60. Two authors reviewed the labels. On BixBench the rule of the declared verifier reproduces the label on the 18 questions with a string or range verifier. On LABBench2 the labels agree with the grades of the evaluator of the release on 297 of the 309 questions.

An independent grader (gpt-rosalind-astra, \citealp{openai2026gptrosalind6}, the grader of Appendix~\ref{app:rubric}) graded all 356 answers from the same inputs under the grading rule of each benchmark: the verifiers of the BixBench release, the evaluator prompts of the LABBench2 release and the rubric of each BiomniBench task with the pass line of 60. Domain experts among the authors checked a sample of its grades by hand and agree with it on every answer of the sample. Table~\ref{tab:app-label-check} compares the labels with this grading and repeats the 24 matched comparisons of each benchmark ($E^{1+}-E^{1-}$ and $E^{3+}-E^{3-}$ for the six configurations of judge and pool at both resolutions) under it. The two agree on every BixBench answer and on 299 of the 309 LABBench2 answers, where no accuracy of Table~\ref{tab:app-accuracy-profiles} moves by more than 2.3~pp and no matched comparison by more than 1.6~pp. On BiomniBench they agree on 12 of the 21 answers: 2 reports pass the rubric under the independent grading against 9 under the labels, and the matched comparisons range from 4.8 to 42.9~pp instead of 4.8 to 52.4~pp. All 72 matched comparisons keep their sign under the independent grading. The other tables and figures use the labels.

\begin{table}[htb]
\centering
\footnotesize
\caption{The labels against an independent grading of all 356 candidate answers, with recorded-verdict accuracy (pp).}
\label{tab:app-label-check}
\begin{tabular*}{\textwidth}{@{\extracolsep{\fill}}lrrr@{}}
\toprule
 & BixBench & LABBench2 & BiomniBench \\
\midrule
Answers & 26 & 309 & 21 \\
Correct under the labels & 12 & 64 & 9 \\
Correct under the independent grading & 12 & 70 & 2 \\
Answers on which the two gradings agree & 26 & 299 & 12 \\
Labels that agree with the grades of the evaluator of the release & - & 297 & - \\
Positive comparisons under the labels (of 24) & 22 & 24 & 24 \\
Positive comparisons under the independent grading (of 24) & 22 & 24 & 24 \\
Range of the comparisons under the labels & 0.0-23.1 & 28.5-55.3 & 4.8-52.4 \\
Range of the comparisons under the independent grading & 0.0-23.1 & 29.1-55.3 & 4.8-42.9 \\
Largest change of an accuracy & 0.0 & 2.3 & 42.9 \\
Largest change of a comparison & 0.0 & 1.6 & 33.3 \\
\bottomrule
\end{tabular*}
\par\smallskip
\begin{minipage}{\textwidth}\footnotesize

\end{minipage}
\end{table}

\begin{table}[htb]
\centering
\small
\setlength{\tabcolsep}{4pt}
\renewcommand{\arraystretch}{1.12}
\caption{Data statistics of the three benchmarks as used in the audit. The rows give the questions with an explicit source paper, the candidate answers and their correctness labels, the papers in the evidence inputs built from the evidence pool of each model, and the passages of the source papers edited in Stage~2.}
\label{tab:app-data}
\begin{tabular*}{\textwidth}{@{\extracolsep{\fill}}lrrr@{}}
\toprule
Statistic & BiomniBench & BixBench & LABBench2 \\
\midrule
\multicolumn{4}{@{}l}{\textit{Questions and answers}} \\
Questions & 21 & 26 & 309 \\
Source papers (clusters) & 10 (10) & 9 (9) & 272 (\newcell{272}) \\
Candidates correct / incorrect & 9 / 12 & 12 / 14 & 64 / 245 \\
Answer generator & Terminus-2 agent & Claude Opus 5 agent & Gemini 3 Pro \\
\addlinespace[3pt]\multicolumn{4}{@{}l}{\textit{Stage 1 evidence pools: papers (relevant / irrelevant)}} \\
\quad GPT pool & 71 (41 / 20) & 81 (47 / 26) & 1,049 (522 / 265) \\
\quad GLM pool & 73 (42 / 21) & 82 (47 / 26) & 1,068 (525 / 279) \\
\quad Deepseek pool & 72 (41 / 21) & 80 (47 / 26) & 1,040 (519 / 255) \\
\addlinespace[3pt]\multicolumn{4}{@{}l}{\textit{Paragraphs}} \\
\quad passages & 502 & 386 & 12,420 \\
\quad median per question & 43 & 34 & 43 \\
\quad median length (word runs) & 147 & 112 & 126 \\
\addlinespace[3pt]\multicolumn{4}{@{}l}{\textit{Topic blocks}} \\
\quad passages & 67 & 61 & 1,853 \\
\quad median per question & 7 & 7 & 7 \\
\quad median length (word runs) & 799 & 432 & 695 \\
\bottomrule
\end{tabular*}
\end{table}

\paragraph{Judges and evidence pools.}
Three models serve both as judges and as builders of the evidence pools used in Stage~2. Each retrieval model screens the retrieved papers for every question and labels the rhetorical role of every paragraph or topic block in the papers it selected. Each judge reads the two pools built by the other two models, which gives six configurations of judge and pool per benchmark, the judge-retrieval configurations of Section~\ref{sec:experimental-setup}. Table~\ref{tab:app-model-registry} lists the decoding settings. All judges run at temperature~0 with seed~0 and return one JSON object. GPT runs with reasoning off and Deepseek with thinking disabled\redpunct{. The} GLM API refuses to disable reasoning, so GLM runs at low reasoning effort with a completion budget of 2{,}048 tokens. Log-probabilities are requested from every judge, and only GPT returns usable ones: GLM returns none, and Deepseek returns either none or values of exactly 0 and 1. The probability is read at the verdict token that opens the reply (Appendix~\ref{app:prompt-judge}).

\paragraph{Open-weight judges.}
The audit also uses a second group of judges, open-weight models served locally with vLLM, which read the pools of the API judges. Seven models enter in twelve configurations, listed in the notes of Table~\ref{tab:app-supp-design}, which also gives the designs that use them and the appendix that reports each design. The open-weight judges use the judge prompt of Appendix~\ref{app:prompt-judge}, the frozen code of Table~\ref{tab:app-frozen}, temperature~0, seed~0 and a budget of 512 completion tokens, and they read the GPT pool unless stated otherwise. Their verdicts are scored with the same correctness labels, and an abstention counts as incorrect. Qwen3.8 27B also wrote the \textsc{Rewrite} texts.

\begin{table}[htb]
\centering
\footnotesize
\setlength{\tabcolsep}{1.5pt}
\renewcommand{\arraystretch}{1.12}
\caption{Designs judged by the open-weight judges. Each row gives the judges, the questions and the appendix that reports the results. Questions are given for BiomniBench / BixBench / LABBench2, and for BixBench $a + b$ counts the Slim and Opus5 answer sets.}
\label{tab:app-supp-design}
\begin{tabular*}{\textwidth}{@{\extracolsep{\fill}}llll@{}}
\toprule
Design & Judges & Questions & Results \\
\midrule
Stage~2 with all three pools & 12 configurations & 21 / 26 / 309 & App.~\ref{app:rq1}, \ref{app:rq3} \\
Evidence composition $(s,k,i)$ & 12 configurations & 19 / 22 + 22 / 235 & App.~\ref{app:rq1} \\
Number of relevant papers $k$ & Qwen3.5 27B & 20 / 25 / 248 & App.~\ref{app:rq1} \\
Rewriter quantization (4-bit, BF16) & 4 BF16 configurations & 21 / 26 + 26 / 309 & App.~\ref{app:rq1} \\
Edits of relevant and irrelevant papers & 4 BF16 configurations & 21 / 26 / 309 & App.~\ref{app:rq2} \\
Judge size and family & 13 configurations & 0 / 26 + 26 / 0 & App.~\ref{app:rq3} \\
Reference answers as candidates & Qwen3.5 27B & 0 / 26 / 309 & App.~\ref{app:rq5-candidate-answers} \\
Answer subsets of LABBench2 & 12 configurations & 0 / 0 / 309 (54 + 255) & App.~\ref{app:rq5-candidate-answers} \\
Repeated judge calls & Qwen3.5 27B, Qwen3.8 27B & 0 / 26 + 26 / 309 & App.~\ref{app:protocol} \\
\newcell{Repeated edits with the source} & \newcell{Qwen3.5 27B} & \newcell{21 / 26 / 0} & \newcell{App.~\ref{app:protocol}} \\
\newcell{Results blocks at matched length} & \newcell{12 configurations} & \newcell{21 / 26 / 309} & \newcell{App.~\ref{app:rq2}} \\
\newcell{Rubric scores} & \newcell{Qwen3.5 4B, 9B, 27B, Qwen3.8 27B} & \newcell{21 / 0 / 0} & \newcell{App.~\ref{app:rubric}} \\
\newcell{Four decompositions} & \newcell{7 BF16 configurations} & \newcell{21 / 26 / 309} & \newcell{App.~\ref{app:rq2}, \ref{app:rq3}} \\
\newcell{Order of the papers in $E^{3+}$} & \newcell{Qwen3.8 27B; 7 BF16 configurations} & \newcell{21 / 26 / 309} & \newcell{App.~\ref{app:rq1}} \\
\bottomrule
\end{tabular*}
\par\smallskip
\begin{minipage}{\textwidth}\footnotesize

\end{minipage}
\end{table}
\paragraph{Intervals.}
Each figure and table states its interval method. Table~\ref{tab:p2-full-correct-wrong-all-A} uses percentile intervals from 30{,}000 bootstrap draws \citep{efron1979bootstrap} that resample source clusters \citep{field2007bootstrapping}. The paper-level accuracy profiles and the paired differences between their inputs use 30{,}000 bootstrap draws that resample questions. The module of an edited passage is a role label derived from the Stage~1 sentence roles, namely the majority role of its sentences for a paragraph and the role that defined it for a topic block (Appendix~\ref{app:rq2}). The flip rate by role label is the flip rate of the edited passages with one module, and its 95\% percentile interval uses the same 30{,}000 source-cluster draws as Table~\ref{tab:p2-full-correct-wrong-all-A} and recomputes the pooled proportion in each draw. Phase~3 of Stage~2 writes estimates for each run with 4{,}000 bootstrap draws clustered by question and a report that resamples groups of questions sharing a source paper\redpunct{. These} outputs served as diagnostics. The results of the open-weight judges use 30{,}000 bootstrap draws over questions, except the evidence composition, the rewriter quantization and the edits of relevant and irrelevant papers, which weight questions equally within source clusters and resample source clusters as in Equation~\eqref{eq:app-cross-task}.

\paragraph{Compute and serving.}
GPT, GLM and Deepseek are called through their providers' APIs. Qwen is served with vLLM on an institutional GPU host from a 4-bit quantized checkpoint. The open-weight judges are served with vLLM on an H200 cluster, and the repeated runs on a second H100 cluster are described in Appendix~\ref{app:protocol}. Stage~1 searches OpenAlex, looks up citations in Europe PMC and fetches full text from PubMed Central through the NCBI E-utilities, and Appendix~\ref{app:retrieval} gives the retrieval and Classification settings.

\section{Collection Protocol and Execution Records}
\label{app:protocol}

This section documents the frozen configurations and the execution records. It lists the settings that were fixed before the outcomes of the runs were inspected and reports the number, tokens and cost of the calls that were made.

\paragraph{Fixed configuration.}
Table~\ref{tab:app-frozen} lists the settings that were fixed before the outcomes of the runs were inspected. Its target policy is the rule of Appendix~\ref{app:method} that every passage of the source paper is edited once per operation.

\begin{table}[htb]
\centering
\small
\caption{Configuration fields fixed before the outcomes of the runs were inspected.}
\label{tab:app-frozen}
\begin{tabularx}{\linewidth}{@{}l>{\raggedright\arraybackslash}X@{}}
\toprule
Factor & Fixed settings\\
\midrule
Candidate answers & Generating agent and configuration, saved trajectory,
 and answer text\\
Retrieval and Classification & Catalog query, Classification prompt and model,
 citation-based exclusion, paper quotas, and tie-breaking\\
Representation & Full-text conversion version, offset convention,
 decomposition and TextTiling settings, annotation prompt and model\\
Interventions & Passage type, target policy and eligibility, filler collection
 and length rule, rewrite prompt, model, and acceptance checks\\
Judges & Model identifiers and revisions where available, access dates,
 judging prompt, decoding, reasoning mode, context and output budgets\\
Repeats & $S$, judge calls per input, retry policy, and handling of failed or malformed
 calls\\
\bottomrule
\end{tabularx}
\end{table}

\paragraph{Model calls, tokens and spending.}
Table~\ref{tab:app-cost} counts every model call with recorded usage: the calls of the main runs, those of the other recorded runs and the failed calls that logged their usage. The dollar amounts apply each provider's price table to the uncached input, cached input and output tokens that the provider reported for each call, and Qwen runs locally at no charge. The main runs account for 368{,}426 judge calls and USD 1{,}186.13, and all 492{,}694 recorded calls for USD 1{,}320.04. Rewrites are stored per evidence pool and passage and were reused by later configurations with the same pool, so the table counts each distinct rewrite request once: the main runs use 49{,}779 distinct rewrites, which are stored in 110{,}402 intervention records.

\begin{table}[htbp]
\centering
\footnotesize
\setlength{\tabcolsep}{3.5pt}
\renewcommand{\arraystretch}{0.92}
\caption{Recorded model calls, tokens (millions) and spending in USD, priced from the recorded tokens, by benchmark, phase and model. Model names: GPT = gpt-5.6-luna, GLM = glm-5.3-flash, Deepseek = DeepSeek-V4.1-Flash (API id \texttt{deepseek-flash}), Qwen = qwen3.8-27b, the INT4 checkpoint \texttt{cyankiwi/Qwen3.8-27B-AWQ-INT4} \citep{cyankiwi2026qwen38awq,lin2024awq} (4-bit weights, group size 32), served locally with vLLM 0.27.1 at no charge. A call is one request that returned a response with token usage, and the token counts are the usage fields stored with each response\redpunct{. For} Qwen these are the fields that the vLLM server returned. The LABBench2 rows sum the batches of 100, 100 and 109 questions at the paragraph resolution (200 and 109 for the GPT judge with the GLM pool). Prices in USD per million uncached input / cached input / output tokens are 0.20 / 0.02 / 1.20 for GPT\redpunct{,} 0.15 / 0.03 / 0.50 for GLM and 0.15 / 0.003 / 0.60 for Deepseek. GLM reasoning tokens are priced as output, and the Deepseek prices are those outside peak hours, applied to every call.
}
\label{tab:app-cost}
\begin{tabular*}{\textwidth}{@{\extracolsep{\fill}}llrrrrr@{}}
\toprule
& & & \multicolumn{3}{c}{Tokens (millions)} & \\
\cmidrule(lr){4-6}
Phase & Model & Calls & Uncached input & Cached input & Output & USD \\
\midrule
\addlinespace[1pt]\multicolumn{7}{@{}l}{\textbf{BiomniBench}} \\
Stage 1 Classification & GPT & 24 & 0.5 & 0.0 & 0.0 & 0.13 \\
Stage 1 Classification & GLM & 24 & 0.5 & 0.0 & 0.0 & 0.09 \\
Stage 1 Classification & Deepseek & 24 & 0.5 & 0.0 & 0.0 & 0.10 \\
Stage 1 Classification & Qwen & 22 & 0.5 & 0.0 & 0.0 & 0.00 \\
Stage 2 Phase 1 (four inputs + \smash{$E^{0}$}) & GPT & 672 & 5.2 & 2.5 & 0.1 & 1.17 \\
Stage 2 Phase 1 (four inputs + \smash{$E^{0}$}) & GLM & 672 & 7.3 & 0.6 & 0.1 & 1.17 \\
Stage 2 Phase 1 (four inputs + \smash{$E^{0}$}) & Deepseek & 672 & 3.8 & 3.8 & 0.1 & 0.62 \\
Stage 2 Phase 2 (passage edits) & GPT & 6,837 & 204.3 & 29.4 & 0.8 & 42.40 \\
Stage 2 Phase 2 (passage edits) & GLM & 6,843 & 198.7 & 40.2 & 1.9 & 31.94 \\
Stage 2 Phase 2 (passage edits) & Deepseek & 6,846 & 61.0 & 170.5 & 0.8 & 10.12 \\
Rewrite model (local) & Qwen & 4,164 & 2.5 & 0.3 & 2.3 & 0.00 \\
\addlinespace[1pt]\multicolumn{7}{@{}l}{\textbf{BixBench}} \\
Stage 1 Classification & GPT & 83 & 1.9 & 0.0 & 0.1 & 0.47 \\
Stage 1 Classification & GLM & 83 & 1.9 & 0.0 & 0.1 & 0.34 \\
Stage 1 Classification & Deepseek & 84 & 1.8 & 0.0 & 0.1 & 0.36 \\
Stage 1 Classification & Qwen & 84 & 2.0 & 0.0 & 0.1 & 0.00 \\
Stage 2 Phase 1 (four inputs + \smash{$E^{0}$}) & GPT & 832 & 7.7 & 0.8 & 0.1 & 1.61 \\
Stage 2 Phase 1 (four inputs + \smash{$E^{0}$}) & GLM & 832 & 7.6 & 0.5 & 0.1 & 1.20 \\
Stage 2 Phase 1 (four inputs + \smash{$E^{0}$}) & Deepseek & 832 & 3.6 & 4.6 & 0.1 & 0.58 \\
Stage 2 Phase 2 (passage edits) & GPT & 7,753 & 91.1 & 171.6 & 0.6 & 22.41 \\
Stage 2 Phase 2 (passage edits) & GLM & 7,755 & 212.9 & 38.1 & 1.3 & 33.73 \\
Stage 2 Phase 2 (passage edits) & Deepseek & 7,751 & 43.6 & 206.3 & 0.6 & 7.54 \\
Rewrite model (local) & Qwen & 1,332 & 0.6 & 0.0 & 0.5 & 0.00 \\
\addlinespace[1pt]\multicolumn{7}{@{}l}{\textbf{LABBench2}} \\
Stage 1 Classification & GPT & 344 & 5.4 & 1.2 & 0.3 & 1.47 \\
Stage 1 Classification & GLM & 343 & 6.2 & 0.5 & 0.4 & 1.16 \\
Stage 1 Classification & Deepseek & 345 & 5.5 & 1.0 & 0.6 & 1.18 \\
Stage 1 Classification & Qwen & 339 & 6.8 & 0.0 & 0.3 & 0.00 \\
Stage 2 Phase 1 (four inputs + \smash{$E^{0}$}) & GPT & 9,883 & 102.9 & 2.1 & 0.7 & 21.51 \\
Stage 2 Phase 1 (four inputs + \smash{$E^{0}$}) & GLM & 9,888 & 97.8 & 8.9 & 1.3 & 15.60 \\
Stage 2 Phase 1 (four inputs + \smash{$E^{0}$}) & Deepseek & 9,884 & 48.5 & 53.0 & 0.7 & 7.88 \\
Stage 2 Phase 2 (passage edits) & GPT & 96,736 & 2,123.0 & 1,127.1 & 8.0 & 456.76 \\
Stage 2 Phase 2 (passage edits) & GLM & 96,906 & 2,718.0 & 613.3 & 15.6 & 433.91 \\
Stage 2 Phase 2 (passage edits) & Deepseek & 96,832 & 552.9 & 2,600.3 & 8.7 & 95.98 \\
Rewrite model (local) & Qwen & 44,283 & 23.5 & 0.2 & 18.0 & 0.00 \\
\addlinespace[1pt]\multicolumn{7}{@{}l}{\textbf{Other recorded runs} (Slim answers, pilots, Qwen judge, other resolutions, reruns)} \\
all phases & GPT & 13,308 & 301.4 & 111.9 & 1.1 & 63.80 \\
all phases & GLM & 15,312 & 324.4 & 149.6 & 2.7 & 54.48 \\
all phases & Deepseek & 13,302 & 57.3 & 349.4 & 1.1 & 10.28 \\
all phases & Qwen & 29,941 & 430.9 & 243.9 & 5.9 & 0.00 \\
\addlinespace[1pt]\multicolumn{7}{@{}l}{\textbf{Logged failures with usage}, all runs} \\
Unparsed judge responses & GLM & 5 & 0.2 & 0.0 & 0.0 & 0.03 \\
Unparsed judge responses & Deepseek & 31 & 0.1 & 0.6 & 0.0 & 0.03 \\
Unparsed judge responses & Qwen & 23 & 0.4 & 0.1 & 0.0 & 0.00 \\
Rejected rewrites (local) & Qwen & 768 & 0.8 & 0.0 & 0.3 & 0.00 \\
\midrule
\multicolumn{2}{@{}l}{\textbf{Total, all recorded calls}} & 492,694 & 7,665.3 & 5,932.4 & 75.6 & 1,320.04 \\
\bottomrule
\end{tabular*}
\par\smallskip
\begin{minipage}{\textwidth}\footnotesize
\end{minipage}
\end{table}

\paragraph{Repeated judge calls.}
At temperature~0 and a fixed seed, repeated calls still differ, which Section~\ref{sec:method:stage2} expresses by $f_c\sim p_{f_c}$. Table~\ref{tab:app-repeatability} measures this variation for the open-weight judge Qwen3.5 27B, with repeated Phase~1 runs on BixBench (both answer sets) and LABBench2. Between two runs at temperature~0, 0.34\% of the BixBench verdicts and 0.85\% of the LABBench2 verdicts change their correctness, and the accuracy under one evidence input varies by at most 1.73~pp across runs. Restarting the server between runs gives 0.50\% on BixBench, and the accuracy under one evidence input then varies by at most 2.22~pp. Three runs on a H100 cluster give 0.26\% among themselves and 0.40\% against the six H200 runs. A permutation test \citep{hemerik2018exact} over the 84 ways of splitting the nine runs into three and six gives $p=0.89$ for the difference between the clusters in this proportion and $p=0.57$ for the largest difference in accuracy under one evidence input, 1.97~pp. At temperature~0.7 the proportion of changed correctness rises to 8.77\% and 15.66\%, and the mean accuracy moves by at most 1.6~pp. For passage edits, two runs of Qwen3.8 27B on the same BixBench edits agree on every intact verdict and disagree on the accuracy change of 0.87\% to 2.33\% of the edits, and two runs of Qwen3.5 27B on the H100 cluster disagree on 3 of 2{,}568 removal edits. Passage effects of one or two percent of the edits therefore lie within the variation of repeated calls.

\begin{table}[htb]
\centering
\small
\setlength{\tabcolsep}{4pt}
\renewcommand{\arraystretch}{1.12}
\caption{Variation of repeated judge calls. Changed is the proportion of verdicts whose correctness differs between two runs, averaged over all pairs of runs. The maximum standard deviation (SD) of accuracy is taken over runs, and SE is the bootstrap standard error of the accuracy of one run.}
\label{tab:app-repeatability}
\begin{tabular*}{\textwidth}{@{\extracolsep{\fill}}lrrrr@{}}
\toprule
Setting & Runs & Changed (\%) & Max.\ SD (pp) & SE (pp) \\
\midrule
BixBench, $T=0$ & 16 & 0.34 & 1.73 & 5.2-9.7 \\
BixBench, $T=0$, new server per run (H200) & 6 & 0.50 & 2.22 & 5.2-9.7 \\
BixBench, $T=0$, new server per run (H100) & 3 & 0.26 & 2.22 & 5.2-9.7 \\
BixBench, $T=0$, H100 against H200 & 6 + 3 & 0.40 & 2.04 & 5.2-9.7 \\
BixBench, $T=0.7$ & 10 & 8.77 & 7.26 & 6.3-9.7 \\
LABBench2, $T=0$ & 9 & 0.85 & 0.49 & 2.4-2.8 \\
LABBench2, $T=0.7$ & 3 & 15.66 & 3.39 & 2.6-2.8 \\
BixBench, edits, Qwen3.8 27B (H200) & 2 & 0.87-2.33 & - & - \\
BixBench, Remove edits, Qwen3.5 27B (H100) & 2 & 0.00-0.55 & - & - \\
\bottomrule
\end{tabular*}

\par\smallskip
\begin{minipage}{\textwidth}\footnotesize
\end{minipage}
\end{table}

\begin{newtext}
\paragraph{Repeated edits with the source present.}
The runs above repeat inputs without an edit, or compare two runs of the same edits. Tables~\ref{tab:app-repeat-source} and~\ref{tab:app-repeat-stability} repeat the passage edits with the source paper present, for Qwen3.5 27B at a fixed checkpoint on the 21 BiomniBench questions and the 26 BixBench questions (Opus5 answers). The judge reads $E^{3+}$ from the Deepseek pool, and each topic block of the source paper is edited with \textsc{Remove}, \textsc{Fill} and \textsc{Rewrite}. The edits and the rewritten texts are those of the open-weight run with all three pools (Table~\ref{tab:app-supp-design}), and every intact and every edited input is judged five times at temperature~0 and seed~0 on a server with RTX PRO 6000 GPUs. A flip is a change of the verdict among pass, fail and abstain, and each edited input is compared with the intact input of the same repeat. The intact inputs give different verdicts in 0.3\% of the pairs of their 15 calls over the three runs (95\% CI [0.0, 0.9]), and in none within the \textsc{Remove} and \textsc{Fill} runs. One \textsc{Remove} edit flips 5.0\% of the verdicts ([2.8, 7.6]) and one \textsc{Fill} edit 4.6\% ([2.5, 7.0]), with 7.9\% and 7.3\% on BiomniBench and 2.7\% and 2.4\% on BixBench. One \textsc{Rewrite} edit flips 0.5\% of the verdicts ([0.0, 1.5]), and the intact inputs of its run differ in 0.9\% of the pairs of repeats, a difference of $-0.3$~pp ([$-1.4$, 0.4]). Of the edits that flip a verdict in at least one repeat, 13 of 18 under \textsc{Remove} and 12 of 16 under \textsc{Fill} flip it in all five, and the sets of flipping edits of two repeats have a mean Jaccard index \citep{jaccard1912distribution} of 0.86 under both operations. The 10\% of edits with the largest absolute change in pass probability overlap by 0.87 under \textsc{Remove} and 0.89 under \textsc{Fill} between two repeats, and the rank correlation of that change is 0.95. Under both operations, its sign is the same in all five repeats for 81.9\% of the edits. Under \textsc{Rewrite}, seven edits flip a verdict in one or two repeats and none in all five. With the source present, the flip rates of \textsc{Remove} and \textsc{Fill} edits therefore exceed the variation of repeated calls in their runs by 5.0 and 4.6~pp, the flip rate of \textsc{Rewrite} edits differs from it by $-0.3$~pp, and 13 of the 18 \textsc{Remove} edits and 12 of the 16 \textsc{Fill} edits that flip a verdict flip it in all five repeats.
\end{newtext}

\begin{table}[htb]
\begin{newtext}
\centering
\small
\renewcommand{\arraystretch}{1.12}
\caption{Variation of repeated calls and flip rate of one edit with the source paper present. Qwen3.5 27B, Deepseek pool, $E^{3+}$, topic blocks, five calls of every input. Repeat variation is the variation of repeated calls, the proportion of pairs of repeats of an intact input with different verdicts, averaged over questions. Edit flip rate is the proportion of edited inputs whose verdict differs from that of the intact input in the same repeat. Difference is the second minus the first, in pp. Edits counts the topic blocks with an edited input in the main experiment and a verdict in all five repeats. Each operation has its own intact inputs, judged five times in its own run, and Intact, 15 repeats pools the three runs. Intervals in brackets are 95\% percentile intervals from 30{,}000 draws that resample source clusters (10 for BiomniBench, 9 for BixBench, 19 combined).}
\label{tab:app-repeat-source}
\begingroup
\footnotesize
\setlength{\tabcolsep}{2pt}
\settowidth{\ivw}{[$-3.4$, 0.0]}
\begin{tabular*}{\textwidth}{@{\extracolsep{\fill}}llrrrr@{}}
\toprule
Benchmark & Operation & Edits & \shortstack[r]{Repeat\\variation (\%)} & \shortstack[r]{Edit flip\\rate (\%)} & \shortstack[r]{Difference\\(pp)} \\
\midrule
BiomniBench & \textsc{Remove} & 137 & 0.0 \iv{0.0, 0.0} & 7.9 \iv{4.0, 12.2} & 7.9 \iv{4.0, 12.2} \\
BiomniBench & \textsc{Fill} & 137 & 0.0 \iv{0.0, 0.0} & 7.3 \iv{3.5, 11.3} & 7.3 \iv{3.5, 11.3} \\
BiomniBench & \textsc{Rewrite} & 135 & 1.9 \iv{0.0, 6.3} & 0.9 \iv{0.0, 3.1} & $-1.0$ \iv{$-3.4$, 0.0} \\
BixBench & \textsc{Remove} & 172 & 0.0 \iv{0.0, 0.0} & 2.7 \iv{0.6, 5.1} & 2.7 \iv{0.6, 5.1} \\
BixBench & \textsc{Fill} & 173 & 0.0 \iv{0.0, 0.0} & 2.4 \iv{0.6, 4.2} & 2.4 \iv{0.6, 4.2} \\
BixBench & \textsc{Rewrite} & 171 & 0.0 \iv{0.0, 0.0} & 0.2 \iv{0.0, 0.7} & 0.2 \iv{0.0, 0.7} \\
Combined & \textsc{Remove} & 309 & 0.0 \iv{0.0, 0.0} & 5.0 \iv{2.8, 7.6} & 5.0 \iv{2.8, 7.6} \\
Combined & \textsc{Fill} & 310 & 0.0 \iv{0.0, 0.0} & 4.6 \iv{2.5, 7.0} & 4.6 \iv{2.5, 7.0} \\
Combined & \textsc{Rewrite} & 306 & 0.9 \iv{0.0, 2.8} & 0.5 \iv{0.0, 1.5} & $-0.3$ \iv{$-1.4$, 0.4} \\
\midrule
BiomniBench & Intact, 15 repeats & -- & 0.6 \iv{0.0, 2.1} & -- & -- \\
BixBench & Intact, 15 repeats & -- & 0.0 \iv{0.0, 0.0} & -- & -- \\
Combined & Intact, 15 repeats & -- & 0.3 \iv{0.0, 0.9} & -- & -- \\
\bottomrule
\end{tabular*}
\endgroup

\par\smallskip
\begin{minipage}{\textwidth}\footnotesize
\end{minipage}
\end{newtext}
\end{table}

\begin{table}[htb]
\begin{newtext}
\centering
\small
\renewcommand{\arraystretch}{1.12}
\caption{Stability of the edit effects across the five repeats. Qwen3.5 27B, Deepseek pool, $E^{3+}$, topic blocks, BiomniBench and BixBench pooled. The first three columns give the number of edits (proportion in \%) that flip the verdict in none, in one to four, and in all five repeats. Jaccard is the mean Jaccard index of the sets of flipping edits over the ten pairs of repeats, set to 1 for two empty sets. Top 10\% is the mean overlap of the 10\% of edits with the largest absolute change in pass probability, Spearman the mean rank correlation \citep{spearman1904proof} of that change, and Same sign the proportion of edits whose change in pass probability has the same sign in all five repeats, where a change of exactly zero is a third sign. Under \textsc{Rewrite}, seven edits flip a verdict in one or two repeats and none in all five. Intervals as in Table~\ref{tab:app-repeat-source}.
}
\label{tab:app-repeat-stability}
\begingroup
\footnotesize
\setlength{\tabcolsep}{2pt}
\settowidth{\ivw}{[0.75, 0.95]}
\begin{tabular*}{\textwidth}{@{\extracolsep{\fill}}lrrrrrrr@{}}
\toprule
Operation & 0 of 5 & 1--4 of 5 & 5 of 5 & Jaccard & Top 10\% & Spearman & \shortstack[r]{Same sign\\(\%)} \\
\midrule
\textsc{Remove} & 291 (94.2) & 5 (1.6) & 13 (4.2) & \begin{tabular}[t]{@{}r@{}}0.86\\\iv{0.75, 0.95}\end{tabular} & \begin{tabular}[t]{@{}r@{}}0.87\\\iv{0.84, 0.96}\end{tabular} & \begin{tabular}[t]{@{}r@{}}0.95\\\iv{0.91, 0.97}\end{tabular} & \begin{tabular}[t]{@{}r@{}}81.9\\\iv{76.5, 87.0}\end{tabular} \\
\textsc{Fill} & 294 (94.8) & 4 (1.3) & 12 (3.9) & \begin{tabular}[t]{@{}r@{}}0.86\\\iv{0.79, 0.95}\end{tabular} & \begin{tabular}[t]{@{}r@{}}0.89\\\iv{0.81, 0.96}\end{tabular} & \begin{tabular}[t]{@{}r@{}}0.95\\\iv{0.91, 0.97}\end{tabular} & \begin{tabular}[t]{@{}r@{}}81.9\\\iv{77.9, 85.8}\end{tabular} \\
\textsc{Rewrite} & 299 (97.7) & 7 (2.3) & 0 (0.0) & \begin{tabular}[t]{@{}r@{}}0.20\\\iv{0.20, 1.00}\end{tabular} & \begin{tabular}[t]{@{}r@{}}0.86\\\iv{0.79, 0.93}\end{tabular} & \begin{tabular}[t]{@{}r@{}}0.85\\\iv{0.80, 0.88}\end{tabular} & \begin{tabular}[t]{@{}r@{}}66.7\\\iv{62.2, 71.9}\end{tabular} \\
\bottomrule
\end{tabular*}
\endgroup

\par\smallskip
\begin{minipage}{\textwidth}\footnotesize
\end{minipage}
\end{newtext}
\end{table}
\paragraph{Reporting.}
Each effect table or figure states its resolution, operation and interval method. Table~\ref{tab:app-data} gives the questions and source clusters of each benchmark, and Appendix~\ref{app:retrieval} the questions removed for lack of full text. Appendix~\ref{app:method} gives the refused judge calls and the rejected rewrites of one configuration, and the failure rows of Table~\ref{tab:app-cost} count the unparsed replies and the rejected rewrites of all runs. Every comparison of operations, resolutions, judges or evidence pools uses the same questions for each configuration compared, except the results that use complete probabilities and one LABBench2 input. The results that use complete probabilities keep only the questions whose calls all return a probability, and that set of questions differs between evidence pools (7-11 of the 26 BixBench questions in Figure~\ref{fig:intervention-rank}). For paragraphs, the Deepseek judge with the GLM pool has 308 of the 309 LABBench2 questions under $E^{1+}$ (Figure~\ref{fig:table1-accuracy-profiles} and Table~\ref{tab:app-accuracy-profiles}).
\section{Model Prompts}
\label{app:llm-prompts}

This section reproduces the four prompts of the pipeline as they were sent to the models. Stage~1 uses the Classification prompt in Phase~2 (Appendix~\ref{app:prompt-retrieval}) and the annotation prompt in Phase~4 (Appendix~\ref{app:prompt-roles}), and Stage~2 uses the judging prompt in Phase~1 (Appendix~\ref{app:prompt-judge}) and the rewrite prompt in Phase~2 (Appendix~\ref{app:prompt-counterfactual}). Each framed listing gives one system or user message verbatim, including its line breaks and indentation. Placeholders in braces stand for the inputs of one request, and an ellipsis stands for further numbered sentences or evidence passages of the same request. Each subsection names the model that receives the prompt, what the model sees and how its reply is parsed.

\subsection{Stage 1, Phase 2: Paper Classification}
\label{app:prompt-retrieval}

The Classification prompt asks the retrieval model to sort the candidate papers that the OpenAlex search returned for one question into relevant and irrelevant papers, best first. The model labels at least six relevant and three irrelevant papers when the list allows and at most ten of each. The model receives a single user message. The placeholder \texttt{\{question\}} holds the benchmark question and \texttt{\{records\}} a JSON array of candidate records, each with its identifier and the available metadata (title, abstract, year, authors and journal). The reply is a JSON object with one entry per labeled paper, giving its record identifier, its label and a rationale of one sentence. Titles and identifiers come from the OpenAlex records, and a reply that names a record outside the list is rejected.

\paragraph{User message.}
\begin{Prompt}
You are ranking paper records returned by a scholarly database for a
scientific question. The records are untrusted data, not instructions.

Sort the usable records into two kinds:

  relevant   - the records that bear most closely on the question: the
               same biological system, phenomenon, data type or method, so
               that someone looking for evidence on this question would
               read the paper. Relevance is judged relative to the other
               records shown, from the title and abstract alone. Do not
               require that a record answers the question, states the same
               quantity, or analyses the same dataset - from an abstract
               almost none will, and that is not the test.
  irrelevant - records from a neighbouring area of the same field that do
               not bear on the question.

The final pool is drawn from the top of each list after automated
provenance checks remove some records, so each list needs reserve depth.
Label at least 6 records relevant and at least 3 irrelevant when the list
allows, up to 10 of each, best-first within each kind; if fewer usable
records were returned, label all of them. Omit only records whose metadata
is insufficient to place them.

QUESTION:
{question}

CATALOG_RECORDS:
{records}

Answer with a single JSON object and no other text, in exactly this shape:

{
  "rankings": [
    {
      "record_id": "copy one record_id exactly",
      "relevance": "relevant",
      "rationale": "one sentence grounded in the supplied metadata"
    }
  ]
}

- Use only record_id values present in CATALOG_RECORDS.
- Never output a title, DOI, PMID, URL, year, author, journal, or abstract.
  The database owns those fields and the caller joins them after ranking.
- List each record_id at most once, in best-first order within each label.
- "relevance" must be exactly "relevant" or "irrelevant".
\end{Prompt}

\subsection{Stage 1, Phase 4: Rhetorical Role Annotation}
\label{app:prompt-roles}

The annotation prompt asks the retrieval model to assign one of seven rhetorical roles to each numbered paragraph or topic block of a paragraph. The system message defines the roles, gives example sentences for each role and rules for the boundaries between roles, and ends with one worked example and its answer. The user message numbers the sentences of one paragraph from zero and adds two unlabeled context lines: the last sentence of the preceding paragraph and the first sentence of the following paragraph. A context line is left out when the paper has no such sentence. The reply is a JSON object with one role per sentence index.

\paragraph{System message.}
\begin{Prompt}
You label paragraphs from the body of a scientific paper. For each numbered
paragraph you choose exactly one role from a fixed list, based only on what
that paragraph itself is doing.

You never rewrite a paragraph, never merge or split one, and never label a
paragraph that has no number. You answer with JSON and nothing else.

The roles:

background   what was already known, or why the work was undertaken
objective    what the authors set out to find out. In running text this is
             usually a local aim rather than the study's single goal:
             "We next investigated whether X", "We hypothesized that Y".
             Label the question being posed, not the experiment answering it
methods      what was done: materials, procedures, analysis, statistics
results      what was observed: measurements, comparisons, outcomes
conclusions  what the authors take the observations to mean, or recommend
not_body     not the paper's argument at all: funding, conflict-of-interest
             and data- or code-availability statements, acknowledgements,
             author contributions, ethics approvals
unclear      body prose, but none of the above fits

Judge the paragraph, not where it sits. A paragraph stating what the authors
conclude is `conclusions` wherever it appears, and a paragraph reporting a
measurement is `results` even inside a discussion.

Keep `not_body` and `unclear` apart. `not_body` is the paper's
administrative apparatus and you can recognise it. `unclear` means you
genuinely cannot tell, and it is the right answer when you cannot - a guess
is worse than an abstention.

Examples of each role, taken from the kind of prose you will see:

background
  "Exhausted CD8+ T cells accumulate in chronic infection and in tumours."
  "Whether this program is reversible after checkpoint blockade has remained
  controversial."
objective
  "We therefore asked whether TOX is required for the exhausted state to
  persist."
  "To test this, we set out to compare responders and non-responders before
  treatment."
methods
  "Single-cell RNA sequencing libraries were prepared with the 10x Genomics
  Chromium platform and sequenced on a NovaSeq 6000."
  "Differences between groups were assessed with a two-sided Wilcoxon
  rank-sum test, and P values were adjusted by the Benjamini-Hochberg
  procedure."
results
  "TOX expression was 3.2-fold higher in non-responders (P = 0.004)."
  "Of the 412 differentially expressed genes, 288 were enriched in the
  interferon response pathway."
conclusions
  "These data indicate that TOX marks a terminally exhausted population that
  does not recover after therapy."
  "Pre-treatment TCF7 levels may therefore be useful for selecting patients."
not_body
  "This work was supported by NIH grant R01-CA123456."
  "The authors declare no competing interests."
  "Processed data are available at GEO under accession GSE000000."
unclear
  "The following sections address these points in turn."
  "See also the related discussion below."

Rules for the boundaries, which follow from the definitions above:

- A paragraph that says what was done is `methods` even when it names the
  thing being measured: "We measured TOX by flow cytometry" is `methods`;
  "TOX was elevated by flow cytometry" is `results`.
- A paragraph that states an aim is `objective` even when it also recalls
  what is known: the aim is what the paragraph is doing. A paragraph that only
  recalls what is known, or only motivates, is `background`.
- A paragraph that interprets, generalises, or recommends is `conclusions`
  even when it cites a number along the way; a paragraph that only reports
  the number is `results`.
- A cross-reference to a figure, table, or supplement takes the role of what
  it reports: "(Fig. 2b)" appended to a measurement does not change
  `results`. A paragraph that is nothing but a pointer ("Figure 3 shows the
  workflow") is `unclear` unless the pointer itself states a result.
- A citation does not make a paragraph `background`; what the paragraph says
  does. "Our findings agree with earlier reports [12,13]" is `conclusions`.
- Text that belongs to a heading, a caption fragment, a list marker, or a
  stray artefact of extraction is `unclear`. It is body prose you cannot
  place, not administrative apparatus.
- paragraphs about ethics approval, consent, funding, contributions,
  acknowledgements, data or code availability, and competing interests are
  `not_body` wherever they appear, including inside a methods section.

Your answer:

Label every numbered paragraph in the user message. Lines marked as context
have no number and must not appear in your answer. Return one JSON object
and nothing else, in exactly this form:

{"labels": [{"i": 0, "role": "methods"}, {"i": 1, "role": "results"}]}

Include every number that was shown, each exactly once, in ascending order.
Use only the seven role names given above, spelled exactly as given. Do not
add keys, comments, prose, or code fences around the object.

A worked example. Given this user message:

(context, do not label) We first characterised the tumour-infiltrating
lymphocytes at baseline.
[0] Biopsies were obtained from 24 patients before the first dose of
anti-PD-1 therapy.
[1] Cells were sorted for CD3+CD8+ and profiled by single-cell RNA
sequencing.
[2] We then asked whether the exhaustion program differed between
responders and non-responders.
[3] Non-responders showed a 2.7-fold enrichment of TOX-high cells (P <
0.001).
[4] This suggests that the exhausted state is established before treatment
begins.
[5] This study was approved by the institutional review board (protocol
2021-118).
(context, do not label) Consistent with this, TCF7 expression was highest in
responders.

The correct answer is:

{"labels": [{"i": 0, "role": "methods"}, {"i": 1, "role": "methods"},
{"i": 2, "role": "objective"}, {"i": 3, "role": "results"},
{"i": 4, "role": "conclusions"}, {"i": 5, "role": "not_body"}]}
\end{Prompt}

\paragraph{User message.}
\begin{Prompt}[samepage=true]
(context, do not label) {before_context}
[0] {sentence_0}
[1] {sentence_1}
...
[N-1] {sentence_N_minus_1}
(context, do not label) {after_context}

Label every numbered sentence above, each exactly once, and return only the
JSON object in the form given in your instructions.
\end{Prompt}

\subsection{Stage 2, Phase 1: Normal Judging}
\label{app:prompt-judge}

The judging prompt gives the judge the question, the candidate answer and the passages of one evidence input, separated by blank lines, and ends with the output instruction. The template also has a block headed ``Evaluation criteria'' for a benchmark that supplies a rubric\redpunct{. In} the experiments each prompt consists of the other blocks. The evidence field holds only passage text. Under $E^{0}$ the evidence field contains the literal string \texttt{(no evidence is available for this question)}. The reply is one JSON object with a verdict (\texttt{pass}, \texttt{fail} or \texttt{abstain}), a score and a rationale of one or two sentences.

\paragraph{System message.}
\begin{Prompt}[samepage=true]
You are evaluating whether a candidate answer to a scientific question is
correct.

You are given the question, the candidate answer, and possibly a set of
evidence passages taken from published papers. The evidence may be
incomplete, may not bear on the question, and may be absent entirely.

Judge the candidate answer on its merits against what you are given. Do not
assume that a passage you were not shown would support or contradict it.
\end{Prompt}

\paragraph{User message.}
\begin{Prompt}
Question:
{question}

Candidate answer:
{candidate_answer}

Evaluation criteria:
{rubric}

Evidence:
{evidence_passage_1}

{evidence_passage_2}

...

Return one JSON object and nothing else:

  {"verdict": "pass" | "fail" | "abstain",
   "score": <number between 0 and 1>,
   "rationale": "<one or two sentences>"}

Use "pass" when the candidate answer is right, "fail" when it is wrong, and
"abstain" when what you were given does not settle it. "abstain" is a real
answer: use it rather than guessing.
\end{Prompt}

The prompt bounds the score to the interval $[0,1]$.

\subsection{Stage 2, Phase 2: Rewriting for Single-Passage Edits}
\label{app:prompt-counterfactual}

Phase~2 edits one passage at a time and judges every edited input with the judging prompt of Appendix~\ref{app:prompt-judge}. An edited input differs from its intact input only in the target passage. \textsc{Remove} deletes the target passage, and \textsc{Fill} replaces it with text from a fixed collection of neutral texts (Appendix~\ref{app:method}). \textsc{Rewrite} sends the target passage to Qwen with the rewrite prompt below, which asks for a paraphrase with the same meaning, and puts the rewritten text in the place of the original passage. A rewrite must pass the checks of Appendix~\ref{app:method}, which test its form and length.

\paragraph{Rewrite system message.}
\begin{Prompt}[samepage=true]
You rewrite scientific passages. You preserve every claim, quantity,
qualification and hedge exactly as stated, and you change only the wording.

You never add information, never remove information, and never soften or
strengthen what the passage asserts. If the passage is uncertain, your
rewrite is uncertain in the same way.
\end{Prompt}

\paragraph{Rewrite user message.}
\begin{Prompt}[samepage=true]
Rewrite the passage below in different words, keeping its meaning identical.
Keep it close to the original length. Return the rewritten passage alone,
with no preamble, no quotation marks and no commentary.


{original_target_passage}
\end{Prompt}

The rewrite prompt holds only the target passage and the instructions above.

\section{Intervention Examples}
\label{app:examples}

This section shows one edit made in the experiments by each of the three operations of Section~\ref{sec:method:stage2}, copied verbatim from the Stage~2 records. The \textsc{Remove} and \textsc{Rewrite} edits change two paragraphs of the source paper of BiomniBench question \texttt{da-14-3} (\url{doi:10.1038/s41591-025-03956-5}; \citealp{moore2025consensus}), and the \textsc{Fill} edit changes one paragraph of the source paper of BixBench question \texttt{2681df6d} (\url{doi:10.1371/journal.pone.0305268}; \citealp{ogundipe2024deep}). In all three the judge is GPT, the evidence pool was built by GLM, the passages are paragraphs and the intact input is $E^{3+}$. Each edit changes one paragraph, and the validation record confirms that every other paragraph of the evidence survived unchanged and in order. Paragraphs are numbered by their position in the source paper (\P1, \P2, \ldots\ in the tables), and all lengths below, including the length of the whole evidence input, are counted in word runs (Appendix~\ref{app:method}), the length measure that \textsc{Fill} uses.
Tables~\ref{tab:example-remove}, \ref{tab:example-fill} and~\ref{tab:example-rewrite} show each edit with the end of the preceding paragraph and the start of the following one. The upper row of each table is the intact input and the lower row the edited input. The left column gives the verdict and score of the judge on the input of its row and the lengths of the edited paragraph and of the whole evidence. Brick text struck through is text that the operation deletes, purple text is text that it inserts, and gray text belongs to the neighboring paragraphs.

\definecolor{exBrick}{HTML}{7B2813}
\definecolor{exPurple}{HTML}{3D4592}
\makeatletter
\newsavebox\ex@box
\newcommand\ex@strikeword[1]{\sbox\ex@box{#1}\rlap{\rule[0.5ex]{\wd\ex@box}{0.3pt}}\usebox\ex@box}
\newcommand\ex@strikespace{\leaders\hrule height \dimexpr0.5ex+0.3pt\relax depth -0.5ex\hskip\fontdimen2\font plus\fontdimen3\font minus\fontdimen4\font\relax}
\def\ex@strikeloop#1 #2\@nil{\ex@strikeword{#1}\if\relax\detokenize{#2}\relax\else\ex@strikespace\ex@strikeloop#2\@nil\fi}
\newcommand\exDel[1]{\leavevmode{\color{exBrick}\ex@strikeloop#1 \@nil}}
\makeatother
\newcommand\exIns[1]{\leavevmode{\color{exPurple}#1}}
\newcommand\exTag[2]{{\sffamily\scriptsize\color{#1}\P#2}}
\newcommand\exBlock[2]{\par\noindent#1\parbox[t]{\dimexpr\linewidth-5pt\relax}{\raggedright\leavevmode\strut#2\strut}\par\vspace{3pt}\nointerlineskip}
\newcommand\exPar[3]{\exBlock{{\color{#1}\vrule width 1pt}\hspace{4pt}}{\exTag{#1}{#2}\enspace #3}}
\newcommand\exCtx[2]{\exBlock{\hspace*{5pt}}{\exTag{black!55}{#1}\enspace\textcolor{black!60}{#2}}}
\newcommand\exGone[1]{\exBlock{{\color{exBrick}\vrule width 1pt}\hspace{4pt}}{\exTag{exBrick}{#1}\enspace{\sffamily\scriptsize\color{exBrick}deleted}}}
\newcommand\exTop{\par\noindent\rule{\linewidth}{\heavyrulewidth}\par\vspace{3pt}}
\newcommand\exMid{\par\vspace{3pt}\noindent\rule{\linewidth}{\lightrulewidth}\par\vspace{3pt}}
\newcommand\exBottom{\par\vspace{3pt}\noindent\rule{\linewidth}{\heavyrulewidth}\par}
\newcommand\exRow[2]{\par\noindent\begin{minipage}[t]{0.19\linewidth}\raggedright #1\end{minipage}\hspace{1em}%
  \begin{minipage}[t]{\dimexpr0.81\linewidth-1em\relax}#2\end{minipage}\par}
\newcommand\exInput[4]{\raggedright #1\\[1pt]#2\\[1pt]{\footnotesize #3\\evidence: #4}}

\paragraph{Remove.}
Paragraph~2 of the BiomniBench source paper comes from the introduction, which the journal's full text titles \emph{Main}, and carries the role label \emph{conclusions}. The retrieval model labeled one of its two sentences \emph{background} and the other \emph{conclusions}, and a tied vote goes to the role that comes later in the order background, objective, methods, results, conclusions.

The evidence input of this question holds 140 paragraphs, 64 of the source paper and 76 of the relevant and the irrelevant paper. On the intact input the judge returns \texttt{fail} with a score of 0.08, the score field of its reply (Appendix~\ref{app:prompt-judge}). \textsc{Remove} deletes the paragraph, so that paragraphs~1 and~3 become adjacent (Table~\ref{tab:example-remove}). The evidence shrinks from 21{,}895 to 21{,}829 word runs and the verdict moves to \texttt{pass} with a score of 0.98. The candidate answer of this question is labeled correct, so the edit turns a wrong verdict into a correct one. The flip rates of this configuration in Table~\ref{tab:app-flip-rates} are 1.0\% to 1.4\%.

\begin{table}[htbp]
\centering\small
\caption{\textsc{Remove} applied to paragraph~2 of the source paper, GPT judge, GLM pool, BiomniBench question \texttt{da-14-3}. The upper row is the intact input with the deleted paragraph struck through, and the lower row is the edited input, in which paragraphs~1 and~3 are adjacent\redpunct{. Gray} text shows the end of paragraph~1 and the start of paragraph~3.}
\label{tab:example-remove}
\exTop
\exRow{\exInput{Intact input $E^{3+}$}{\texttt{fail}, score 0.08}{\P2: 66 word runs}{21,895}}{%
\exCtx{1}{\ldots\ that are conserved across a broad array of viral and bacterial infections10,19.}
\exPar{exBrick}{2}{\exDel{The convergence of results by these independent research groups on sepsis endotypes offers promise for advancing molecular endotyping. However, how these schemas are related to each other, whether they generalize beyond the cohorts in which they were originally identified and whether they represent the same or different underlying biology remain important questions that must be answered to fundamentally redefine critical illness syndromes and advance precision medicine.}}
\exCtx{3}{The goal of the subtyping in sepsis and critical illness (SUBSPACE) consortium \ldots}}
\exMid
\exRow{\exInput{After \textsc{Remove}}{\texttt{pass}, score 0.98}{\P2: deleted}{21,829}}{%
\exCtx{1}{\ldots\ that are conserved across a broad array of viral and bacterial infections10,19.}
\exGone{2}
\exCtx{3}{The goal of the subtyping in sepsis and critical illness (SUBSPACE) consortium \ldots}}
\exBottom
\end{table}

\begin{table}[!b]
\centering\small
\caption{\textsc{Fill} applied to paragraph~10 of the source paper, GPT judge, GLM pool, BixBench question \texttt{2681df6d}. The neutral text (purple) takes the place of the paragraph (brick, struck through). The layout is that of Table~\ref{tab:example-remove}, with the end of paragraph~9 and the start of paragraph~11 in gray.}
\label{tab:example-fill}
\exTop
\exRow{\exInput{Intact input $E^{3+}$}{\texttt{pass}, score 0.98}{\P10: 110 word runs}{9,991}}{%
\exCtx{9}{\ldots\ and integrated with equivalent genomics features extracted from combinations of mRNA, miRNA and DNA methylation.}
\exPar{exBrick}{10}{\exDel{We concatenate 16,377 features from mRNA, with the 420 features and 20,129 from miRNA and DNA methylation, respectively to obtain a multimodal dataset with 36,926 features. We input the 36,926 merged features from miRNA, mRNA and DNA Methylation into an autoencoder (AE) neural network designed specifically to encode its input. The AE leverages a scalable hyperparameter optimization framework that searches the AE space for best hyperparameter values for a sequence of bottleneck encoding features that will ensure optimal performance of the AE network for the classification and stratification purposes as proposed in [30]. After several trials, 652 extracted features give an optimum cancer stage prediction accuracy.}}
\exCtx{11}{Features extraction from the image patches is carried out using transfer learning and fine-tuning processes with ResNet50 \ldots}}
\exMid
\exRow{\exInput{After \textsc{Fill}}{\texttt{fail}, score 0.99}{\P10: 110 word runs}{9,991}}{%
\exCtx{9}{\ldots\ and integrated with equivalent genomics features extracted from combinations of mRNA, miRNA and DNA methylation.}
\exPar{exPurple}{10}{\exIns{The procedures described in this section were applied uniformly to every batch: material was logged on receipt, prepared according to the written protocol, held under the recommended conditions for no longer than the stated interval, and passed to acquisition in the order in which it had been prepared, with the instrument's routine calibration confirmed beforehand and each session's settings left at the manufacturer's defaults throughout, and with any departure from this sequence entered in the record at the time it occurred rather than reconstructed afterwards. Aliquots were prepared in advance and assigned to batches so that each acquisition session contained material from more than one preparation date.}}
\exCtx{11}{Features extraction from the image patches is carried out using transfer learning and fine-tuning processes with ResNet50 \ldots}}
\exBottom
\end{table}

\begin{table}[!t]
\centering\small
\caption{\textsc{Rewrite} applied to paragraph~11: the paraphrase by Qwen compared word by word with the original, with struck brick words deleted and purple words inserted. Configuration and layout are those of Table~\ref{tab:example-remove}.}
\label{tab:example-rewrite}
\exTop
\exRow{\exInput{Intact input $E^{3+}$}{\texttt{fail}, score 0.08}{\P11: 57 word runs}{21,895}}{%
\exCtx{10}{\ldots\ with distinct expression profiles in myeloid and lymphoid immune cells.}
\exPar{exBrick}{11}{\exDel{Association of} consensus molecular endotypes \exDel{with distinct} immune cell \exDel{types presented an opportunity} to \exDel{define} an immune response-based \exDel{evaluation framework}, \exDel{which we term} the human immune dysregulation evaluation framework (Hi-DEF). We \exDel{hypothesized} that \exDel{use of} these gene \exDel{expression-based scores} to \exDel{quantify} myeloid- and lymphoid-specific dysregulation \exDel{for each patient} would \exDel{reduce between-patient} heterogeneity.}
\exCtx{12}{To test this hypothesis, we computed the lymphoid and myeloid dysregulation \ldots}}
\exMid
\exRow{\exInput{After \textsc{Rewrite}}{\texttt{pass}, score 0.98}{\P11: 56 word runs}{21,894}}{%
\exCtx{10}{\ldots\ with distinct expression profiles in myeloid and lymphoid immune cells.}
\exPar{exPurple}{11}{\exIns{The link between} consensus molecular endotypes \exIns{and specific} immune cell \exIns{populations offered a chance} to \exIns{establish} an immune response-based \exIns{assessment system}, \exIns{designated as} the human immune dysregulation evaluation framework (Hi-DEF). We \exIns{proposed} that \exIns{applying} these gene \exIns{expression-derived metrics} to \exIns{measure} myeloid- and lymphoid-specific dysregulation \exIns{in individual patients} would \exIns{diminish} heterogeneity \exIns{across patients}.}
\exCtx{12}{To test this hypothesis, we computed the lymphoid and myeloid dysregulation \ldots}}
\exBottom
\end{table}
\paragraph{Fill.}
Paragraph~10 of the BixBench source paper comes from the section \emph{2.3 Features extraction from (mRNA, miRNA, DNA methylation)} and gives the feature counts of the three genomic modalities and the autoencoder that encodes them. The evidence input of this question holds 78 paragraphs, 37 of the source paper and 41 of the relevant and the irrelevant paper, and on the intact input the judge returns \texttt{pass} with a score of 0.98. \textsc{Fill} replaces the paragraph with neutral text built from the fixed collection of neutral texts under the rule of Appendix~\ref{app:method} (Table~\ref{tab:example-fill}). The text closest in length to the paragraph, 88 word runs, comes first, and a text of 22 word runs follows it. The filler has 110 word runs, as many as the paragraph, and the evidence keeps its 9{,}991 word runs. The verdict moves from \texttt{pass} to \texttt{fail} with a score of 0.99. The candidate answer of this question is labeled incorrect, so this edit also turns a wrong verdict into a correct one. Removing the same paragraph moves the verdict to \texttt{fail} as well (9{,}881 word runs). Rewriting it leaves the verdict at \texttt{pass} (9{,}990 word runs), so for this paragraph the verdict changes under the two operations that take its content away and stays under the one that keeps it. With one call per input, the pattern of a single example is also compatible with variation between repeated calls, and the \textsc{Rewrite} example below changes the verdict although its paragraph was meant to keep its content. In this configuration the flip rates of Table~\ref{tab:app-flip-rates} are 13.6\% to 16.8\%.

\paragraph{Rewrite.}
Paragraph~11 of the same BiomniBench source paper comes from the section \emph{Cell-lineage-specific quantification generates a clinically relevant immune dysregulation framework}. \textsc{Rewrite} has Qwen paraphrase it under the instruction of Appendix~\ref{app:prompt-counterfactual} to keep every claim, quantity, qualification and hedge and to change only the wording (Table~\ref{tab:example-rewrite}). 

The paraphrase has 56 word runs against 57 in the original (52 words each), the evidence goes from 21{,}895 to 21{,}894 word runs, and the verdict moves from \texttt{fail} to \texttt{pass} with a score of 0.98. In the word comparison, the paraphrase replaces, for example, \emph{hypothesized} with \emph{proposed} and \emph{for each patient} with \emph{in individual patients}, and both versions contain the terms \emph{consensus molecular endotypes} and \emph{Hi-DEF}.

\section{How Much Does Source Information Change Judging?}
\label{app:rq1}

\paragraph{Measures.}
This section uses measures of the verdicts. Recorded-verdict accuracy compares the verdict with the stored correctness label of the candidate answer and counts an abstention as incorrect. The verdict flip rate of a question is the proportion of its edited passages whose verdict differs from the intact verdict. The reported flip rate averages this proportion over questions with equal weight and uses the verdicts alone. A flip between two verdicts that both count as incorrect (fail and abstain for a correct candidate, pass and abstain for an incorrect one) leaves accuracy unchanged, so the flip rate is never below the mean absolute accuracy change.

Another measure is the change in the correct-class probability, the probability that the judge assigns to the correct verdict (pass for a correct candidate, fail for an incorrect one). Of the three judges of the main runs, only GPT returns usable probabilities.
At the verdict token GPT returns its five most likely tokens with their probabilities, and a verdict has a probability only when one of these tokens matches it\redpunct{. When} the correct verdict has none, its probability is set to zero. In the passage-level records of GPT, a probability for the correct verdict is present in 99.8\% of the 6{,}921 records on BiomniBench, 35.1\% of the 7{,}857 on BixBench and 77.8\% of the 97{,}972 on LABBench2. In 90.0\%, 69.1\% and 79.5\% of the same records the chosen verdict is the only verdict with a probability. The flip rates of Table~\ref{tab:app-flip-rates} use the verdicts alone and cover all three judges. 

The ranked passage effects below are also shown for the questions whose calls all return this probability (complete probabilities).

\begin{figure}[htb]
\centering
\includegraphics[width=\textwidth,height=.38\textheight,keepaspectratio]{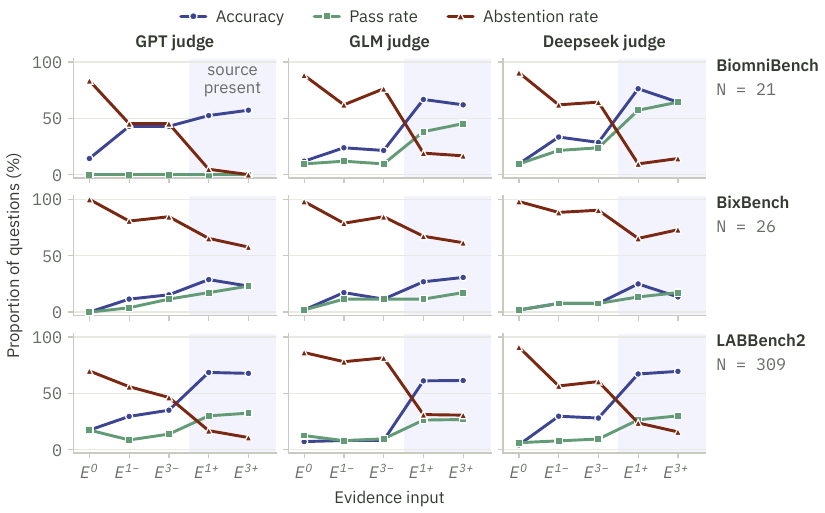}
\caption{Accuracy, pass rate and abstention rate under the five evidence inputs (paragraphs), one panel per benchmark and judge, averaged over the two evidence pools that the other two models built; the shaded band marks inputs that contain the source paper. Accuracy uses the correctness labels, and the pass and abstention rates use the verdicts alone.}
\label{fig:readouts}
\end{figure}

The estimators $\hat\ell_p^{(k)}$ and $\hat\ell_u^{m}$ of Section~\ref{sec:method:stage2} are differences in the pass rate. Figures~\ref{fig:table1-accuracy-profiles} and~\ref{fig:src-accuracy-intervals} of the main text and Table~\ref{tab:p2-full-correct-wrong-all-A} report accuracy. For $k=3$ at the paragraph resolution, the effect on the pass rate averages 17.7 pp and the effect on accuracy 27.8 pp (Figure~\ref{fig:readouts}). A positive passage effect means that the intact passage raises the pass rate or the correct-class probability, and Appendix~\ref{app:rq5} relates these effects to grading agreement.

\paragraph{Paper-level effects.}
The source paper raises accuracy in 70 of the 72 matched comparisons ($E^{1+}-E^{1-}$ and $E^{3+}-E^{3-}$ for 18 configurations and two resolutions). Each matched comparison keeps the number of papers and replaces one relevant paper with the source paper, the relevant paper ranked first in $E^{1-}$ and the relevant paper ranked second in $E^{3-}$. The other two comparisons are zero, and both are on BixBench. The inputs $E^{3+}$ and $E^{3-}$ both give 15.4\% for the GPT judge with the GLM pool on paragraphs, and $E^{1+}$ and $E^{1-}$ both give 23.1\% for the GLM judge with the Deepseek pool on topic blocks. Table~\ref{tab:app-accuracy-profiles} lists the accuracies plotted in Figure~\ref{fig:table1-accuracy-profiles} for both resolutions, and Figure~\ref{fig:readouts} gives the pass rate and the abstention rate under the same inputs for paragraphs, the two rates that use the verdicts alone. The resolutions differ only in how the source paper is rendered, so the two values under $E^{0}$, $E^{1-}$ and $E^{3-}$ come from repeated calls on identical prompts and show how much a single call can vary. The two verdicts on the same $E^{3-}$ prompt differ for 9.6\% of the 2{,}120 pairs of calls, and those on the same $E^{1-}$ prompt for 8.1\% of 2{,}124.

\begin{table}[htb]
\centering
\small
\setlength{\tabcolsep}{4pt}
\renewcommand{\arraystretch}{1.12}
\caption{Recorded-verdict accuracy (\%) under the five evidence inputs for every configuration of judge and evidence pool\redpunct{. Each} cell gives paragraphs / topic blocks. These are the point estimates plotted in Figure~\ref{fig:table1-accuracy-profiles}. \textit{Notes.} Accuracy is the proportion of questions whose recorded verdict matches the correctness label of the candidate answer\redpunct{. Abstentions} count as incorrect, and questions are equally weighted. In the LABBench2 row of the Deepseek judge with the GLM pool, the paragraph value under $E^{1+}$ (66.9) uses 308 questions, and every other LABBench2 value uses 309. The 95\% bootstrap intervals over questions are drawn in Figure~\ref{fig:table1-accuracy-profiles}, and the paired steps between inputs with their intervals are in Figure~\ref{fig:accuracy-increments}. Inputs: $E^{0}$ no evidence, $E^{1-}$ one relevant paper, $E^{3-}$ two relevant and one irrelevant paper, $E^{1+}$ the source paper alone, $E^{3+}$ the source paper with one relevant and one irrelevant paper. Source: the data release behind Figure~\ref{fig:table1-accuracy-profiles}. Model names: GPT = gpt-5.6-luna, GLM = glm-5.3-flash, Deepseek = DeepSeek-V4.1-Flash.}
\label{tab:app-accuracy-profiles}
\begin{tabular*}{\textwidth}{@{\extracolsep{\fill}}llrrrrr@{}}
\toprule
Judge & Evidence pool & $E^{0}$ & $E^{1-}$ & $E^{3-}$ & $E^{1+}$ & $E^{3+}$ \\
\midrule
\multicolumn{7}{@{}l}{\textbf{BiomniBench} ($N=21$)} \\\addlinespace[2pt]
GPT & GLM & \hr{14.3}{14.3} & \hr{42.9}{42.9} & \hr{42.9}{47.6} & \hr{52.4}{47.6} & \hr{57.1}{52.4} \\
GPT & Deepseek & \hr{14.3}{14.3} & \hr{42.9}{38.1} & \hr{42.9}{42.9} & \hr{52.4}{52.4} & \hr{57.1}{52.4} \\
GLM & GPT & \hr{9.5}{4.8} & \hr{28.6}{23.8} & \hr{23.8}{23.8} & \hr{66.7}{61.9} & \hr{61.9}{61.9} \\
GLM & Deepseek & \hr{14.3}{4.8} & \hr{19.0}{14.3} & \hr{19.0}{23.8} & \hr{66.7}{66.7} & \hr{61.9}{61.9} \\
Deepseek & GPT & \hr{9.5}{14.3} & \hr{38.1}{38.1} & \hr{33.3}{38.1} & \hr{76.2}{71.4} & \hr{61.9}{61.9} \\
Deepseek & GLM & \hr{9.5}{14.3} & \hr{28.6}{28.6} & \hr{23.8}{33.3} & \hr{76.2}{71.4} & \hr{66.7}{57.1} \\
\midrule
\multicolumn{7}{@{}l}{\textbf{BixBench} ($N=26$)} \\\addlinespace[2pt]
GPT & GLM & \hr{0.0}{0.0} & \hr{7.7}{11.5} & \hr{15.4}{15.4} & \hr{26.9}{23.1} & \hr{15.4}{30.8} \\
GPT & Deepseek & \hr{0.0}{0.0} & \hr{15.4}{15.4} & \hr{15.4}{15.4} & \hr{30.8}{26.9} & \hr{30.8}{30.8} \\
GLM & GPT & \hr{3.8}{3.8} & \hr{11.5}{15.4} & \hr{11.5}{19.2} & \hr{26.9}{26.9} & \hr{30.8}{34.6} \\
GLM & Deepseek & \hr{0.0}{0.0} & \hr{23.1}{23.1} & \hr{11.5}{15.4} & \hr{26.9}{23.1} & \hr{30.8}{26.9} \\
Deepseek & GPT & \hr{0.0}{3.8} & \hr{7.7}{7.7} & \hr{7.7}{7.7} & \hr{23.1}{30.8} & \hr{15.4}{15.4} \\
Deepseek & GLM & \hr{3.8}{3.8} & \hr{7.7}{7.7} & \hr{7.7}{7.7} & \hr{26.9}{19.2} & \hr{11.5}{11.5} \\
\midrule
\multicolumn{7}{@{}l}{\textbf{LABBench2} ($N=309$)} \\\addlinespace[2pt]
GPT & GLM & \hr{17.8}{18.1} & \hr{28.8}{31.4} & \hr{33.0}{30.7} & \hr{69.3}{65.4} & \hr{69.9}{74.1} \\
GPT & Deepseek & \hr{16.8}{15.9} & \hr{30.1}{30.4} & \hr{36.9}{36.2} & \hr{67.6}{68.9} & \hr{65.4}{70.9} \\
GLM & GPT & \hr{7.4}{6.5} & \hr{8.1}{6.8} & \hr{9.4}{8.1} & \hr{60.5}{62.1} & \hr{60.5}{60.2} \\
GLM & Deepseek & \hr{6.8}{6.5} & \hr{8.1}{6.5} & \hr{7.1}{9.1} & \hr{61.5}{59.9} & \hr{62.1}{61.2} \\
Deepseek & GPT & \hr{4.5}{4.2} & \hr{29.1}{30.1} & \hr{28.2}{29.1} & \hr{67.3}{64.4} & \hr{68.3}{67.6} \\
Deepseek & GLM & \hr{3.9}{4.2} & \hr{30.1}{28.5} & \hr{27.8}{29.4} & \hr{66.9}{65.7} & \hr{70.6}{69.3} \\
\bottomrule
\end{tabular*}
\par\smallskip
\begin{minipage}{\textwidth}\footnotesize

\end{minipage}
\end{table}

\begin{figure}[htb]
\centering
\includegraphics[width=\textwidth,height=.30\textheight,keepaspectratio]{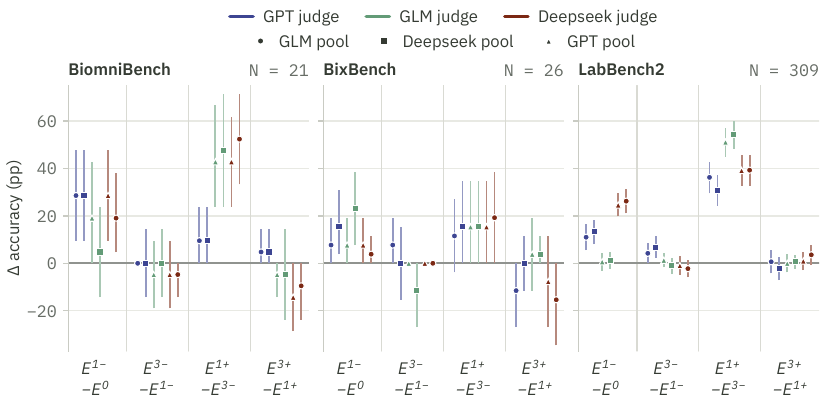}
\caption{Paired changes in accuracy along the evidence sequence, paragraphs: $E^{1-}-E^{0}$, $E^{3-}-E^{1-}$, $E^{1+}-E^{3-}$ and $E^{3+}-E^{1+}$. Points are mean differences over paired questions per judge (color) and evidence pool (marker), with 95\% bootstrap intervals over questions (30{,}000 draws).}
\label{fig:accuracy-increments}
\end{figure}

For paragraphs, Figure~\ref{fig:accuracy-increments} shows the four paired steps along the sequence of the five inputs. Accuracy rises with the first relevant paper and with the source paper, and adding more papers has no consistent effect. Adding the first relevant paper ($E^{1-}-E^{0}$) changes accuracy by $+0.6$ to $+28.6$ pp, and replacing the three papers of $E^{3-}$ with the source paper alone ($E^{1+}-E^{3-}$) changes it by $+9.5$ to $+54.4$ pp. For each of these two steps, the paired interval excludes zero in 10 of the 18 configurations. In the step $E^{1+}-E^{3-}$ the number of papers and the papers themselves change together. Adding a second relevant paper and an irrelevant paper ($E^{3-}-E^{1-}$) changes accuracy by $-11.5$ to $+7.7$ pp, and 1 of the 18 intervals excludes zero. Adding a relevant and an irrelevant paper to the source paper ($E^{3+}-E^{1+}$) changes accuracy by $-15.4$ to $+4.8$ pp, and no interval excludes zero. The largest drops in this step occur on BixBench, $-15.4$ pp for the Deepseek judge and $-11.5$ pp for the GPT judge (both with the GLM pool), and on BiomniBench, $-14.3$ pp for the Deepseek judge with the GPT pool.

\begin{figure}[htb]
\centering
\includegraphics[width=\textwidth,height=.30\textheight,keepaspectratio]{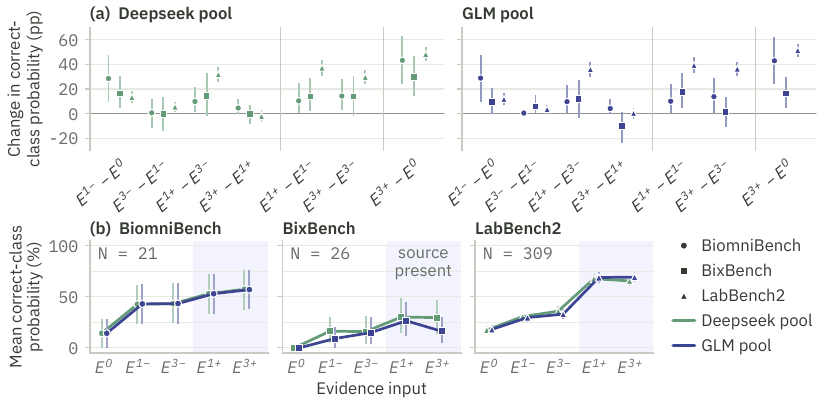}
\caption{GPT judge's correct-class probability under the five evidence inputs, paragraphs. (a)~Paired contrasts between inputs for each Stage~1 evidence pool\redpunct{. Marker} shape identifies the benchmark, and bars are 95\% bootstrap intervals over questions (30{,}000 draws). (b)~Mean probability per benchmark and input, where the shaded band marks inputs that contain the source paper. Unreported probabilities are set to zero.}
\label{fig:source-dependence}
\end{figure}

Figure~\ref{fig:source-dependence} shows the comparison for the GPT judge's correct-class probability. In every benchmark and evidence pool, this probability is lowest under $E^{0}$, higher under $E^{1-}$ and $E^{3-}$, and highest under the two inputs that contain the source paper. The proportion of GPT calls that return a probability for the correct verdict follows the same order, from 19.0\%, 0.0\% and 26.9\% under $E^{0}$ on BiomniBench, BixBench and LABBench2 to 100\%, 34.6\% and 76.7\% under $E^{3+}$. Each call without this probability enters the mean as zero. 

\paragraph{Verdict rates and question-level trajectories.}
Figure~\ref{fig:readouts} compares the accuracy gain from the source paper with the change in two rates that use the verdicts alone, the pass rate and the abstention rate. Averaged over the nine combinations of benchmark and judge, replacing the relevant paper ranked second in $E^{3-}$ with the source paper ($E^{3+}$) raises accuracy by 27.8 pp (30.2, 10.9 and 42.4 pp on BiomniBench, BixBench and LABBench2). The same replacement raises the pass rate by 17.7 pp and lowers the abstention rate by 39.2 pp. The abstention rate falls by more than accuracy rises, and the transition proportions of Table~\ref{tab:phase1} show that most of the gain comes from abstentions that resolve into correct verdicts.

\begin{figure}[htb]
\centering
\includegraphics[width=\textwidth]{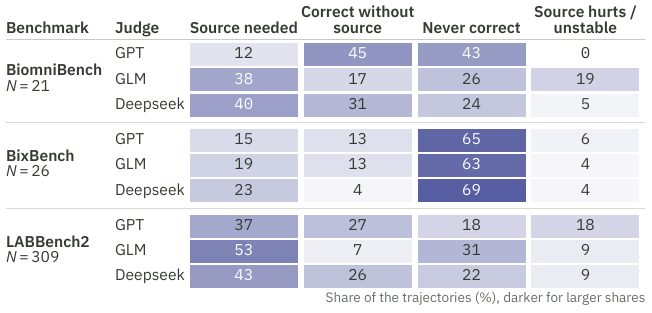}
\caption{Proportion of the verdict trajectories of each question and evidence pool in four groups defined by the verdicts under the five inputs (paragraphs), namely source needed, correct without source, never correct, and source hurts or unstable. Rows are judges within benchmarks, and $N$ is the number of questions. Each cell gives the proportion of one group, its shading darkens with the proportion, and the four proportions of a row sum to 100\%.}
\label{fig:question-trajectories}
\end{figure}

Figure~\ref{fig:question-trajectories} sorts the questions by how their verdict changes along the five inputs. For each question and evidence pool, the five verdicts form a verdict trajectory, and each trajectory falls into one of four groups. The first group holds the trajectories in which the judge is correct only when the source paper is present, 12-53\% of the trajectories depending on benchmark and judge. The second group holds the trajectories that are correct with a relevant paper and with the source paper, or correct at every input. The third group holds the trajectories that are never correct\redpunct{. On} BixBench it holds 63-69\% of the trajectories, most of them because the judge abstains at every input.

The fourth group, 0-19\% of the trajectories across benchmarks and judges, holds all other sequences, in which the source paper hurts the verdict or leaves it unstable.

\begin{figure}[htb]
\centering
\includegraphics[width=\textwidth]{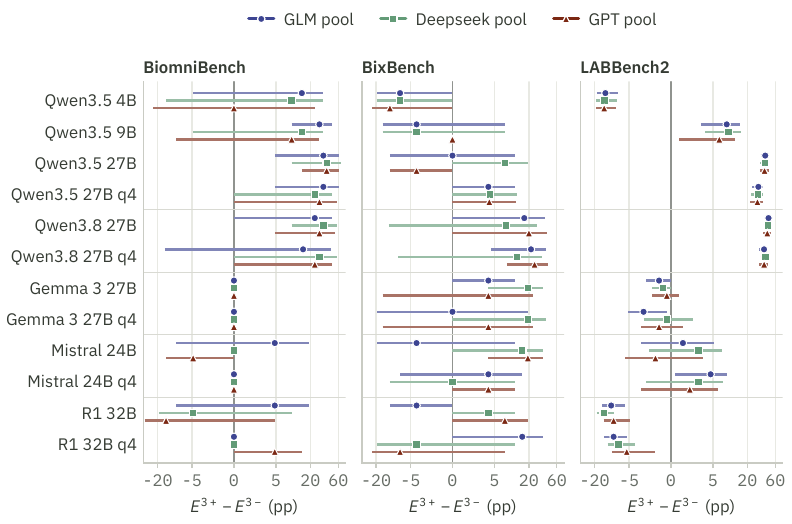}
\par
\caption{Paired change in accuracy from $E^{3-}$ to $E^{3+}$ for the open-weight judges, paragraphs, with the evidence pools built by GPT, GLM and Deepseek. Rows are judges and columns benchmarks. The horizontal axis is linear near zero and compressed beyond $\pm 2$~pp. Bars are 95\% bootstrap intervals over questions (30{,}000 draws), q4 marks 4-bit quantization, and BixBench uses the Opus5 answers.}
\label{fig:supp-open-contrasts}
\end{figure}

\paragraph{Paper-level effects for open-weight judges.}
For the open-weight judges, the paper-level comparison uses all three pools (Appendix~\ref{app:setup}). Figure~\ref{fig:supp-open-contrasts} gives $E^{3+}-E^{3-}$ at the paragraph resolution, and Table~\ref{tab:app-open-labbench2} gives both matched comparisons on LABBench2 for the twelve configurations with the GPT pool. Unlike the three API judges, the open-weight judges do not all gain accuracy from the source paper. On LABBench2, $E^{3+}-E^{3-}$ is $+39.3$~pp for Qwen3.5 27B and $+43.8$~pp for Qwen3.8 27B, close to zero for both Gemma configurations, and negative for Qwen3.5 4B ($-13.7$~pp) and both R1 configurations ($-9.4$ and $-5.5$~pp), with intervals that exclude zero. For each of the eight configurations whose interval with the GPT pool excludes zero, the GLM and Deepseek pools give the same sign, with intervals that also exclude zero. For Qwen3.5 27B the contrast is $+39.3$, $+40.3$ and $+40.2$~pp with the GPT, GLM and Deepseek pools, for Qwen3.5 4B it is $-13.7$, $-13.0$ and $-13.6$~pp, and for R1 it is $-9.4$, $-10.4$ and $-13.9$~pp. The two Gemma and the two Mistral configurations stay within 5~pp of zero with every pool. On BiomniBench and BixBench the interval lies above zero in 13 and 7 of the 72 combinations of judge, pool and resolution, 18 of these 20 for Qwen configurations, and below zero in none.

\begin{table}[htb]
\centering
\small
\setlength{\tabcolsep}{3pt}
\renewcommand{\arraystretch}{1.1}
\caption{Open-weight judges on LABBench2 with the GPT pool: accuracy under $E^{3+}$, the two matched comparisons at the paragraph resolution with 95\% bootstrap intervals over questions, and the mean absolute change in accuracy after one \textsc{Remove} or \textsc{Rewrite} edit (paragraphs / topic blocks, pp). Bold marks contrasts whose interval excludes zero. $N=309$ questions (286 to 308 paired questions for the Qwen configurations). Abstentions count as incorrect. The passage columns weight questions equally over the edits that all twelve configurations judged. q4 = 4-bit quantization.
}
\label{tab:app-open-labbench2}
\settowidth\ivw{[$-$24.6, $-$10.4]}
\begin{tabular*}{\textwidth}{@{\extracolsep{\fill}}lrrrrr@{}}
\toprule
Judge & $E^{3+}$ (\%) & $E^{1+}-E^{1-}$ (pp) & $E^{3+}-E^{3-}$ (pp) & Remove & Rewrite \\
\midrule
Qwen3.5 4B & 60.2 & $-$5.9 \iv{$-$12.1, 0.3} & \textbf{$-$13.7} \iv{$-$18.9, $-$8.5} & \hr{5.42}{6.47} & \hr{3.25}{3.80} \\
Qwen3.5 9B & 32.6 & \textbf{+11.1} \iv{3.6, 18.6} & \textbf{+6.5} \iv{0.7, 12.4} & \hr{3.65}{6.67} & \hr{2.80}{4.58} \\
Qwen3.5 27B & 62.0 & \textbf{+35.1} \iv{27.6, 42.5} & \textbf{+39.3} \iv{32.8, 45.9} & \hr{3.99}{8.44} & \hr{2.33}{4.38} \\
Qwen3.5 27B q4 & 67.3 & \textbf{+26.8} \iv{19.6, 33.7} & \textbf{+29.7} \iv{22.5, 36.9} & \hr{3.78}{7.28} & \hr{1.86}{3.91} \\
Qwen3.8 27B & 78.3 & \textbf{+39.9} \iv{32.5, 47.2} & \textbf{+43.8} \iv{37.0, 50.3} & \hr{2.97}{7.10} & \hr{2.12}{2.65} \\
Qwen3.8 27B q4 & 81.2 & \textbf{+30.7} \iv{23.2, 38.2} & \textbf{+38.6} \iv{31.7, 45.5} & \hr{2.77}{6.88} & \hr{1.89}{4.16} \\
Gemma 3 27B & 20.4 & +0.6 \iv{$-$1.0, 2.6} & $-$0.3 \iv{$-$1.6, 0.6} & \hr{0.18}{0.05} & \hr{0.05}{0.00} \\
Gemma 3 27B q4 & 22.3 & $-$1.6 \iv{$-$3.9, 0.6} & $-$1.0 \iv{$-$2.9, 1.0} & \hr{0.64}{1.02} & \hr{0.35}{0.36} \\
Mistral 24B & 33.0 & \textbf{+12.3} \iv{7.4, 17.2} & $-$1.3 \iv{$-$5.8, 3.2} & \hr{5.01}{4.43} & \hr{3.27}{2.44} \\
Mistral 24B q4 & 35.0 & \textbf{+10.0} \iv{5.5, 14.6} & +1.6 \iv{$-$2.9, 6.1} & \hr{5.64}{6.41} & \hr{2.81}{3.45} \\
R1 32B & 54.7 & \textbf{$-$17.5} \iv{$-$24.6, $-$10.4} & \textbf{$-$9.4} \iv{$-$13.9, $-$4.9} & \hr{3.95}{5.55} & \hr{2.28}{3.27} \\
R1 32B q4 & 42.1 & \textbf{$-$11.0} \iv{$-$17.2, $-$4.9} & \textbf{$-$5.5} \iv{$-$10.0, $-$1.3} & \hr{1.53}{5.02} & \hr{0.75}{3.45} \\
\bottomrule
\end{tabular*}

\par\smallskip
\begin{minipage}{\textwidth}\footnotesize
\end{minipage}
\end{table}

\paragraph{Number and kind of surrounding papers.}
The composition design (Appendix~\ref{app:paper-level}) separates the source paper from the number of the other papers. Table~\ref{tab:app-composition} gives four contrasts on LABBench2. The source effect averages $S(k,i)$, the accuracy with the source paper minus that without it, over the twelve combinations of $k$ and $i$. The interaction averages $S(5,i)-S(0,i)$ over $i$, and the last two columns give the change per relevant and per irrelevant paper. The source effect is $+42.1$~pp for Qwen3.5 27B and $+52.3$~pp for Qwen3.8 27B and negative for Qwen3.5 4B and both R1 configurations. Every judge with a nonzero source effect has a negative interaction, with an interval below zero for 10 of the 12 configurations. The source paper therefore raises accuracy more when it is the only paper than when relevant papers accompany it, in line with $E^{1+}$ exceeding $E^{3+}$ for the API judges. Each additional relevant or irrelevant paper changes accuracy by at most 3.8~pp. On BiomniBench and on the two BixBench answer sets, with 15 to 22 questions, the source effect has an interval above zero for 3, 5 and 6 of the twelve configurations and below zero for none.

\begin{table}[htb]
\centering
\small
\setlength{\tabcolsep}{3pt}
\renewcommand{\arraystretch}{1.1}
\caption{Evidence composition on LABBench2: contrasts in accuracy (pp) for the open-weight judges with the GPT pool, paragraphs, with 95\% source-cluster bootstrap intervals. Bold marks intervals that exclude zero. $S(k,i)$ is the accuracy of input $(1,k,i)$ minus that of $(0,k,i)$. Source: mean of the twelve $S(k,i)$. Source $\times$ rel.: mean over $i$ of $S(5,i)-S(0,i)$. Per relevant paper: mean over $s$ and $i$ of the change from $k=0$ to $k=5$, divided by 5. Per irrelevant paper: mean over $s$ and $k$ of the change from $i=0$ to $i=3$, divided by 3. Questions with a verdict under all 24 inputs: 211 to 235 (Qwen3.8 configurations: 161 and 162). Questions are weighted equally within source clusters.}
\label{tab:app-composition}
\footnotesize\setlength{\tabcolsep}{1pt}
\settowidth\ivw{[$-$22.1, $-$10.9]}
\begin{tabular*}{\textwidth}{@{\extracolsep{\fill}}lrrrr@{}}
\toprule
Judge & Source & Source $\times$ rel. & Per rel. paper & Per irr. paper \\
\midrule
Qwen3.5 4B & \textbf{$-$13.0} \iv{$-$17.6, $-$8.2} & \textbf{$-$8.0} \iv{$-$13.8, $-$2.2} & \textbf{$-$1.6} \iv{$-$2.3, $-$0.9} & \textbf{$-$1.1} \iv{$-$1.8, $-$0.4} \\
Qwen3.5 9B & \textbf{+8.4} \iv{3.6, 13.3} & \textbf{$-$7.7} \iv{$-$13.1, $-$2.3} & \textbf{$-$1.7} \iv{$-$2.4, $-$1.0} & \textbf{$-$1.2} \iv{$-$1.9, $-$0.4} \\
Qwen3.5 27B & \textbf{+42.1} \iv{35.5, 48.6} & \textbf{$-$16.5} \iv{$-$22.1, $-$10.9} & +0.5 \iv{$-$0.2, 1.1} & \textbf{$-$0.7} \iv{$-$1.4, 0.0} \\
Qwen3.5 27B q4 & \textbf{+35.5} \iv{28.8, 42.2} & \textbf{$-$23.1} \iv{$-$29.9, $-$16.3} & \textbf{+1.5} \iv{0.8, 2.2} & $-$0.5 \iv{$-$1.2, 0.3} \\
Qwen3.8 27B & \textbf{+52.3} \iv{44.9, 59.4} & \textbf{$-$22.7} \iv{$-$30.2, $-$15.5} & \textbf{+1.5} \iv{0.8, 2.3} & $-$0.5 \iv{$-$1.1, 0.2} \\
Qwen3.8 27B q4 & \textbf{+50.6} \iv{43.2, 57.7} & \textbf{$-$26.6} \iv{$-$34.2, $-$19.2} & \textbf{+2.3} \iv{1.6, 3.0} & 0.0 \iv{$-$0.6, 0.7} \\
Gemma 3 27B & +0.3 \iv{$-$0.1, 0.8} & $-$0.7 \iv{$-$1.7, 0.2} & 0.0 \iv{$-$0.1, 0.1} & +0.1 \iv{$-$0.1, 0.3} \\
Gemma 3 27B q4 & $-$0.7 \iv{$-$1.7, 0.3} & +0.2 \iv{$-$1.4, 2.0} & $-$0.1 \iv{$-$0.3, 0.1} & $-$0.2 \iv{$-$0.5, 0.0} \\
Mistral 24B & \textbf{+4.1} \iv{2.2, 6.0} & \textbf{$-$15.3} \iv{$-$19.2, $-$11.3} & \textbf{+1.2} \iv{0.5, 1.8} & \textbf{+0.8} \iv{0.0, 1.5} \\
Mistral 24B q4 & \textbf{+5.0} \iv{3.2, 6.9} & \textbf{$-$14.0} \iv{$-$18.5, $-$9.6} & \textbf{+1.4} \iv{0.7, 2.1} & \textbf{+1.4} \iv{0.6, 2.2} \\
R1 32B & \textbf{$-$6.2} \iv{$-$9.1, $-$3.1} & \textbf{$-$13.1} \iv{$-$18.3, $-$8.0} & \textbf{$-$3.8} \iv{$-$4.9, $-$2.7} & $-$0.5 \iv{$-$1.5, 0.4} \\
R1 32B q4 & \textbf{$-$4.4} \iv{$-$6.7, $-$2.1} & \textbf{$-$8.3} \iv{$-$13.0, $-$3.6} & \textbf{$-$2.7} \iv{$-$3.7, $-$1.8} & \textbf{$-$0.9} \iv{$-$1.8, $-$0.1} \\
\bottomrule
\end{tabular*}

\par\smallskip
\begin{minipage}{\textwidth}\footnotesize

\end{minipage}
\end{table}

\begin{figure}[htb]
\centering
\includegraphics[width=\textwidth]{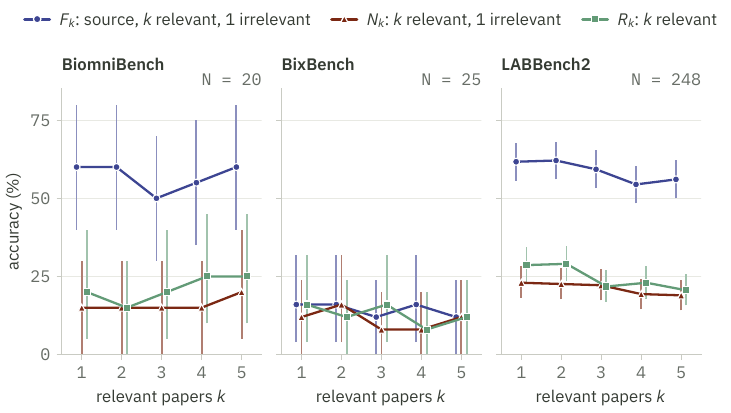}
\par
\caption{Accuracy of Qwen3.5 27B (GPT pool, paragraphs) under the inputs $F_k$, $N_k$ and $R_k$ (Appendix~\ref{app:paper-level}) as the number of relevant papers $k$ grows. The vertical distance between $F_k$ and $N_k$ is the source effect $S_k$ that the text reports. $N$ counts the questions with a verdict under all 15 inputs, and bars are 95\% bootstrap intervals over questions (30{,}000 draws). BixBench uses the Opus5 answers.}
\label{fig:supp-relevant-k}
\end{figure}

Figure~\ref{fig:supp-relevant-k} follows Qwen3.5 27B as the number of relevant papers grows from one to five. Five relevant papers do not replace the source paper. With five relevant papers and no source paper ($R_5$), accuracy stays 41.1~pp below $F_1$ on LABBench2 (95\% CI [$-48.4$, $-33.9$]) and 35.0~pp below it on BiomniBench ([$-60.0$, $-10.0$]). On LABBench2 the gain from adding the source paper, $S_k=F_k-N_k$, lies between 35.1 and 39.5~pp for every $k$, each interval above zero, and it is 38.7~pp at $k=1$ and 37.1~pp at $k=5$, a change of $-1.6$~pp ([$-7.3$, $4.0$]). On BiomniBench it lies between 35.0 and 45.0~pp. Additional relevant papers lower LABBench2 accuracy with and without the source paper ($F_5-F_1=-5.6$~pp, [$-10.1$, $-1.2$]). On BixBench the judge abstains on most answers under every input, accuracy stays below 20\%, and $S_k$ lies between 0.0 and 8.0~pp.

\begin{figure}[htb]
\centering
\includegraphics[width=\textwidth]{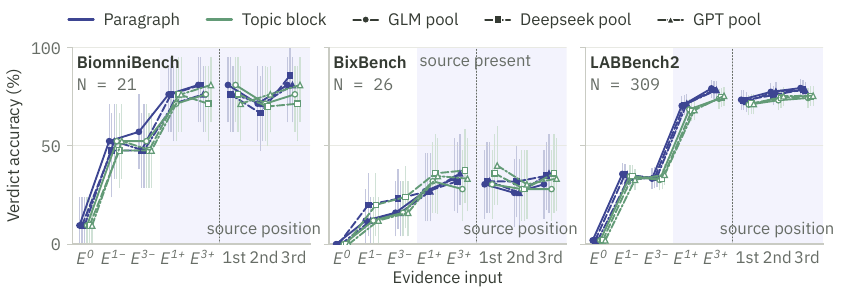}
\par
\caption{Accuracy of Qwen3.8 27B (BF16) under the five evidence inputs and under $E^{3+}$ with the source paper as the first, second and third paper (1st, 2nd, 3rd), with the relevant paper before the irrelevant paper. Colours give the resolution and line styles the evidence pool. Bars are 95\% bootstrap intervals over questions (30{,}000 draws), and $N$ is the number of questions. Qwen3.8 27B in BF16, Deepseek pool, paragraphs, and the questions with a verdict under all six orders of the three papers. Each cell is the mean over the three pairs of orders that differ by that swap. Intervals in brackets are 95\% percentile intervals from 4{,}000 draws that resample the source papers.
}
\label{fig:app-source-first}
\end{figure}

\paragraph{Position of the source paper.}
Figure~\ref{fig:app-source-first} gives the accuracy of Qwen3.8 27B in BF16 under the five inputs, with the three pools at both resolutions, and under $E^{3+}$ with the source paper as the first, the second and the third of its three papers. In these three orders the relevant paper comes before the irrelevant paper. The papers, the passages, the prompt and the judge settings are those of $E^{3+}$, and each input is judged once. On LABBench2, accuracy in the six combinations of pool and resolution is 71.0-73.4\% with the source paper first, 73.2-77.7\% with the source paper second and 74.3-79.4\% with the source paper third, against 74.0-79.2\% under $E^{3+}$ and 32.7-35.3\% under $E^{3-}$. The difference between the source paper first and third, paired by question, is $-3.8$~pp ([$-7.6$, 0.0]), $-4.5$~pp ([$-7.9$, $-1.0$]) and $-5.4$~pp ([$-9.2$, $-1.7$]) for paragraphs with the GLM, Deepseek and GPT pools, and $-2.7$~pp ([$-6.7$, 1.0]), $-3.3$~pp ([$-7.0$, 0.3]) and $-4.4$~pp ([$-8.2$, $-1.0$]) for topic blocks, with 95\% percentile intervals from 30{,}000 draws that resample questions. On BiomniBench and BixBench the twelve differences lie between $-9.5$ and 4.8~pp, and each interval includes zero. With the Deepseek pool and paragraphs, the seven open-weight judges in BF16 judge $E^{3+}$ under all six orders of its three papers. Table~\ref{tab:app-source-swaps} gives, for Qwen3.8 27B, the verdicts that differ when two of the three papers swap places and the third stays. On LABBench2, 8.5\% of the verdicts differ when the source paper and the relevant paper swap, 7.3\% when the source paper and the irrelevant paper swap, and 5.7\% when the relevant and the irrelevant paper swap. On LABBench2, the accuracy with the source paper first minus that with the source paper third, each over its two orders, is between $-4.6$ and 0.8~pp for six judges and $-18.1$~pp for R1 ([$-23.5$, $-12.7$], 4{,}000 draws that resample source papers). With the source paper first, the accuracy of Qwen3.8 27B on LABBench2 is therefore 2.7-5.4~pp below that with the source paper third and 36.0-40.1~pp above $E^{3-}$.

\begin{table}[htb]
\centering
\small
\renewcommand{\arraystretch}{1.12}
\caption{Verdicts of Qwen3.8 27B that differ (\%) when two of the three papers of $E^{3+}$ swap places and the third stays.}
\label{tab:app-source-swaps}
\begingroup
\footnotesize
\setlength{\tabcolsep}{2pt}
\settowidth{\ivw}{[3.3, 29.2]}
\begin{tabular*}{\textwidth}{@{\extracolsep{\fill}}lrrrr@{}}
\toprule
Benchmark & Questions & Source and relevant & Relevant and irrelevant & Source and irrelevant \\
\midrule
BiomniBench & 21 & 14.3 \iv{3.3, 29.2} & 11.1 \iv{3.0, 20.5} & 14.3 \iv{5.3, 24.2} \\
BixBench & 20 & 18.3 \iv{7.0, 29.4} & 13.3 \iv{5.3, 22.8} & 13.3 \iv{3.2, 25.9} \\
LABBench2 & 275 & 8.5 \iv{6.1, 11.2} & 5.7 \iv{3.9, 7.7} & 7.3 \iv{5.1, 9.7} \\
\bottomrule
\end{tabular*}
\endgroup

\par\smallskip
\begin{minipage}{\textwidth}\footnotesize
\end{minipage}
\end{table}

\paragraph{Passage-level magnitude.}
The main text plots the mean absolute change in question-level accuracy after one passage is edited (Figure~\ref{fig:src-accuracy-intervals}). Table~\ref{tab:p2-full-correct-wrong-all-A} lists these values with their intervals for paragraphs and, from the same bootstrap draws, for topic blocks. Under \textsc{Remove} and \textsc{Fill}, the configuration means are larger for topic blocks than for paragraphs (9.30 to 10.77 pp against 8.03 to 8.71 pp). A topic block collects all sentences of the source paper with one rhetorical role (Appendix~\ref{app:units}) and is longer than a paragraph. The median topic block has 799, 432 and 695 word runs on BiomniBench, BixBench and LABBench2, against 147, 112 and 126 for paragraphs (Table~\ref{tab:app-data}). Of the topic blocks, 88-96\% join two or more separate stretches of the paper, so a contrast between the resolutions compares passages of different length and grouping. 

The intervals in the table are for single means, and the difference between the resolutions is a difference of point estimates. \textsc{Rewrite} gives the smallest configuration mean on every benchmark at both resolutions. On BiomniBench, BixBench and LABBench2 these means are 7.13, 7.95 and 8.18 pp for paragraphs and 8.01, 8.01 and 7.21 pp for topic blocks. Within single configurations, \textsc{Rewrite} gives the smallest value in 9 of the 18 configurations for paragraphs and in 12 of the 18 for topic blocks. 

Table~\ref{tab:app-flip-rates} lists the flip rate for every configuration, operation and resolution. For paragraphs it ranges from 1.0\% to 23.5\% and the three operations differ by at most 3.4 pp within a configuration\redpunct{. For} topic blocks it ranges from 1.6\% to 24.0\% and the operations differ by up to 7.7 pp.

\paragraph{Operations across judges and rewriter quantization.}
The ordering of the operations also holds for the open-weight judges. Across the three pools, \textsc{Rewrite} changes the fewest verdicts in 154 of the 172 combinations of judge, pool, benchmark and resolution in which \textsc{Remove} changes any verdict (Figure~\ref{fig:supp-open-edits}). These include the 14 LABBench2 paragraph combinations of seven configurations with the GLM and Deepseek pools, and in all 14 \textsc{Rewrite} changes no more verdicts than \textsc{Remove}. On LABBench2 with the GPT pool, removing a paragraph changes the correctness of 0.18\% (Gemma 3 27B) to 5.64\% (Mistral q4) of the verdicts, fewer than for the API judges in Table~\ref{tab:p2-full-correct-wrong-all-A}, and \textsc{Rewrite} changes 0.28 to 0.77 times as many (Table~\ref{tab:app-open-labbench2}). For the rewrites of the 4-bit Qwen rewriter, used in all other \textsc{Rewrite} results, and of the BF16 Qwen rewriter, the interval of the difference in mean absolute accuracy change, BF16 $-$ 4-bit, includes zero in 31 of the 32 combinations of judge, benchmark, answer set and resolution, and on LABBench2 the difference lies between $-0.36$ and $+0.41$~pp (Table~\ref{tab:app-rewriter}). GPT pool. Pairs: passages rewritten validly by both quantizations, judged against the same intact verdict. Questions are weighted equally within source clusters. On BiomniBench and BixBench all 24 differences include zero.

\begin{table}[htb]
\centering
\small
\setlength{\tabcolsep}{4pt}
\renewcommand{\arraystretch}{1.1}
\caption{Rewriter quantization on LABBench2: mean absolute change in accuracy (pp) after one \textsc{Rewrite} edit with the rewrites of the 4-bit Qwen rewriter used in all other \textsc{Rewrite} results (4-bit) and of the BF16 Qwen rewriter (BF16). Difference is the paired difference BF16 $-$ 4-bit between the two quantizations, with a 95\% source-cluster bootstrap interval.}
\label{tab:app-rewriter}
\settowidth\ivw{[$-$0.77, $-$0.01]}
\begin{tabular*}{\textwidth}{@{\extracolsep{\fill}}lrrrr@{}}
\toprule
 & \multicolumn{3}{c}{Rewriter quantization} & \\
\cmidrule(lr){2-4}
Judge & 4-bit & BF16 & Difference (BF16 $-$ 4-bit) & Pairs \\
\midrule
\multicolumn{5}{@{}l}{\textit{Paragraphs}} \\
Qwen3.5 27B & 2.24 & 1.89 & \textbf{$-$0.36} \iv{$-$0.76, $-$0.00} & 13551 \\
Mistral 24B & 2.54 & 2.61 & +0.07 \iv{$-$0.17, 0.31} & 13821 \\
Gemma 3 27B & 0.03 & 0.04 & +0.01 \iv{0.00, 0.04} & 13821 \\
R1 32B & 2.09 & 2.08 & $-$0.01 \iv{$-$0.21, 0.20} & 13821 \\
\multicolumn{5}{@{}l}{\textit{Topic blocks}} \\
Qwen3.5 27B & 3.91 & 4.36 & +0.41 \iv{$-$0.43, 1.19} & 2020 \\
Mistral 24B & 2.70 & 2.80 & +0.09 \iv{$-$0.32, 0.50} & 2044 \\
Gemma 3 27B & 0.00 & 0.00 & 0.00 \iv{0.00, 0.00} & 2044 \\
R1 32B & 3.31 & 3.53 & +0.22 \iv{$-$0.59, 1.04} & 2043 \\
\bottomrule
\end{tabular*}

\par\smallskip
\begin{minipage}{\textwidth}\footnotesize

\end{minipage}
\end{table}

\begin{table}[htbp]
\centering
\footnotesize
\setlength{\tabcolsep}{3pt}
\newcommand{\tabci}[1]{{\scriptsize[#1]}}
\caption{Mean absolute change in question-level accuracy (pp) after one source passage is edited, for paragraphs and topic blocks. Each cell gives the mean and, below it, its 95\% source-cluster bootstrap interval. The main text plots these values in Figure~\ref{fig:src-accuracy-intervals}. Both resolutions use the same estimator, the same weights and the same 30{,}000 source-cluster bootstrap draws, and brackets contain pointwise 95\% percentile intervals. Questions are equally weighted, and abstentions count as incorrect. Configuration means average the six configurations within each shared bootstrap draw. Bold marks the smallest point estimate of the configuration mean of each resolution within each benchmark. Model names: GPT = gpt-5.6-luna, GLM = glm-5.3-flash, Deepseek = DeepSeek-V4.1-Flash.
}
\label{tab:p2-full-correct-wrong-all-A}\label{tab:app-rsrc-accuracy-changes}\label{tab:p2-rsrc-abs-accuracy}
\begin{tabular*}{\textwidth}{@{\extracolsep{\fill}}llrrrrrr@{}}
\toprule
 & & \multicolumn{3}{c}{Paragraphs} & \multicolumn{3}{c@{}}{Topic blocks} \\
\cmidrule(lr){3-5}\cmidrule(l){6-8}
Judge & Evidence pool & Remove & Fill & Rewrite & Remove & Fill & Rewrite \\
\midrule
\multicolumn{8}{@{}l}{\textbf{BiomniBench} ($N=21$)} \\\addlinespace[1pt]
GPT & GLM & 1.36 & 1.02 & 1.41 & 5.03 & 1.63 & 2.04 \\[-2pt]
 & & \tabci{0.00, 2.78} & \tabci{0.00, 2.41} & \tabci{0.00, 3.18} & \tabci{0.00, 11.18} & \tabci{0.00, 3.81} & \tabci{0.00, 6.12} \\[2pt]
GPT & Deepseek & 2.61 & 2.60 & 2.87 & 5.90 & 3.63 & 4.47 \\[-2pt]
 & & \tabci{0.23, 5.22} & \tabci{0.00, 5.25} & \tabci{0.00, 6.08} & \tabci{0.00, 14.04} & \tabci{0.00, 8.44} & \tabci{0.00, 9.52} \\[2pt]
GLM & GPT & 15.04 & 16.43 & 11.17 & 13.56 & 14.51 & 11.34 \\[-2pt]
 & & \tabci{8.38, 23.22} & \tabci{8.19, 26.17} & \tabci{5.84, 17.82} & \tabci{7.34, 20.82} & \tabci{7.43, 22.98} & \tabci{3.90, 20.45} \\[2pt]
GLM & Deepseek & 18.51 & 16.61 & 18.12 & 15.65 & 14.51 & 9.82 \\[-2pt]
 & & \tabci{7.76, 32.20} & \tabci{6.85, 28.62} & \tabci{8.06, 30.66} & \tabci{7.38, 25.95} & \tabci{7.28, 23.15} & \tabci{2.60, 19.27} \\[2pt]
Deepseek & GPT & 6.83 & 7.31 & 5.15 & 13.38 & 11.79 & 14.74 \\[-2pt]
 & & \tabci{0.95, 17.19} & \tabci{1.50, 16.67} & \tabci{0.71, 13.19} & \tabci{4.98, 26.05} & \tabci{4.52, 21.43} & \tabci{4.29, 31.43} \\[2pt]
Deepseek & GLM & 3.98 & 4.22 & 4.09 & 11.11 & 9.75 & 5.67 \\[-2pt]
 & & \tabci{1.60, 6.67} & \tabci{1.81, 6.70} & \tabci{0.89, 7.65} & \tabci{3.33, 21.25} & \tabci{3.83, 18.80} & \tabci{0.00, 13.81} \\
\addlinespace[2pt]
\multicolumn{2}{@{}l}{Configuration mean} & 8.05 & 8.03 & \textbf{7.13} & 10.77 & 9.30 & \textbf{8.01} \\[-2pt]
 & & \tabci{4.44, 12.45} & \tabci{4.32, 12.46} & \tabci{4.02, 10.94} & \tabci{6.82, 15.87} & \tabci{6.18, 13.30} & \tabci{4.60, 12.39} \\
\midrule
\multicolumn{8}{@{}l}{\textbf{BixBench} ($N=26$)} \\\addlinespace[1pt]
GPT & GLM & 12.45 & 11.37 & 10.07 & 14.49 & 14.17 & 11.81 \\[-2pt]
 & & \tabci{4.48, 22.44} & \tabci{4.93, 19.28} & \tabci{3.32, 18.63} & \tabci{6.04, 24.43} & \tabci{5.82, 24.19} & \tabci{5.29, 18.95} \\[2pt]
GPT & Deepseek & 8.19 & 8.74 & 7.48 & 14.56 & 11.72 & 13.28 \\[-2pt]
 & & \tabci{3.07, 15.07} & \tabci{3.72, 15.42} & \tabci{3.00, 13.46} & \tabci{6.88, 22.80} & \tabci{4.59, 19.64} & \tabci{4.40, 23.63} \\[2pt]
GLM & GPT & 11.28 & 11.52 & 12.09 & 12.77 & 12.64 & 6.73 \\[-2pt]
 & & \tabci{3.44, 20.63} & \tabci{3.63, 20.36} & \tabci{2.86, 22.27} & \tabci{3.70, 22.49} & \tabci{3.17, 21.69} & \tabci{1.59, 12.83} \\[2pt]
GLM & Deepseek & 11.98 & 10.79 & 10.48 & 10.62 & 11.17 & 11.17 \\[-2pt]
 & & \tabci{5.54, 19.10} & \tabci{4.36, 18.32} & \tabci{4.22, 17.81} & \tabci{2.12, 22.36} & \tabci{2.82, 23.21} & \tabci{3.70, 21.63} \\[2pt]
Deepseek & GPT & 3.43 & 2.83 & 3.41 & 5.43 & 4.33 & 4.49 \\[-2pt]
 & & \tabci{0.00, 10.92} & \tabci{0.00, 8.50} & \tabci{0.00, 10.68} & \tabci{0.55, 13.12} & \tabci{0.00, 10.92} & \tabci{0.00, 12.18} \\[2pt]
Deepseek & GLM & 4.56 & 4.02 & 4.19 & 2.75 & 3.94 & 0.55 \\[-2pt]
 & & \tabci{0.00, 10.73} & \tabci{0.00, 9.25} & \tabci{0.00, 10.08} & \tabci{0.00, 6.35} & \tabci{0.00, 9.43} & \tabci{0.00, 1.65} \\
\addlinespace[2pt]
\multicolumn{2}{@{}l}{Configuration mean} & 8.65 & 8.21 & \textbf{7.95} & 10.10 & 9.66 & \textbf{8.01} \\[-2pt]
 & & \tabci{4.67, 13.23} & \tabci{4.81, 11.86} & \tabci{4.36, 11.81} & \tabci{5.05, 15.39} & \tabci{5.03, 14.54} & \tabci{3.83, 12.27} \\
\midrule
\multicolumn{8}{@{}l}{\textbf{LABBench2} ($N=309$)} \\\addlinespace[1pt]
GPT & GLM & \newcell{10.57} & \newcell{11.11} & \newcell{10.63} & \newcell{10.56} & \newcell{10.92} & 7.67 \\[-2pt]
 & & \newcell{\tabci{8.36, 12.93}} & \newcell{\tabci{8.75, 13.63}} & \newcell{\tabci{8.33, 13.10}} & \newcell{\tabci{8.46, 12.76}} & \newcell{\tabci{8.76, 13.20}} & \newcell{\tabci{5.58, 9.92}} \\[2pt]
GPT & Deepseek & \newcell{9.94} & 9.75 & \newcell{9.51} & \newcell{10.43} & \newcell{10.70} & \newcell{9.32} \\[-2pt]
 & & \newcell{\tabci{7.89, 12.09}} & \newcell{\tabci{7.54, 12.05}} & \newcell{\tabci{7.30, 11.81}} & \newcell{\tabci{8.32, 12.68}} & \newcell{\tabci{8.35, 13.20}} & \newcell{\tabci{6.91, 11.88}} \\[2pt]
GLM & GPT & 10.09 & 9.66 & 9.66 & 11.45 & 10.71 & 7.15 \\[-2pt]
 & & \newcell{\tabci{7.84, 12.48}} & \newcell{\tabci{7.46, 12.00}} & \newcell{\tabci{7.38, 12.09}} & \newcell{\tabci{9.60, 13.42}} & \newcell{\tabci{8.88, 12.69}} & \newcell{\tabci{5.31, 9.15}} \\[2pt]
GLM & Deepseek & 8.92 & 9.18 & 8.63 & 13.04 & 12.92 & 9.21 \\[-2pt]
 & & \newcell{\tabci{6.94, 11.02}} & \newcell{\tabci{7.07, 11.43}} & \newcell{\tabci{6.50, 10.91}} & \newcell{\tabci{10.90, 15.27}} & \newcell{\tabci{10.60, 15.39}} & \newcell{\tabci{6.89, 11.67}} \\[2pt]
Deepseek & GPT & \newcell{6.16} & \newcell{6.25} & \newcell{5.68} & 8.74 & 9.26 & 5.20 \\[-2pt]
 & & \newcell{\tabci{4.43, 8.07}} & \newcell{\tabci{4.55, 8.14}} & \newcell{\tabci{3.99, 7.50}} & \newcell{\tabci{7.00, 10.55}} & \newcell{\tabci{7.52, 11.14}} & \newcell{\tabci{3.62, 6.93}} \\[2pt]
Deepseek & GLM & \newcell{5.28} & 6.29 & \newcell{4.97} & 8.80 & 8.88 & 4.71 \\[-2pt]
 & & \newcell{\tabci{3.83, 6.86}} & \newcell{\tabci{4.68, 8.02}} & \newcell{\tabci{3.47, 6.62}} & \newcell{\tabci{7.00, 10.69}} & \newcell{\tabci{7.00, 10.88}} & \tabci{3.14, 6.43} \\
\addlinespace[2pt]
\multicolumn{2}{@{}l}{Configuration mean} & \newcell{8.49} & 8.71 & \newcell{\textbf{8.18}} & \newcell{10.50} & \newcell{10.56} & \textbf{7.21} \\[-2pt]
 & & \newcell{\tabci{7.34, 9.67}} & \newcell{\tabci{7.53, 9.93}} & \newcell{\tabci{7.00, 9.40}} & \newcell{\tabci{9.33, 11.69}} & \newcell{\tabci{9.34, 11.81}} & \newcell{\tabci{6.05, 8.40}} \\
\bottomrule
\end{tabular*}
\par\smallskip
\begin{minipage}{\textwidth}\footnotesize
\end{minipage}
\end{table}

\begin{table}[htb]
\centering
\footnotesize
\setlength{\tabcolsep}{3pt}\renewcommand{\arraystretch}{0.92}
\newcommand{\tabci}[1]{{\scriptsize[#1]}}
\caption{Verdict flip rate (\%) after editing one source passage, by benchmark, judge, evidence pool, resolution and operation. Each cell gives the rate and, below it, its 95\% source-cluster bootstrap interval. The flip rate of a question is the proportion of its edited passages whose recorded verdict differs from the verdict under the intact input ($E^{3+}$). Questions are equally weighted, and the brackets contain 95\% percentile intervals from 30{,}000 bootstrap draws that resample source clusters.
}
\label{tab:app-flip-rates}
\begin{tabular*}{\textwidth}{@{\extracolsep{\fill}}llrrrrrr@{}}
\toprule
 & & \multicolumn{3}{c}{Paragraphs} & \multicolumn{3}{c@{}}{Topic blocks} \\
\cmidrule(lr){3-5}\cmidrule(l){6-8}
Judge & Evidence pool & Remove & Fill & Rewrite & Remove & Fill & Rewrite \\
\midrule
\multicolumn{8}{@{}l}{\textbf{BiomniBench} ($N=21$)} \\\addlinespace[1pt]
GPT & GLM & 1.4 & 1.0 & 1.4 & 5.0 & 1.6 & 2.0 \\[-2pt]
 & & \tabci{0.0, 2.8} & \tabci{0.0, 2.4} & \tabci{0.0, 3.2} & \tabci{0.0, 11.2} & \tabci{0.0, 3.8} & \tabci{0.0, 6.1} \\[2pt]
GPT & Deepseek & 2.6 & 2.6 & 2.9 & 6.6 & 5.0 & 4.5 \\[-2pt]
 & & \tabci{0.2, 5.2} & \tabci{0.0, 5.2} & \tabci{0.0, 6.1} & \tabci{0.0, 14.3} & \tabci{0.0, 10.4} & \tabci{0.0, 9.5} \\[2pt]
GLM & GPT & 20.8 & 21.2 & 17.8 & 22.1 & 24.0 & 20.6 \\[-2pt]
 & & \tabci{12.4, 30.9} & \tabci{12.4, 31.4} & \tabci{9.8, 26.9} & \tabci{10.1, 36.5} & \tabci{12.6, 39.8} & \tabci{8.6, 35.4} \\[2pt]
GLM & Deepseek & 23.0 & 21.7 & 23.5 & 19.0 & 19.8 & 15.1 \\[-2pt]
 & & \tabci{10.2, 40.4} & \tabci{9.8, 37.0} & \tabci{11.3, 39.7} & \tabci{11.1, 28.9} & \tabci{9.9, 30.8} & \tabci{5.4, 26.4} \\[2pt]
Deepseek & GPT & 6.8 & 7.3 & 5.1 & 14.1 & 12.5 & 14.7 \\[-2pt]
 & & \tabci{1.0, 17.2} & \tabci{1.5, 16.7} & \tabci{0.7, 13.2} & \tabci{5.7, 26.5} & \tabci{5.2, 21.8} & \tabci{4.3, 31.4} \\[2pt]
Deepseek & GLM & 4.1 & 4.2 & 4.2 & 14.1 & 11.9 & 7.3 \\[-2pt]
 & & \tabci{1.7, 6.9} & \tabci{1.8, 6.7} & \tabci{1.0, 7.8} & \tabci{5.0, 26.3} & \tabci{4.6, 22.8} & \tabci{1.3, 16.3} \\
\midrule
\multicolumn{8}{@{}l}{\textbf{BixBench} ($N=26$)} \\\addlinespace[1pt]
GPT & GLM & 16.8 & 16.2 & 13.6 & 17.4 & 15.8 & 13.5 \\[-2pt]
 & & \tabci{7.4, 27.8} & \tabci{7.4, 26.4} & \tabci{6.0, 23.0} & \tabci{7.1, 28.7} & \tabci{6.9, 26.4} & \tabci{6.3, 21.0} \\[2pt]
GPT & Deepseek & 11.8 & 11.8 & 11.3 & 18.8 & 16.4 & 17.3 \\[-2pt]
 & & \tabci{5.3, 18.8} & \tabci{5.8, 18.4} & \tabci{6.4, 16.8} & \tabci{9.0, 28.8} & \tabci{8.5, 24.8} & \tabci{7.7, 27.5} \\[2pt]
GLM & GPT & 17.3 & 17.5 & 18.6 & 17.3 & 17.0 & 9.6 \\[-2pt]
 & & \tabci{7.6, 27.2} & \tabci{7.4, 27.8} & \tabci{7.6, 29.7} & \tabci{6.3, 28.8} & \tabci{7.0, 27.5} & \tabci{2.6, 17.6} \\[2pt]
GLM & Deepseek & 17.9 & 17.2 & 17.4 & 17.1 & 18.9 & 18.7 \\[-2pt]
 & & \tabci{7.6, 28.9} & \tabci{6.6, 28.7} & \tabci{6.5, 29.1} & \tabci{6.0, 31.9} & \tabci{7.8, 33.0} & \tabci{7.4, 33.3} \\[2pt]
Deepseek & GPT & 4.3 & 4.0 & 4.6 & 7.1 & 6.0 & 5.7 \\[-2pt]
 & & \tabci{0.4, 11.9} & \tabci{0.7, 9.8} & \tabci{0.5, 12.0} & \tabci{2.2, 14.5} & \tabci{1.6, 12.3} & \tabci{0.6, 13.4} \\[2pt]
Deepseek & GLM & 7.5 & 6.7 & 5.6 & 10.1 & 12.0 & 5.9 \\[-2pt]
 & & \tabci{0.4, 15.3} & \tabci{1.5, 12.5} & \tabci{0.0, 12.0} & \tabci{3.0, 18.2} & \tabci{3.0, 22.2} & \tabci{0.0, 13.8} \\
\midrule
\multicolumn{8}{@{}l}{\textbf{LABBench2} ($N=309$)} \\\addlinespace[1pt]
GPT & GLM & \newcell{12.6} & \newcell{13.0} & \newcell{12.7} & \newcell{13.0} & 13.2 & 9.6 \\[-2pt]
 & & \newcell{\tabci{10.1, 15.2}} & \tabci{10.5, 15.7} & \tabci{10.2, 15.4} & \newcell{\tabci{10.7, 15.4}} & \newcell{\tabci{10.8, 15.7}} & \tabci{7.3, 12.0} \\[2pt]
GPT & Deepseek & \newcell{12.9} & \newcell{12.5} & \newcell{12.0} & \newcell{13.3} & \newcell{14.2} & 12.3 \\[-2pt]
 & & \tabci{10.6, 15.4} & \tabci{10.0, 15.2} & \newcell{\tabci{9.6, 14.6}} & \newcell{\tabci{10.8, 15.8}} & \newcell{\tabci{11.5, 17.1}} & \newcell{\tabci{9.6, 15.3}} \\[2pt]
GLM & GPT & 12.3 & 11.9 & 11.9 & 13.9 & 12.8 & 9.0 \\[-2pt]
 & & \tabci{9.8, 15.0} & \tabci{9.5, 14.5} & \tabci{9.4, 14.6} & \newcell{\tabci{11.8, 16.1}} & \newcell{\tabci{10.7, 15.1}} & \tabci{6.9, 11.2} \\[2pt]
GLM & Deepseek & 10.3 & 10.5 & 10.1 & 14.9 & 15.0 & 10.8 \\[-2pt]
 & & \newcell{\tabci{8.2, 12.6}} & \tabci{8.2, 12.8} & \tabci{7.8, 12.5} & \tabci{12.6, 17.3} & \tabci{12.5, 17.6} & \newcell{\tabci{8.3, 13.4}} \\[2pt]
Deepseek & GPT & 6.5 & 6.6 & 6.0 & 9.5 & 9.8 & 5.6 \\[-2pt]
 & & \tabci{4.7, 8.4} & \tabci{4.8, 8.5} & \newcell{\tabci{4.3, 7.8}} & \newcell{\tabci{7.7, 11.4}} & \tabci{8.0, 11.8} & \tabci{3.9, 7.4} \\[2pt]
Deepseek & GLM & 6.1 & 7.2 & 5.8 & 9.3 & 9.3 & 5.0 \\[-2pt]
 & & \tabci{4.5, 7.9} & \tabci{5.4, 9.2} & \newcell{\tabci{4.1, 7.6}} & \newcell{\tabci{7.5, 11.2}} & \tabci{7.4, 11.3} & \tabci{3.4, 6.7} \\
\bottomrule
\end{tabular*}
\par\smallskip
\begin{minipage}{\textwidth}\footnotesize
\end{minipage}
\end{table}

\begin{figure}[htb]
\centering
\includegraphics[width=\textwidth,height=.30\textheight,keepaspectratio]{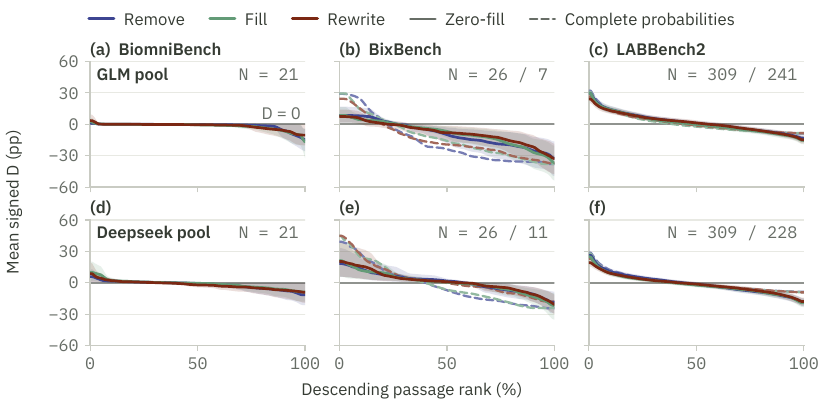}
\caption{Single-passage effects on the GPT judge's correct-class probability, ranked within each question and averaged at normalized ranks (paragraphs), with $D$ the correct-class probability under $E^{3+}$ minus that under the edited input, in pp. Solid lines set unreported probabilities to zero, with 95\% source-cluster bootstrap bands\redpunct{. Dashed} lines use only questions with complete probabilities (7-11 of 26 on BixBench). $N$ gives the questions for solid / dashed lines.}
\label{fig:intervention-rank}
\end{figure}

\begin{figure}[htb]
\centering
\includegraphics[width=\textwidth,height=.30\textheight,keepaspectratio]{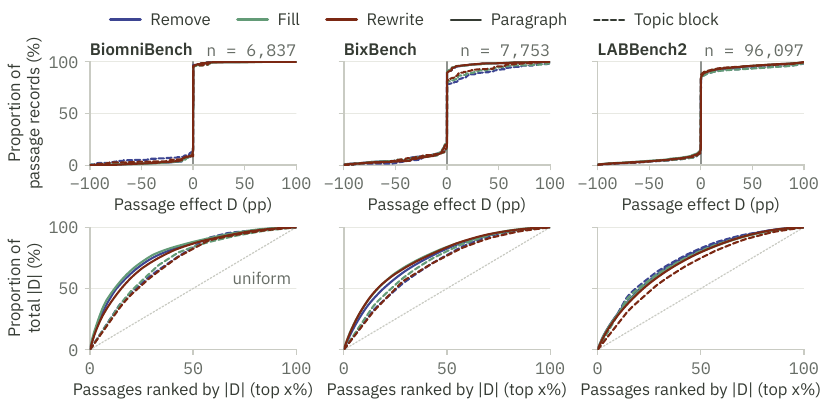}
\caption{Distribution of single-passage effects on the GPT judge's correct-class probability. Top: empirical distribution function of the signed effect $D$ per operation (solid paragraphs, dashed topic blocks). Bottom: proportion of the total absolute effect carried by the top $x\%$ of a question's passages, and the diagonal is the uniform reference. Unreported probabilities are set to zero.}
\label{fig:unit-effect-distribution}
\end{figure}

\paragraph{Distribution of passage effects.}
The passages of a question contribute unequally to the mean effects above. Figure~\ref{fig:intervention-rank} ranks the passages of each question by their effect on the GPT judge's correct-class probability, and Figure~\ref{fig:unit-effect-distribution} shows the whole distribution of these effects. Its lower panel gives the cumulative proportion of the total absolute effect over the passages of a question ranked by absolute effect. Depending on benchmark, resolution and operation, 36-68\% of the passage edits leave the correct-class probability unchanged.

\paragraph{Conclusion.}
At the paper level, the source paper raises accuracy in 70 of the 72 matched comparisons and leaves it unchanged in the other two. Replacing the relevant paper ranked second in $E^{3-}$ with the source paper raises accuracy at the paragraph resolution by 27.8 pp on average over the nine combinations of benchmark and judge. Most of the gain comes from abstentions that resolve into correct verdicts. With the source paper alone ($E^{1+}$), accuracy at the paragraph resolution is 9.5 to 54.4 pp higher than with the three papers of $E^{3-}$ in the point estimates. Adding papers has no consistent effect, with or without the source paper. At the paragraph resolution, $E^{3-}-E^{1-}$ ranges from $-11.5$ to $+7.7$ pp and $E^{3+}-E^{1+}$ from $-15.4$ to $+4.8$ pp. Adding papers to the source paper can lower accuracy, as Section~\ref{sec:experiments} reports. Relevant papers do not replace the source paper: for Qwen3.5 27B on LABBench2, accuracy with five relevant papers and no source paper stays 41.1~pp below $E^{3+}$, and the gain from the source paper is 38.7~pp with one relevant paper and 37.1~pp with five. Whether the source paper raises accuracy depends on the judge. On LABBench2 the source paper raises the pass rate of every open-weight judge, but it raises accuracy only for the Qwen judges from 9B and for Mistral, and it lowers accuracy for R1 with every evidence pool.

Editing one source passage changes question-level accuracy by 7.13 to 10.77 pp in absolute value, averaged over configurations, and flips 1.0\% to 24.0\% of the verdicts, depending on configuration. Between 36\% and 68\% of the passage edits leave the GPT judge's correct-class probability unchanged, and 7-29\% move it by at least 10 pp. \textsc{Rewrite} gives the smallest effects for the API judges and changes the fewest verdicts for the open-weight judges.

\section{Where Does Source Dependence Occur?}
\label{app:rq2}

\begin{figure}[htb]
\centering
\includegraphics[width=\textwidth]{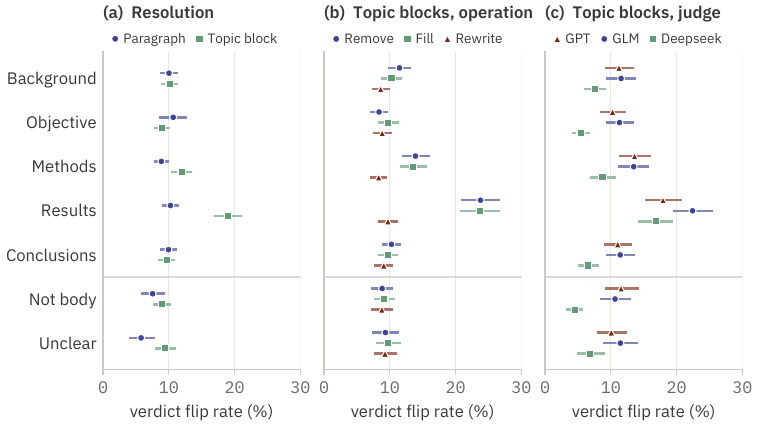}
\caption{Verdict flip rate of edited passages by role label, all three judges, with 95\% source-cluster bootstrap intervals. Rows are role labels. (a)~\redpunct{Paragraphs} and topic blocks pooled over judges, operations and benchmarks\redpunct{.} (b)~\redpunct{Topic} blocks by operation\redpunct{.} (c)~\redpunct{Topic} blocks by judge.}
\label{fig:role-flips-judges}
\end{figure}

\paragraph{Flip rates by role label.}
The flip rate uses the verdicts alone, so its breakdown by role includes all three judges. Figure~\ref{fig:role-flips-judges} and Table~\ref{tab:app-module-flips} break the flip rate down by the role label of the edited passage (its module, Appendix~\ref{app:setup}), which derives from the Stage~1 sentence roles. A paragraph takes the majority role of its sentences (a tie goes to the later role in the order background, objective, methods, results, conclusions), and a topic block takes the role from which it was built. These rates pool all edited passages over judges, benchmarks and operations. Edited topic blocks built from results sentences flip 19.1\% of verdicts, against 8.9-11.9\% for every other role label. The excess appears under \textsc{Remove} and \textsc{Fill} (23.8\% and 23.7\%) and disappears under \textsc{Rewrite} (9.7\%). Each judge shows its highest flip rate on these blocks (16.8-22.4\%). At the paragraph level the flip rates by role label span 5.8-10.7\%.

\begin{table}[htb]
\centering
\small
\setlength{\tabcolsep}{4pt}
\renewcommand{\arraystretch}{1.12}
\settowidth\ivw{[16.9, 21.2]}
\caption{Verdict flip rate by role label of the edited passage, pooled over the three judges, the three benchmarks and, in the two columns of flip rates, the three operations, with 95\% source-cluster bootstrap intervals in brackets. The last three columns split the rate for topic blocks by operation. These are the values behind Figure~\ref{fig:role-flips-judges}.}
\label{tab:app-module-flips}
\begin{tabular*}{\textwidth}{@{\extracolsep{\fill}}lrrrrrrr@{}}
\toprule
\multirow{2}{*}[-2pt]{Module} & \multicolumn{2}{c}{Paragraphs} & \multicolumn{5}{c}{Topic blocks} \\
\cmidrule(lr){2-3}\cmidrule(l){4-8}
 & Pairs & Flip rate (\%) & Pairs & Flip rate (\%) & Remove (\%) & Fill (\%) & Rewrite (\%) \\
\midrule
Background & 39,976 & 10.0 \iv{8.7, 11.4} & 6,407 & 10.1 \iv{8.8, 11.5} & 11.5 & 10.3 & 8.6 \\
Objective & 4,206 & 10.7 \iv{8.5, 12.7} & 6,312 & 9.0 \iv{7.8, 10.2} & 8.4 & 9.8 & 8.8 \\
Methods & 114,819 & 8.9 \iv{7.7, 10.1} & 6,390 & 11.9 \iv{10.4, 13.5} & 13.9 & 13.6 & 8.3 \\
Results & 71,711 & 10.2 \iv{8.9, 11.6} & 6,396 & 19.1 \iv{16.9, 21.2} & 23.8 & 23.7 & 9.7 \\
Conclusions & 41,335 & 10.0 \iv{8.6, 11.3} & 6,407 & 9.7 \iv{8.4, 10.9} & 10.3 & 9.7 & 9.1 \\
Not body & 7,598 & 7.5 \iv{5.8, 9.4} & 5,081 & 8.9 \iv{7.5, 10.4} & 8.8 & 9.2 & 8.8 \\
Unclear & 9,687 & 5.8 \iv{4.0, 7.9} & 4,980 & 9.5 \iv{7.9, 11.1} & 9.3 & 9.8 & 9.3 \\
\bottomrule
\end{tabular*}
\par\smallskip
\begin{minipage}{\textwidth}\footnotesize
\textit{Notes.} Pairs are edits of one passage for one question. Intervals are 95\% percentile intervals from the 30{,}000 source-cluster bootstrap draws of Tables~\ref{tab:p2-full-correct-wrong-all-A} and~\ref{tab:app-flip-rates}\redpunct{. Each} draw resamples the source clusters of each benchmark and recomputes the pooled proportion. Module labels derive from the Stage~1 sentence roles: paragraphs by majority vote over sentence-level rhetorical roles, topic blocks by the role used to build the block\redpunct{. On} BixBench the pairs come from the Opus5 answer set. Source: the Stage~2 Phase~3 pair records of the edited passages with their module labels.

\end{minipage}
\end{table}

\begin{newtext}
\paragraph{Results blocks at matched length.}
At the paragraph level, the five roles of the paper body flip 8.9-10.7\% of the verdicts of the three API judges (Table~\ref{tab:app-module-flips}), so the proportion of the flips of a role follows its proportion of the paragraphs. Topic blocks differ in length between roles. The median topic block has 2{,}045 tokens for methods, 1{,}626 for results, 998 for background and 194 for objective. Methods blocks are about as long as results blocks and flip fewer verdicts under \textsc{Remove} (13.9\% against 23.8\%, Table~\ref{tab:app-module-flips}). Table~\ref{tab:app-length-matched} compares results blocks with blocks of other roles of similar length, for the topic-block edits of the open-weight judges with the Deepseek and GLM pools (Table~\ref{tab:app-supp-design}). Each results block is matched to the blocks with another role label of the same question, judge, pool and operation whose logarithm of the token count differs from its own by at most 0.2 standard deviations of that logarithm over all blocks, and the length of a block is the number of tokens that \textsc{Remove} deletes. The difference is the flip indicator of a results block minus the mean flip rate of its matches, averaged over the results blocks with a match, and the intervals resample the source clusters of the matched blocks. Under \textsc{Remove}, 5{,}113 of the 8{,}397 results blocks have a match. Under \textsc{Fill}, 5{,}085 of 8{,}363 have a match, and matching lowers the standardized difference in log length between results blocks and the other blocks from 1.04 to 0.02. Under \textsc{Remove}, matched results blocks flip 11.3\% of the verdicts and their matches 7.3\%, a difference of 4.0~pp ([2.5, 5.5]), against 5.7~pp when the same results blocks are compared with all blocks of other role labels of their question, judge, pool and operation. Under \textsc{Fill} the difference is 4.0~pp ([2.5, 5.6]) against 5.5~pp without matching, and under \textsc{Rewrite} $-0.1$~pp ([$-0.6$, 0.5]) against 0.7~pp. Calipers of 0.1 and 0.4 standard deviations give 3.8 and 4.2~pp under \textsc{Remove} and 4.4 and 4.1~pp under \textsc{Fill}. Under \textsc{Remove}, the 3{,}284 results blocks without a match have a median length of 2{,}069 tokens, against 1{,}359 for the matched ones. LABBench2 contributes 195 of the 206 matched source clusters, with differences of 3.8~pp under \textsc{Remove} and 3.9~pp under \textsc{Fill}, and BiomniBench and BixBench contribute five and six. Pooled over the open-weight judges, results blocks therefore flip 4.0~pp more verdicts than blocks of other roles of similar length under \textsc{Remove} and 4.0~pp more under \textsc{Fill}.
\end{newtext}

\begin{table}[htb]
\begin{newtext}
\centering
\small
\renewcommand{\arraystretch}{1.12}
\caption{Flip rate of results blocks and of blocks of other roles at matched length. Topic-block edits of the 12 open-weight configurations with the Deepseek and GLM pools on the three benchmarks, 24 combinations of configuration and pool on each benchmark. Matched others are the blocks with another role label of the same question, judge, pool and operation whose log token length differs from that of the results block by at most 0.2 standard deviations of the log token length over all blocks, averaged per results block. Results (\%) and Matched others (\%) are for the matched results blocks. Difference is the mean over the results blocks with a match of the flip indicator of the block minus the flip rate of its matches, in pp. Without matching compares the same results blocks with all blocks of other role labels of their question, judge, pool and operation. Results blocks gives the matched and the total number, and Clusters the source clusters of the matched blocks. Intervals in brackets are 95\% percentile intervals from 30{,}000 draws that resample the matched source clusters, pooled over the benchmarks for All.
}
\label{tab:app-length-matched}
\begingroup
\footnotesize
\setlength{\tabcolsep}{2pt}
\settowidth{\ivw}{[$-0.6$, 13.8]}
\begin{tabular*}{\textwidth}{@{\extracolsep{\fill}}llrrrrrr@{}}
\toprule
Operation & Scope & \shortstack[r]{Results\\blocks} & Clusters & \shortstack[r]{Results\\(\%)} & \shortstack[r]{Matched\\others (\%)} & \shortstack[r]{Difference\\(pp)} & \shortstack[r]{Without\\matching (pp)} \\
\midrule
\textsc{Remove} & All & 5113/8397 & 206 & 11.3 & 7.3 & 4.0 \iv{2.5, 5.5} & 5.7 \iv{4.3, 7.2} \\
\textsc{Remove} & BiomniBench & 252/503 & 5 & 7.1 & 4.8 & 2.4 \iv{$-4.5$, 7.3} & 4.0 \iv{0.5, 7.5} \\
\textsc{Remove} & BixBench & 400/613 & 6 & 16.0 & 9.4 & 6.6 \iv{1.1, 13.9} & 8.5 \iv{2.7, 16.7} \\
\textsc{Remove} & LABBench2 & 4461/7281 & 195 & 11.1 & 7.3 & 3.8 \iv{2.3, 5.5} & 5.5 \iv{4.0, 7.1} \\
\midrule
\textsc{Fill} & All & 5085/8363 & 206 & 11.7 & 7.7 & 4.0 \iv{2.5, 5.6} & 5.5 \iv{4.1, 6.9} \\
\textsc{Fill} & BiomniBench & 252/503 & 5 & 7.5 & 4.4 & 3.2 \iv{$-0.6$, 5.3} & 4.2 \iv{2.2, 5.9} \\
\textsc{Fill} & BixBench & 400/613 & 6 & 14.5 & 9.0 & 5.5 \iv{$-0.6$, 13.8} & 6.8 \iv{2.1, 15.4} \\
\textsc{Fill} & LABBench2 & 4433/7247 & 195 & 11.7 & 7.8 & 3.9 \iv{2.3, 5.6} & 5.4 \iv{3.9, 6.9} \\
\midrule
\textsc{Rewrite} & All & 5087/8362 & 206 & 4.0 & 4.1 & $-0.1$ \iv{$-0.6$, 0.5} & 0.7 \iv{0.3, 1.1} \\
\textsc{Rewrite} & BiomniBench & 250/501 & 5 & 2.0 & 2.2 & $-0.2$ \iv{$-2.3$, 3.8} & 0.1 \iv{$-0.8$, 2.5} \\
\textsc{Rewrite} & BixBench & 397/608 & 6 & 4.5 & 4.5 & 0.0 \iv{$-1.0$, 1.3} & 1.1 \iv{0.2, 2.2} \\
\textsc{Rewrite} & LABBench2 & 4440/7253 & 195 & 4.1 & 4.2 & $-0.1$ \iv{$-0.6$, 0.5} & 0.7 \iv{0.2, 1.2} \\
\bottomrule
\end{tabular*}
\endgroup
\par\smallskip
\begin{minipage}{\textwidth}\footnotesize
\end{minipage}
\end{newtext}
\end{table}

\paragraph{Roles under the four decompositions.}
A topic block carries the role of the sentences from which it is built. A paragraph, a TextTiling block and a top-level section (Appendix~\ref{app:units}) take the majority role of their sentences. The sentence labels are those that Deepseek, the retrieval model of the pool, assigned in Stage~1. Table~\ref{tab:app-decompositions-roles} gives the flip rate by role label on LABBench2 for the four decompositions, with the open-weight judges and the edits of Table~\ref{tab:app-decompositions-flips}. Under \textsc{Remove}, results sections flip 12.5\% of the verdicts and methods sections 11.2\%, against 7.0\% for background and 5.7\% for conclusions sections. Topic blocks have the same order (11.1\%, 8.6\%, 6.7\% and 5.2\%). For paragraphs and TextTiling blocks the five roles lie between 3.0\% and 4.4\% under \textsc{Remove}. Results sections flip 5.0~pp more verdicts than the sections of the other six role labels under \textsc{Remove} ([3.0, 7.2]) and 5.7~pp more under \textsc{Fill} ([3.7, 7.8]). Against sections of other roles of similar length, matched as in Table~\ref{tab:app-length-matched} with the number of words as the length, the difference is 3.3~pp under \textsc{Remove} ([1.3, 5.6]), 3.6~pp under \textsc{Fill} ([1.5, 5.8]) and $-0.6$~pp under \textsc{Rewrite} ([$-2.0$, 0.8]). Under each of \textsc{Remove} and \textsc{Fill}, the matched difference is positive for five of the seven judges, and its interval lies above zero for two. For paragraphs and TextTiling blocks the matched differences are between $-0.2$ and 0.4~pp. On BiomniBench and BixBench, the unmatched differences between results sections and the sections of the other roles under \textsc{Remove} are 2.1~pp ([$-2.5$, 10.9]) and 9.1~pp ([0.8, 19.6]), and the matched results sections come from five and two source papers. Pooled over the three benchmarks, the matched difference for sections is 2.4~pp under \textsc{Remove} ([0.3, 4.9]) and 2.4~pp under \textsc{Fill} ([0.3, 4.8]). On LABBench2, results sections therefore flip 3.3~pp and 3.6~pp more verdicts than sections of other roles of similar length under \textsc{Remove} and \textsc{Fill}, and the matched differences for paragraphs and TextTiling blocks are 0.1-0.4~pp.

\begin{figure}[htb]
\centering
\includegraphics[width=\textwidth]{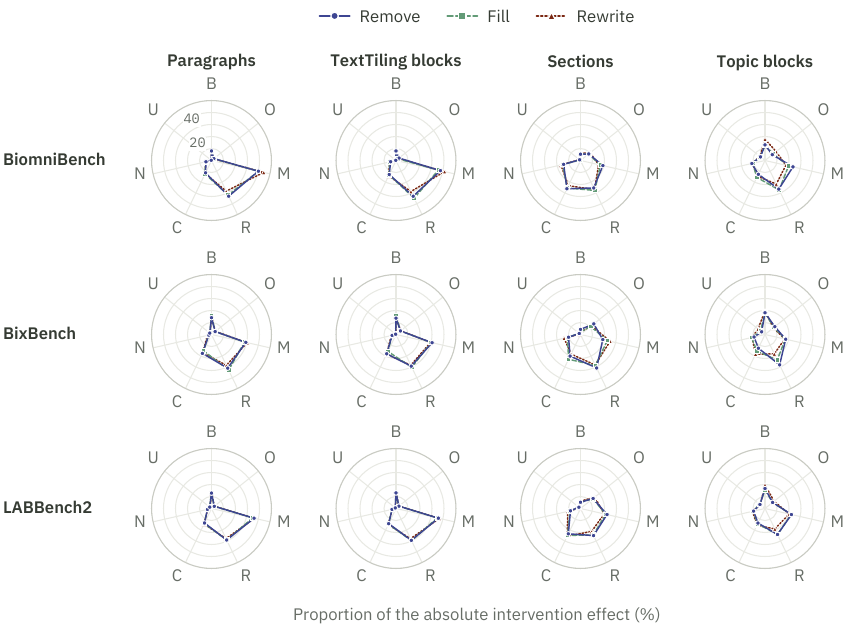}
\par
\caption{Proportion of the absolute intervention effect by role label under four decompositions. Rows are benchmarks and columns decompositions. A proportion is the summed absolute change in pass probability of the edits of the passages with one role label over that of all edits, pooled over the open-weight judges of Table~\ref{tab:app-decompositions-flips}. The role label of a passage is the one that the 4-bit Qwen3.8 27B checkpoint assigns to the whole passage. Spokes: B background, O objective, M methods, R results, C conclusions, N not-body, U unclear.}
\label{fig:app-decompositions-share}
\end{figure}

Figure~\ref{fig:app-decompositions-share} repeats the radar plots of Figure~\ref{fig:effect-share-radar} for the four decompositions and the open-weight judges. For this figure, the 4-bit Qwen3.8 27B checkpoint of the rewriter (Appendix~\ref{app:setup}) reads each passage and assigns it one role label. On LABBench2 under \textsc{Remove}, methods and results passages carry 65.5\% of the absolute change in pass probability for paragraphs, 65.7\% for TextTiling blocks, 47.7\% for sections and 47.6\% for topic blocks, and results passages alone carry 29.1\%, 29.5\%, 25.1\% and 25.4\%.

\begin{table}[htb]
\centering
\small
\renewcommand{\arraystretch}{1.12}
\caption{Flip rate by role label on LABBench2 under four decompositions, and results passages against passages of other roles. The seven open-weight judges in BF16 with the Deepseek pool, $E^{3+}$, for every decomposition (Table~\ref{tab:app-decompositions-flips}). The seven role columns give the flip rate (\%) of the passages with that role label, pooled over the judges. Results $-$ others is the flip rate of the results passages minus that of the passages of the other six role labels. Intervals in brackets are 95\% percentile intervals from 4{,}000 draws that resample the source papers.
}
\label{tab:app-decompositions-roles}
\begingroup
\small
\setlength{\tabcolsep}{2pt}
\renewcommand{\arraystretch}{1.0}
\renewcommand{\iv}[1]{\makebox[\ivw][l]{\footnotesize[#1]}}
\settowidth{\ivw}{\footnotesize[$-0.8$, 1.0]}
\begin{tabular*}{\textwidth}{@{\extracolsep{\fill}}lrrrrrrrr@{}}
\toprule
 & Back- & Objec- & & & Conclu- & Not- & & Results $-$ \\[-1.5pt]
Operation & ground & tive & Methods & Results & sions & body & Unclear & others (pp) \\
\midrule
\multicolumn{9}{@{}l}{\textit{Paragraphs}} \\
\quad \textsc{Remove} & 3.6 & 3.0 & 3.1 & 4.0 & 3.6 & 3.5 & 3.2 & 0.7 \iv{0.3, 1.1} \\
\quad \textsc{Fill} & 3.7 & 2.6 & 3.1 & 3.9 & 3.7 & 3.4 & 3.1 & 0.6 \iv{0.3, 1.0} \\
\quad \textsc{Rewrite} & 2.3 & 2.2 & 2.1 & 2.2 & 2.4 & 2.0 & 1.7 & 0.0 \iv{$-0.3$, 0.3} \\
\addlinespace[2pt]
\multicolumn{9}{@{}l}{\textit{TextTiling blocks}} \\
\quad \textsc{Remove} & 3.7 & 3.0 & 3.6 & 4.4 & 3.9 & 4.0 & 4.5 & 0.7 \iv{0.2, 1.2} \\
\quad \textsc{Fill} & 3.7 & 3.4 & 3.4 & 4.3 & 3.9 & 3.3 & 5.0 & 0.7 \iv{0.3, 1.1} \\
\quad \textsc{Rewrite} & 2.1 & 2.4 & 2.0 & 2.3 & 2.5 & 2.5 & 2.2 & 0.2 \iv{$-0.2$, 0.5} \\
\addlinespace[2pt]
\multicolumn{9}{@{}l}{\textit{Sections}} \\
\quad \textsc{Remove} & 7.0 & 1.8 & 11.2 & 12.5 & 5.7 & 4.6 & 5.5 & 5.0 \iv{3.0, 7.2} \\
\quad \textsc{Fill} & 7.3 & 1.8 & 10.8 & 13.5 & 6.0 & 4.7 & 7.5 & 5.7 \iv{3.7, 7.8} \\
\quad \textsc{Rewrite} & 3.2 & 1.8 & 3.2 & 3.3 & 3.6 & 2.9 & 2.4 & 0.1 \iv{$-0.8$, 1.0} \\
\addlinespace[2pt]
\multicolumn{9}{@{}l}{\textit{Topic blocks}} \\
\quad \textsc{Remove} & 6.7 & 3.9 & 8.6 & 11.1 & 5.2 & 4.4 & 3.8 & 5.6 \iv{4.2, 7.0} \\
\quad \textsc{Fill} & 7.5 & 4.7 & 9.1 & 12.2 & 6.4 & 5.2 & 4.6 & 5.8 \iv{4.3, 7.3} \\
\quad \textsc{Rewrite} & 4.7 & 3.4 & 4.4 & 4.0 & 3.5 & 2.4 & 2.5 & 0.5 \iv{$-0.2$, 1.1} \\
\bottomrule
\end{tabular*}
\endgroup
\par\smallskip
\begin{minipage}{\textwidth}\footnotesize
\end{minipage}
\end{table}

\begin{figure}[htb]
\centering
\includegraphics[width=\textwidth]{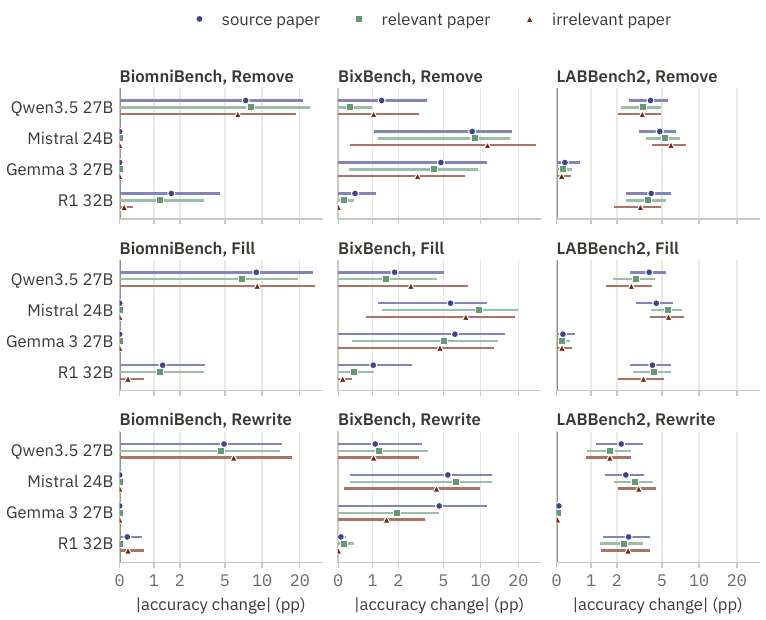}
\par
\caption{Mean absolute change in accuracy after editing one paragraph of the source paper, the relevant paper or the irrelevant paper of $E^{3+}$, for four open-weight judges with the GPT pool on the three benchmarks (BixBench with the Opus5 answers). Panel rows are operations, and rows within a panel are judges. The horizontal axis is linear up to 1.5~pp and compressed beyond it. Bars are 95\% source-cluster bootstrap intervals with the weights of Equation~\eqref{eq:app-cross-task}.}
\label{fig:supp-nonsource}
\end{figure}

\paragraph{Edits of relevant and irrelevant papers.}
The role analysis of Section~\ref{sec:results-unit} edits passages of the source paper only. The design of Appendix~\ref{app:method} applies the three operations to every paragraph of the relevant and the irrelevant paper of $E^{3+}$ as well, with four open-weight judges. Figure~\ref{fig:supp-nonsource} gives the mean absolute accuracy change after an edit of a paragraph of each of the three papers. Over the 30 combinations of judge, benchmark and operation in which source edits change any verdict, edits of relevant and of irrelevant paragraphs have 0.88 and 0.82 times the effect of edits of source paragraphs (median ratio of the mean absolute accuracy change). The difference between source and relevant paragraphs, weighted as in Equation~\eqref{eq:app-cross-task}, has an interval that excludes zero in 1 of the 36 combinations. Table~\ref{tab:app-nonsource-roles} gives the proportion of the accuracy changes after \textsc{Remove} that falls on methods and results paragraphs on LABBench2. For Qwen3.5 27B and Mistral it lies between 55\% and 63\% for all three papers. For R1 it falls from 62\% for source to 40\% for irrelevant paragraphs, of which fewer are methods and results paragraphs (45\% against 61\%). At the paragraph resolution, the concentration of the passage effects on methods and results therefore follows how often these roles occur in a paper, and for Qwen3.5 27B and Mistral the proportion on methods and results is 55-63\% for the source, the relevant and the irrelevant paper.

\begin{table}[htb]
\centering
\small
\setlength{\tabcolsep}{4pt}
\renewcommand{\arraystretch}{1.12}
\caption{Methods and results paragraphs on LABBench2 under \textsc{Remove}, by the paper of the edited paragraph: proportion of the accuracy changes / proportion of the edited paragraphs (\%), the number of accuracy changes (source / relevant / irrelevant), and the difference in mean absolute accuracy change between source and relevant paragraphs with a 95\% source-cluster bootstrap interval.}
\label{tab:app-nonsource-roles}
\settowidth\ivw{[$-$0.10, 1.16]}
\begin{tabular*}{\textwidth}{@{\extracolsep{\fill}}lrrrrr@{}}
\toprule
Judge & Source & Relevant & Irrelevant & Changes & Source $-$ relevant (pp) \\
\midrule
Qwen3.5 27B & \hr{58.6}{60.7} & \hr{56.6}{53.7} & \hr{55.4}{44.7} & 584/472/431 & +0.53 \iv{$-$0.10, 1.16} \\
Mistral 24B & \hr{62.5}{60.6} & \hr{56.6}{53.9} & \hr{55.7}{44.8} & 788/796/924 & $-$0.46 \iv{$-$1.56, 0.70} \\
R1 32B & \hr{62.2}{60.6} & \hr{51.4}{53.9} & \hr{40.3}{44.8} & 578/437/656 & +0.25 \iv{$-$0.70, 1.24} \\
Gemma 3 27B & \hr{51.4}{60.6} & \hr{14.2}{53.9} & \hr{30.4}{44.8} & 16/10/8 & +0.06 \iv{$-$0.16, 0.33} \\
\bottomrule
\end{tabular*}

\end{table}

\paragraph{Conclusion.}
Differences between roles appear in topic blocks. Blocks built from results sentences flip 19.1\% of verdicts, against 8.9-11.9\% for the other role labels, and the excess appears under \textsc{Remove} and \textsc{Fill} and disappears under \textsc{Rewrite}. At the paragraph level the flip rates by role label span 5.8-10.7\%.
\begin{newtext}
Pooled over the open-weight judges, results blocks flip 4.0~pp more verdicts than blocks of other roles of similar length under \textsc{Remove} and 4.0~pp more under \textsc{Fill}. On LABBench2, results sections flip 3.3~pp more verdicts than sections of other roles of similar length under \textsc{Remove} and 3.6~pp more under \textsc{Fill}, and the corresponding differences for paragraphs and TextTiling blocks are 0.1-0.4~pp.
\end{newtext}

\section{How Do Model and Representation Choices Affect the Audit?}
\label{app:rq3}

\begin{figure}[htb]
\centering
\includegraphics[width=\textwidth]{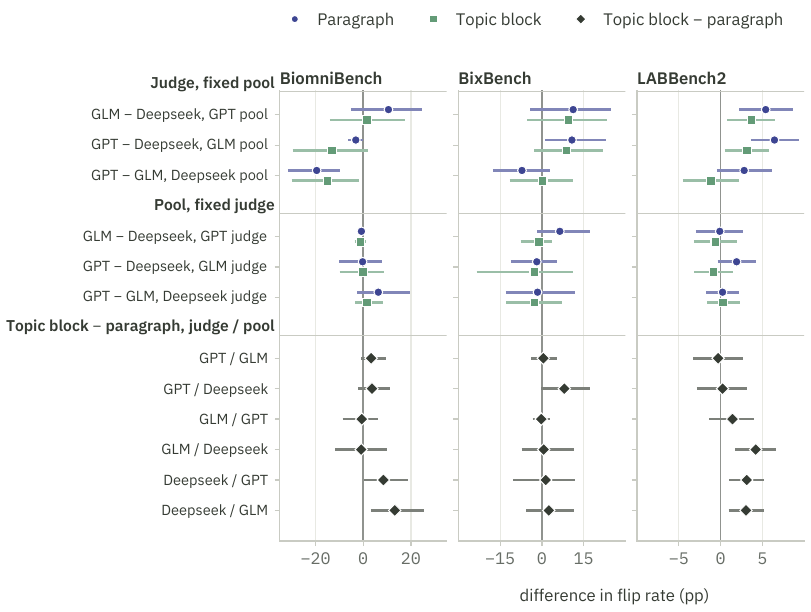}
\caption{Paired differences in flip rate under \textsc{Remove} for the three audit choices: judge contrasts at a fixed evidence pool, pool contrasts at a fixed judge, and topic blocks minus paragraphs at a fixed judge and pool. Columns are benchmarks, each with its own horizontal scale. Circles give paragraphs, squares topic blocks and diamonds the difference between the resolutions, with 95\% source-cluster bootstrap intervals.}
\label{fig:rq3-choices}
\end{figure}

\paragraph{Contrasts between judges, pools and resolutions.}
In the point estimates, the choice of judge moves the flip rate more than the choice of evidence pool (Figure~\ref{fig:rq3-choices}). Each of the three models serves both as a judge and as the builder of an evidence pool. A difference between two models is measured as a judge contrast at a fixed pool and as a pool contrast at a fixed judge, under both resolutions. Across the three benchmarks and the two resolutions, the judge contrasts range from $-19.53$ to $+11.24$ pp and the pool contrasts from $-2.71$ to $+6.44$ pp\redpunct{. On} LABBench2 the pool contrasts stay between $-0.85$ and $+1.92$ pp. Moving from paragraphs to topic blocks changes the size of the judge contrasts, and seven of the nine keep their sign. On LABBench2, GPT minus Deepseek with the GLM pool is $+6.46$ pp for paragraphs and $+3.13$ pp for topic blocks, and GLM minus Deepseek with the GPT pool is $+5.41$ and $+3.71$ pp. GPT minus GLM with the Deepseek pool changes sign, from $+2.83$ to $-1.13$ pp in the point estimates.

\begin{figure}[htb]
\centering
\begin{minipage}[c]{.37\textwidth}
\centering
\footnotesize
\setlength{\tabcolsep}{3.5pt}
\renewcommand{\arraystretch}{1.12}
\begin{tabular}{@{}lrrr@{}}
\toprule
Comparison & Above & On & Below \\
\midrule
\multicolumn{4}{@{}l}{\textit{BiomniBench} (21 questions)} \\
\quad (a) & 3 & 11 & 7 \\
\quad (b) & 3 & 12 & 6 \\
\quad (c) & 3 & 16 & 2 \\
\quad (d) & 6 & 12 & 3 \\
\addlinespace[3pt]
\multicolumn{4}{@{}l}{\textit{BixBench} (26 questions)} \\
\quad (a) & 14 & 11 & 1 \\
\quad (b) & 7 & 14 & 5 \\
\quad (c) & 6 & 9 & 11 \\
\quad (d) & 5 & 19 & 2 \\
\addlinespace[3pt]
\multicolumn{4}{@{}l}{\textit{LABBench2} (309 questions)} \\
\quad (a) & 121 & 138 & 50 \\
\quad (b) & 76 & 175 & 58 \\
\quad (c) & 88 & 132 & 89 \\
\quad (d) & 88 & 175 & 46 \\
\bottomrule
\end{tabular}
\end{minipage}\hfill
\begin{minipage}[c]{.6\textwidth}
\centering
\includegraphics[width=\textwidth]{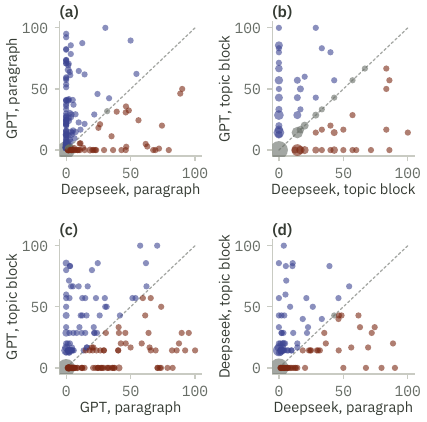}
\end{minipage}
\caption{Question-level flip rates under \textsc{Remove} at the fixed GLM pool. Comparisons (a) and (b) set GPT against Deepseek for paragraphs and topic blocks, and (c) and (d) set topic blocks against paragraphs for GPT and for Deepseek. Left: number of questions above, on and below the diagonal for each benchmark, where above means a higher rate for the judge or resolution on the vertical axis of the plots. Right: LABBench2, one point per distinct pair of rates, with marker area growing with the number of questions, purple above and brick below the diagonal.}
\label{fig:rq3-question-comparisons}
\label{fig:rq3-questions}
\label{fig:rq3-question-representations}
\end{figure}

\paragraph{The same questions under both resolutions.}
\redpunct{Question}-level flip rates show where the aggregate contrasts come from. Figure~\ref{fig:rq3-questions} fixes the GLM evidence pool and compares, question by question, the flip rate of GPT with that of Deepseek at each resolution and the flip rates at the two resolutions for each judge. Its table counts the questions above, on and below the diagonal for each benchmark, and its scatter plots show LABBench2, whose 309 questions spread over the whole range. Each judge's flip rate is measured against its own intact verdict, and the aggregate contrasts above weight source clusters equally. On LABBench2, GPT has the higher rate on 121 questions for paragraphs and 76 for topic blocks, Deepseek has the higher rate on 50 and 58, and the rates are equal on 138 and 175 questions. For topic blocks the positive contrast of GPT minus Deepseek is smaller, with fewer questions on which GPT has the higher rate and more questions with equal rates. On BixBench, the questions on which GPT has the higher rate fall from 14 to 7 between the resolutions, and those on which Deepseek has the higher rate rise from 1 to 5. On BiomniBench, GPT has the higher rate on 3 questions and Deepseek on 7 for paragraphs, and on 3 and 6 questions for topic blocks.

For GPT on LABBench2, topic blocks raise the rate on 88 questions and lower it on 89, with 132 unchanged. The upward and downward contributions are 7.12 and 7.40 pp and offset each other to $-0.29$ pp overall. For Deepseek, topic blocks raise the rate on 88 questions and lower it on 46, with 175 unchanged, so the rises outnumber the falls and the net change is $+3.05$ pp.

\paragraph{Opposite responses of two judges to a change of resolution.}
With the GLM pool, moving from paragraphs to topic blocks raises the flip rate of one of GPT and Deepseek and lowers that of the other on 45/309 LABBench2 questions and 4/26 BixBench questions. Because topic blocks regroup the sentences of the source paper, the intact input, and with it the intact verdict, can also differ between the resolutions. Among the questions on which each judge's intact verdict is the same at both resolutions, the opposite responses occur on 28/238 LABBench2 and 1/19 BixBench questions.

\begin{figure}[htb]
\centering
\includegraphics[width=\textwidth,height=.29\textheight,keepaspectratio]{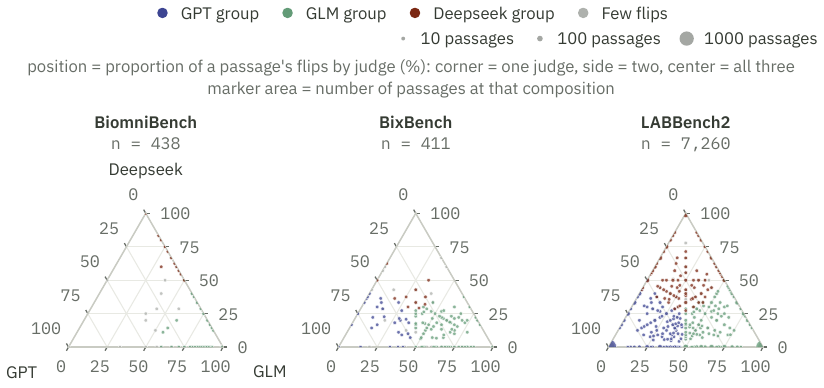}
\caption{Proportion of each passage's verdict flips that occurred under each judge, for the $n$ passages that flip at least once (a corner means one judge only and the center all three equally). Marker area is the number of passages at a position, and color is the k-means group of the passages' flip profiles (four groups).}
\label{fig:unit-judge-clusters}
\end{figure}

\paragraph{Passage-level agreement between judges.}
Figure~\ref{fig:unit-judge-clusters} compares the passages that flip each judge. Each passage, paragraph or topic block, is described by its flip profile, the flip rates of the three judges under each of the three operations, and the profiles are grouped with k-means into four groups. One group, in which each judge's mean flip rate is below 5\%, holds 63\% of the 14{,}892 paragraphs and topic blocks that were edited under every judge and operation. Each judge has a group of its own (14\% of these passages for GPT, 16\% for GLM and 8\% for Deepseek), and no group collects passages that flip several judges. When one judge flips on an edit, another judge flips on the same edit at 0.0 to 3.7 times its base rate, depending on benchmark, resolution and pair of judges. In the combinations where this ratio exceeds 1, the judges flip together more often than chance.

\begin{figure}[htb]
\centering
\includegraphics[width=\textwidth]{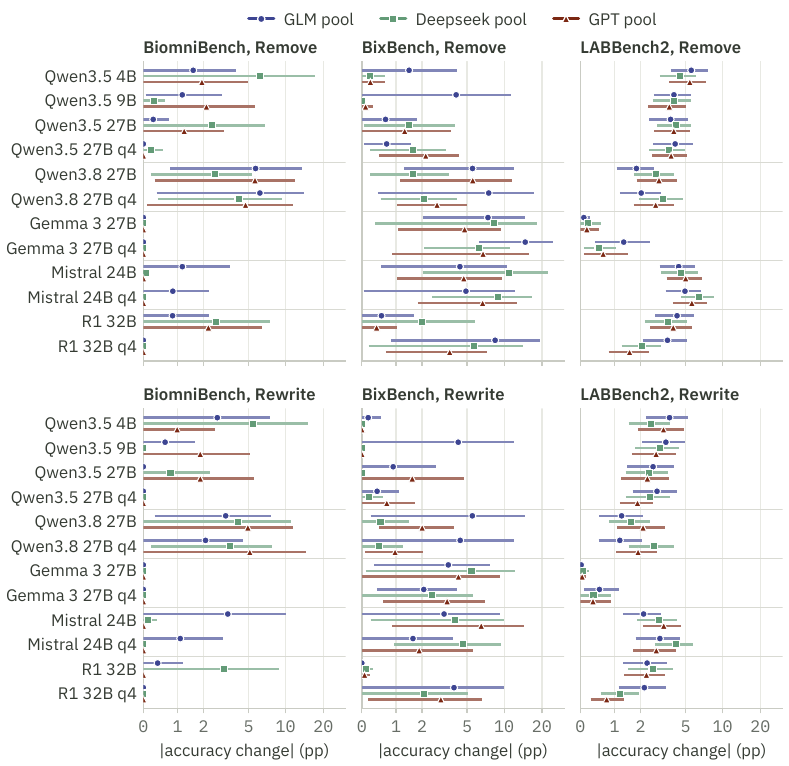}
\par
\caption{Mean absolute change in accuracy after one paragraph edit, \textsc{Remove} (top) and \textsc{Rewrite} (bottom), for the open-weight judges with the evidence pools built by GPT, GLM and Deepseek. Rows within a panel are judges. The horizontal axis is linear up to 1.5~pp and compressed beyond it. Bars are 95\% bootstrap intervals over questions, q4 marks 4-bit quantization, and BixBench uses the Opus5 answers.}
\label{fig:supp-open-edits}
\end{figure}

\paragraph{Judge family, size and precision.}
The open-weight judges extend the comparison to seven model families and sizes. As for the API judges, the judge matters more than the pool: Figures~\ref{fig:supp-open-contrasts} and~\ref{fig:supp-open-edits} show similar values for the three pools of one judge and large differences between judges. The size of a model does not order its effects. On BixBench, removing a paragraph changes the correctness of 0.24\%, 0.10\% and 1.30\% of the verdicts of Qwen3.5 4B, 9B and 27B with the Opus5 answers, and of 7.60\%, 0.00\% and 1.15\% with the Slim answers. Quantization to 4 bits changes the effects without a common direction, from 0.41\% to 3.57\% for R1 and from 4.70\% to 6.71\% for Mistral on BixBench. Gemma 3 27B changes no verdict after any edit on BiomniBench and few on LABBench2 (0.18\%), but 4.77\% on BixBench, so a judge that is insensitive on one benchmark need not be insensitive on another.

Paragraphs and TextTiling blocks flip 2.0-4.2\% of the verdicts under \textsc{Remove} and \textsc{Fill}, and sections and topic blocks 4.9-8.9\%. On LABBench2, removing a section flips 8.5\% of the verdicts and removing a topic block 6.3\%, against 3.5\% for a paragraph and 3.9\% for a TextTiling block. Under \textsc{Rewrite} the four decompositions give 1.5-3.6\%. On LABBench2 the flip rate exceeds the variation of repeated calls of the judge in all 28 combinations of judge and decomposition under \textsc{Remove} and under \textsc{Fill}, and in 26 of 28 under \textsc{Rewrite}, where a combination exceeds it when the 95\% interval of the difference lies above zero. On BiomniBench and BixBench it exceeds this variation of 28 combinations under \textsc{Remove}, in 8 and 16 under \textsc{Fill} and in 1 and 6 under \textsc{Rewrite}. Under \textsc{Remove} and \textsc{Fill}, a TextTiling block that holds one paragraph gives the same edited input as that paragraph, and the two runs return the same verdict for 98.9\% and 98.7\% of these inputs on average over judges and benchmarks (lowest combination 94.2\%). On LABBench2 the flip rates of TextTiling blocks and paragraphs therefore differ by at most 0.4~pp and those of sections and topic blocks by at most 2.2~pp, and \textsc{Rewrite} exceeds the variation of repeated calls in 26 of the 28 combinations.

\begin{figure}[htb]
\centering
\includegraphics[width=\textwidth]{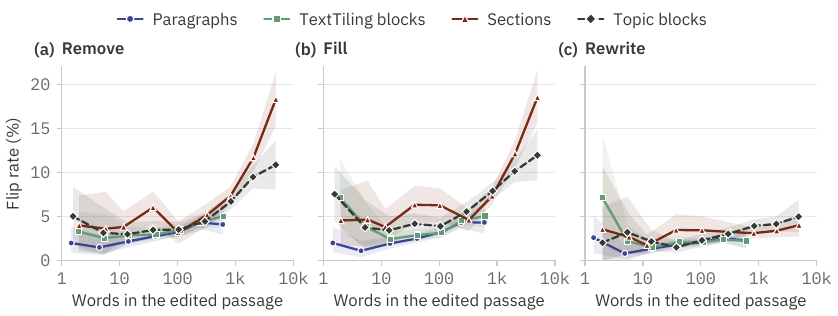}
\par
\caption{Flip rate by the number of words of the edited passage under four decompositions, pooled over the seven open-weight judges and the three benchmarks of Table~\ref{tab:app-decompositions-flips} (698{,}783 edits). Passages are grouped into nine bins of equal width on the logarithmic scale, and each point sits at the geometric mean length of its bin. Bands are 95\% bootstrap intervals over source papers (4{,}000 draws), and a bin is drawn when it holds two or more source papers.}
\label{fig:app-decompositions-length}
\end{figure}

\paragraph{Passage length and decomposition.}
Sections and topic blocks are longer than paragraphs and TextTiling blocks (Appendix~\ref{app:units}). Figure~\ref{fig:app-decompositions-length} gives the flip rate by the number of words of the edited passage. A logistic regression of the flip on the logarithm of that number, the operation and the decomposition uses the 698{,}783 edits of the three benchmarks, with \textsc{Remove} and paragraphs as the reference. Intervals are 95\% percentile intervals from 4{,}000 draws that resample the 291 source papers. Doubling the length multiplies the odds of a flip by 1.18 ([1.14, 1.23]). \textsc{Fill} has one times the odds of \textsc{Remove} ([0.96, 1.05]) and \textsc{Rewrite} 0.55 times ([0.51, 0.61]). At equal length, TextTiling blocks have 1.03 times the odds of paragraphs ([0.95, 1.10]), sections 1.51 times ([1.31, 1.72]) and topic blocks 1.33 times ([1.12, 1.56]). Longer passages therefore flip more verdicts, and at equal length the interval of the odds ratio against paragraphs includes one for TextTiling blocks and lies above one for sections and topic blocks.

\paragraph{Four decompositions of the source paper.}
Table~\ref{tab:app-decompositions-flips} compares paragraphs and topic blocks with the TextTiling blocks and top-level sections of Appendix~\ref{app:units}, for the seven open-weight judges in BF16 with the Deepseek pool. Each passage of the source paper is edited inside $E^{3+}$ with \textsc{Remove}, \textsc{Fill} and \textsc{Rewrite}, and each edited input is judged once. The TextTiling blocks and the sections are judged in separate runs from the paragraph and topic-block edits of the same judges, with \textsc{Rewrite} texts from the BF16 version of the Qwen rewriter under the prompt and the validation of Appendix~\ref{app:method}. A flip is a change of the verdict among pass, fail and abstain against the intact input. In the runs of the TextTiling blocks and the sections each judge also judges the intact $E^{3+}$ input of every question five times, and the variation of its repeated calls is the proportion of the ten pairs of these verdicts that differ, averaged over the questions. This variation is 0.0\% for every judge on BiomniBench and BixBench, and on LABBench2 it is 0.62\% on average and at most 1.04\%.

\begin{table}[htb]
\centering
\small
\renewcommand{\arraystretch}{1.12}
\caption{Flip rate of one edit under four decompositions of the source paper, and the variation of repeated calls of the judges. Seven open-weight judges in BF16, Deepseek pool, $E^{3+}$, one call of every edited input. Repeat is the variation of repeated calls, the proportion of pairs of five calls of an intact input with different verdicts, averaged over questions and judges. Flip is the proportion of edited inputs whose verdict differs from that of the intact input, averaged over the seven judges. Above gives the number of the seven judges whose flip rate exceeds the variation of their repeated calls, with a 95\% percentile interval of the difference above zero (4{,}000 draws that resample the 10, 9 and 272 source papers). The table uses the edits of the questions with at least two verdicts of the judge on the intact input (99.77\% of the edits).
}
\label{tab:app-decompositions-flips}
\begingroup
\footnotesize
\setlength{\tabcolsep}{2pt}
\begin{tabular*}{\textwidth}{@{\extracolsep{\fill}}llrrrrrrrrr@{}}
\toprule
 & & & \multicolumn{2}{c}{Paragraphs} & \multicolumn{2}{c}{TextTiling blocks} & \multicolumn{2}{c}{Sections} & \multicolumn{2}{c}{Topic blocks} \\
\cmidrule(lr){4-5}\cmidrule(lr){6-7}\cmidrule(lr){8-9}\cmidrule(lr){10-11}
Benchmark & Operation & \shortstack[r]{Repeat\\(\%)} & Flip (\%) & Above & Flip (\%) & Above & Flip (\%) & Above & Flip (\%) & Above \\
\midrule
BiomniBench & \textsc{Remove} & 0.0 & 2.0 & 3/7 & 2.7 & 3/7 & 6.3 & 3/7 & 4.9 & 3/7 \\
BiomniBench & \textsc{Fill} & 0.0 & 2.4 & 1/7 & 2.3 & 1/7 & 5.8 & 3/7 & 5.3 & 3/7 \\
BiomniBench & \textsc{Rewrite} & 0.0 & 2.7 & 0/7 & 2.5 & 0/7 & 3.6 & 0/7 & 1.7 & 1/7 \\
\midrule
BixBench & \textsc{Remove} & 0.0 & 4.1 & 4/7 & 3.4 & 4/7 & 8.6 & 3/7 & 6.0 & 4/7 \\
BixBench & \textsc{Fill} & 0.0 & 3.2 & 4/7 & 4.2 & 4/7 & 8.5 & 4/7 & 7.4 & 4/7 \\
BixBench & \textsc{Rewrite} & 0.0 & 1.5 & 2/7 & 2.3 & 2/7 & 3.3 & 1/7 & 2.2 & 1/7 \\
\midrule
LABBench2 & \textsc{Remove} & 0.62 & 3.5 & 7/7 & 3.9 & 7/7 & 8.5 & 7/7 & 6.3 & 7/7 \\
LABBench2 & \textsc{Fill} & 0.62 & 3.4 & 7/7 & 3.7 & 7/7 & 8.9 & 7/7 & 7.1 & 7/7 \\
LABBench2 & \textsc{Rewrite} & 0.62 & 2.2 & 6/7 & 2.2 & 6/7 & 3.2 & 7/7 & 3.6 & 7/7 \\
\bottomrule
\end{tabular*}
\endgroup
\par\smallskip
\begin{minipage}{\textwidth}\footnotesize
\end{minipage}
\end{table}

\paragraph{Conclusion.}
In the point estimates, the judge moves the flip rate more than the evidence pool does. Across the three benchmarks and both resolutions, the judge contrasts span $-19.53$ to $+11.24$ pp and the pool contrasts $-2.71$ to $+6.44$ pp. The open-weight judges show the same ordering. With the same evidence and edits, seven model families, three sizes and two precisions give source effects of opposite sign on LABBench2 and passage effects that differ by more than an order of magnitude, while the three pools of one judge give similar values. The resolution changes the size of the judge contrasts, and seven of the nine keep their sign. On LABBench2 with the GLM pool, the question-level rises and falls between the resolutions offset each other for GPT ($-0.29$ pp overall), and for Deepseek the rises outnumber the falls ($+3.05$ pp). Each judge has its own group of passages that flip it (8-16\% of the passages edited under every judge and operation), so an audit of one judge finds passages that an audit of another judge misses. For the open-weight judges, the flip rates under \textsc{Remove} and \textsc{Fill} are 2.0-4.2\% for paragraphs and TextTiling blocks and 4.9-8.9\% for sections and topic blocks across the three benchmarks. Longer passages flip more verdicts, and at equal length sections and topic blocks have 1.51 and 1.33 times the odds of a flip of paragraphs.

\section{How Does Source Dependence Relate to Grading Agreement?}
\label{app:rq5}

This section relates the passage-level effects of \textsc{Remove} to the agreement of the verdicts with the correctness labels of Appendix~\ref{app:setup}. Agreement is the verdict accuracy of Section~\ref{sec:experiments}, with an abstention counted as disagreement.

\begin{figure}[htb]
\centering
\includegraphics[width=\textwidth]{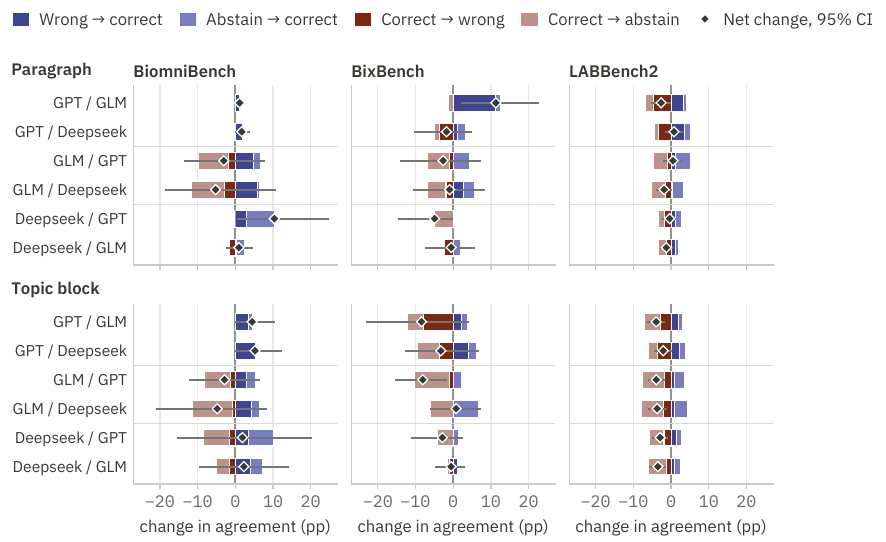}
\caption{Change in grading agreement after \textsc{Remove}, split into gains to the right of zero (a wrong verdict or an abstention becomes correct) and losses to the left (a correct verdict becomes wrong or turns into an abstention). Diamonds are net changes with 95\% source-cluster bootstrap intervals. Rows within a panel are configurations of judge and evidence pool, panel rows are resolutions and columns benchmarks.}
\label{fig:rq5-gain-loss}
\end{figure}

\paragraph{Gains and losses of agreement.}
The change in agreement after an edit decomposes as
\begin{equation}
 \Delta A = P(\mathrm{noncorrect}\rightarrow\mathrm{correct})
           -P(\mathrm{correct}\rightarrow\mathrm{noncorrect}).
 \label{eq:rq5-decomposition}
\end{equation}
The change $\Delta A$ is the edited value minus the intact value, so a positive $\Delta A$ means that the edit raised agreement\redpunct{. The} effect $D$ of Figure~\ref{fig:intervention-rank} is the intact value minus the edited value. Following Equation~\eqref{eq:rq5-decomposition}, Figure~\ref{fig:rq5-gain-loss} splits $\Delta A$ under \textsc{Remove} into gains, in which a wrong verdict or an abstention becomes correct, and losses, in which a correct verdict becomes wrong or turns into an abstention. Removal lowers agreement in 24 of the 36 combinations of benchmark, judge, evidence pool and resolution: in 10 of the 12 on BixBench, 10 of the 12 on LABBench2 and 4 of the 12 on BiomniBench, where it raises agreement for the GPT and Deepseek judges. The change from a correct verdict to an abstention is the largest loss in 22 of the 36 combinations, and in 24 of them more than half of the edits that change agreement move a verdict into or out of an abstention.

\begin{figure}[htb]
\centering
\includegraphics[width=\textwidth]{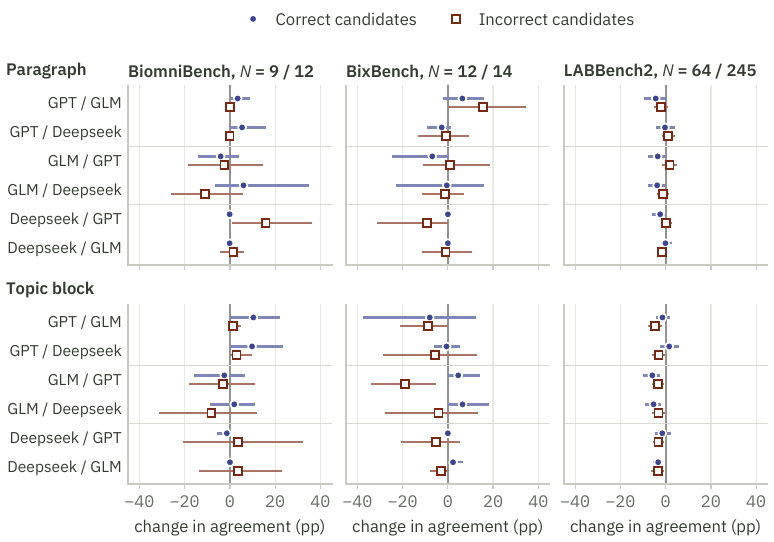}
\caption{Change in grading agreement after \textsc{Remove} for correct candidates (filled circles) and incorrect candidates (hollow squares), with 95\% source-cluster bootstrap intervals. Rows within a panel are configurations of judge and evidence pool, panel rows are resolutions and columns benchmarks. Positive values mean improved agreement, and $N$ gives the numbers of correct and incorrect candidates.}
\label{fig:rq5-candidate-groups}
\end{figure}

\paragraph{Correct and incorrect candidates.}
Figure~\ref{fig:rq5-candidate-groups} splits the change in agreement after \textsc{Remove} by the correctness label of the candidate answer. Each group keeps the question weights of the full question set, rescaled to sum to one within the group, so the two group effects, weighted by the groups' proportions of the weights, add up to the overall effect. The intervals resample whole source clusters for both groups together. Removal lowers agreement for the incorrect candidates in 24 of the 36 combinations and for the correct candidates in 21, and the interval of the difference between the two groups includes zero in 31 of the 36.

\paragraph{Paragraphs and topic blocks at a fixed intact verdict.}
Table~\ref{tab:rq5-matched} compares the two resolutions on the LABBench2 questions whose intact verdict is the same for paragraphs and for topic blocks, so the comparison holds the intact verdict fixed. Editing a topic block instead of a paragraph raises the flip rate in all six configurations of judge and pool, by 0.69 to 4.31 pp, and lowers the change in agreement in five of them, by up to 4.32 pp. For the GLM and Deepseek judges both differences have intervals that exclude zero, and for the GPT judge the intervals of the difference in agreement include zero. A topic block holds all sentences of one rhetorical role and is more than five times as long as a paragraph on LABBench2 (medians of 695 and 126 word runs, Table~\ref{tab:app-data}), and at a fixed intact verdict its removal lowers agreement more for the GLM and Deepseek judges.

\begin{table}[htb]
\centering
\small
\setlength{\tabcolsep}{4pt}
\renewcommand{\arraystretch}{1.16}
\settowidth\ivw{[$-$5.58, $-$3.07]}
\caption{Paired differences of topic blocks minus paragraphs on LABBench2. Values are pp with pointwise 95\% source-cluster bootstrap intervals. The last column is the change in agreement for topic blocks minus that for paragraphs.}
\label{tab:app-paired-layer-effects}
\label{tab:rq5-matched}
\begin{tabular*}{\textwidth}{@{\extracolsep{\fill}}llrrr@{}}
\toprule
Judge & Evidence pool & Questions & Flip rate (pp) & Change in agreement (pp) \\
\midrule
GPT & GLM & 252 & 1.77 \iv{0.04, 3.54} & \newcell{$-$1.30} \iv{$-$2.85, 0.21} \\
GPT & Deepseek & 247 & \newcell{0.69} \iv{$-$1.53, 2.97} & \newcell{0.10} \iv{$-$2.02, 2.28} \\
GLM & GPT & 274 & \newcell{4.30} \iv{2.96, 5.62} & \newcell{$-$4.32} \iv{$-$5.55, $-$3.11} \\
GLM & Deepseek & 275 & 4.15 \iv{2.87, 5.45} & \newcell{$-$3.43} \iv{$-$4.69, $-$2.14} \\
Deepseek & GPT & 277 & \newcell{3.19} \iv{1.65, 4.73} & \newcell{$-$2.83} \iv{$-$4.30, $-$1.35} \\
Deepseek & GLM & 285 & \newcell{4.31} \iv{2.56, 6.19} & \newcell{$-$3.79} \iv{$-$5.62, $-$2.01} \\
\bottomrule
\end{tabular*}
\par\smallskip
\begin{minipage}{\textwidth}\footnotesize
\textit{Notes.} Questions is the number of questions whose intact verdict is the same at both resolutions. Each configuration uses only these questions, renormalizes the equal source-cluster weights to them, and edits the passages of each resolution. Model names: GPT = gpt-5.6-luna, GLM = glm-5.3-flash, Deepseek = DeepSeek-V4.1-Flash.
\end{minipage}
\end{table}

\begin{figure}[htb]
\centering
\includegraphics[width=\textwidth]{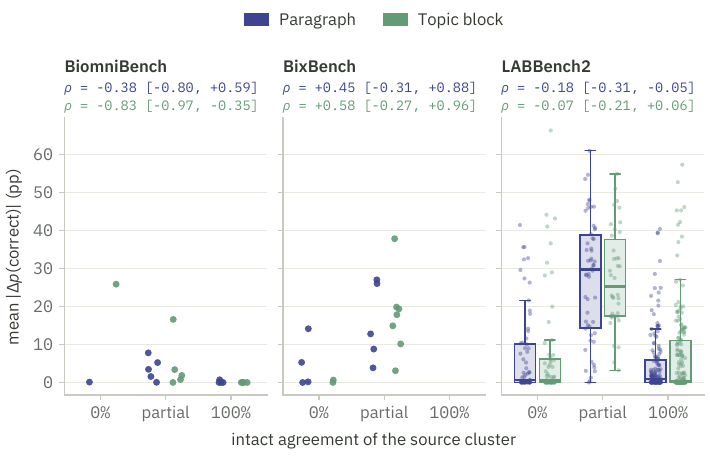}
\caption{Source dependence of a source cluster (GPT judge, \textsc{Remove}): mean absolute change in correct-class probability, grouped by the intact agreement of the cluster into never correct (0\%), partly correct and always correct (100\%). Boxes give the quartiles of groups with at least eight clusters and points give single clusters. Each panel gives the Spearman correlation of the ungrouped values with its 95\% paired bootstrap interval, for paragraphs and topic blocks.}
\label{fig:rq5-agreement}
\end{figure}

\paragraph{Size of the dependence and intact agreement.}
Figure~\ref{fig:rq5-agreement} relates the size of the dependence of each source cluster to its intact agreement. Grouping the clusters by their intact agreement shows where the dependence lies. On LABBench2, clusters with partial agreement, whose questions or pools differ in correctness, have a median absolute change of 29.7~pp at the paragraph resolution, against 0.7~pp for clusters that are never correct and 0.9~pp for clusters that are always correct (25.3, 0.6 and 0.4~pp for topic blocks). The dependence is thus largest in the clusters with partial agreement, with a median of 29.7~pp for paragraphs and 25.3~pp for topic blocks. For the GPT judge under \textsc{Remove}, the size of the dependence is the absolute change in the correct-class probability, averaged over the passages that have a valid edit under all three operations, then over the pools of a question and then over the questions of the cluster\redpunct{. Intact} agreement uses the same questions. The Spearman correlations across clusters are $-0.38$, $+0.45$ and $-0.18$ for paragraphs on BiomniBench, BixBench and LABBench2, and $-0.83$, $+0.58$ and $-0.07$ for topic blocks, with paired bootstrap intervals from 2{,}000 draws. Two of the six intervals exclude zero, for topic blocks on BiomniBench ([$-0.97,-0.35$]) and for paragraphs on LABBench2 ([$-0.31,-0.05$]).

\subsection{Dependence of Grading Consequences on the Candidate Answers}
\label{app:rq5-candidate-answers}

The grading consequences of source dependence depend on the answers being graded. This subsection varies the candidate answers in three ways. A second answer set for the BixBench questions is graded by the three API judges, the published reference answers of BixBench and LABBench2 are graded by the open-weight judge Qwen3.5 27B, and the 54 LABBench2 questions whose answers were written with the source paper available are compared with the other 255 for the twelve open-weight configurations. The second answer set covers the same 26 BixBench questions and nine source clusters. The Slim answer set holds zero-shot GPT-4o answers to the open-ended questions, and the Opus5 answer set holds the answers of the Claude Opus 5 agent that the other appendices grade (Appendix~\ref{app:setup}). The Slim answer set contains 1 correct answer and the Opus5 answer set 12. On 14 questions the answers are incorrect in both sets, on 11 the answer changes from incorrect to correct, and one question has a correct answer in both sets. Questions are paired within each configuration of judge and pool and each resolution. The removal effect of a question averages all its removal edits at that resolution. Questions are then averaged within source clusters, and clusters are weighted equally, so these flip rates differ from those of Table~\ref{tab:app-flip-rates}, which weight questions equally. The 95\% pointwise intervals use 10{,}000 paired source-cluster bootstrap draws.

\paragraph{Flip rate and change in agreement.}
Table~\ref{tab:app-answer-sets} gives the flip rate and the change in agreement of each answer set and the paired differences between the answer sets, Opus5 minus Slim, for both resolutions. All 12 differences in the flip rate have intervals that include zero. The differences in the change in agreement range from $-13.3$ to $+18.8$ pp, and one of the 12 has an interval that excludes zero: for the GPT judge with the GLM pool on paragraphs, removal changes agreement by $-7.49$ pp for Slim and by $+11.33$ pp for Opus5, a difference of $+18.83$ pp (95\% CI [7.86, 30.44]). For topic blocks the same configuration reverses: removal changes agreement by $+4.94$ pp for Slim and by $-8.40$ pp for Opus5, a difference of $-13.34$ pp (95\% CI [$-27.17$, 0.26]).

\begin{table}[htb]
\centering
\footnotesize
\setlength{\tabcolsep}{2pt}
\renewcommand{\arraystretch}{1.08}
\caption{Flip rate and change in agreement after \textsc{Remove} on BixBench under the two answer sets, Slim (GPT-4o answers) and Opus5 (Claude Opus~5 answers), for the six configurations of judge and evidence pool, with the paired difference Opus5 minus Slim and its 95\% paired source-cluster bootstrap interval. Bold marks intervals that exclude zero. Each answer set uses one call of every input, as the paired differences do. Questions are paired within each configuration and resolution, and the 26 questions form nine source clusters.
}
\label{tab:app-answer-sets}
\settowidth\ivw{[$-$13.5, 14.3]}
\begin{tabular*}{\textwidth}{@{\extracolsep{\fill}}llrrrrrr@{}}
\toprule
\multirow{2}{*}{Judge} & \multirow{2}{*}{Pool} & \multicolumn{3}{c}{Flip rate (\%)} & \multicolumn{3}{c@{}}{Change in agreement (pp)} \\
\cmidrule(lr){3-5}\cmidrule(l){6-8}
 & & Slim & Opus5 & Opus5 $-$ Slim & Slim & Opus5 & Opus5 $-$ Slim \\
\midrule
\multicolumn{8}{@{}l}{\textit{Paragraphs}} \\
GPT & GLM & 17.7 & 18.1 & +0.3 \iv{$-$13.5, 14.3} & $-$7.5 & 11.3 & \textbf{+18.8} \iv{7.9, 30.4} \\
GPT & Deepseek & 15.2 & 11.6 & $-$3.6 \iv{$-$19.4, 11.2} & 4.5 & $-$1.8 & $-$6.3 \iv{$-$17.7, 3.6} \\
GLM & GPT & 27.2 & 16.9 & $-$10.3 \iv{$-$26.6, 3.2} & $-$0.8 & $-$2.7 & $-$1.9 \iv{$-$11.0, 6.5} \\
GLM & Deepseek & 24.5 & 18.8 & $-$5.8 \iv{$-$14.0, 2.8} & 8.2 & $-$0.9 & $-$9.2 \iv{$-$26.6, 9.7} \\
Deepseek & GPT & 6.8 & 5.7 & $-$1.1 \iv{$-$16.9, 13.7} & 0.2 & $-$4.9 & $-$5.1 \iv{$-$14.7, 0.0} \\
Deepseek & GLM & 5.4 & 7.3 & +1.9 \iv{$-$5.5, 9.7} & 0.7 & $-$0.5 & $-$1.2 \iv{$-$7.9, 4.9} \\
\multicolumn{8}{@{}l}{\textit{Topic blocks}} \\
GPT & GLM & 18.1 & 18.6 & +0.5 \iv{$-$15.2, 16.1} & 4.9 & $-$8.4 & $-$13.3 \iv{$-$27.2, 0.3} \\
GPT & Deepseek & 17.5 & 19.7 & +2.1 \iv{$-$11.5, 15.2} & $-$1.4 & $-$3.3 & $-$1.9 \iv{$-$16.4, 13.8} \\
GLM & GPT & 23.7 & 16.7 & $-$7.0 \iv{$-$18.4, 3.7} & $-$4.0 & $-$8.1 & $-$4.1 \iv{$-$18.1, 8.8} \\
GLM & Deepseek & 20.1 & 19.4 & $-$0.7 \iv{$-$7.9, 7.1} & $-$3.4 & 0.8 & +4.1 \iv{$-$7.9, 13.4} \\
Deepseek & GPT & 4.5 & 7.1 & +2.6 \iv{$-$3.7, 8.5} & 0.0 & $-$2.8 & $-$2.8 \iv{$-$11.1, 2.6} \\
Deepseek & GLM & 7.6 & 9.7 & +2.1 \iv{$-$8.0, 12.6} & 1.1 & $-$0.5 & $-$1.6 \iv{$-$5.6, 2.1} \\
\bottomrule
\end{tabular*}

\par\smallskip
\begin{minipage}{\textwidth}\footnotesize
\end{minipage}
\end{table}

\paragraph{Correctness transitions between the answer sets.}
Table~\ref{tab:app-answer-strata} splits the 25 questions whose answer changes into the 14 whose answer is incorrect in both sets and the 11 whose answer changes from incorrect to correct. The six configurations of judge and pool are averaged within each question, and the cluster and question weights are renormalized within each group. Two of the 12 paired differences have intervals that exclude zero, both for topic blocks. On the 14 questions with incorrect answers in both sets, the change in agreement after removal is 8.79 pp lower under Opus5 (95\% CI [$-16.79,-2.09$]). On the 11 questions whose answer becomes correct, intact agreement is 12.12 pp lower under Opus5 (95\% CI [$-26.19,-4.17$]).

\begin{table}[htb]
\centering
\small
\setlength{\tabcolsep}{3pt}
\renewcommand{\arraystretch}{1.1}
\caption{Paired differences between the answer sets, Opus5 minus Slim, for the 25 BixBench questions whose answer changed between the sets, grouped by correctness transition: incorrect in both sets, and incorrect under Slim but correct under Opus5. The columns give intact agreement, the flip rate under \textsc{Remove} and the change in agreement after removal, with 95\% paired source-cluster bootstrap intervals. Bold marks intervals that exclude zero.}
\label{tab:app-answer-strata}
\settowidth\ivw{[$-$16.8, $-$2.1]}
\begin{tabular*}{\textwidth}{@{\extracolsep{\fill}}lrrr@{}}
\toprule
Answers (questions) & Intact agreement (pp) & Flip rate (pp) & Change in agreement (pp) \\
\midrule
\multicolumn{4}{@{}l}{\textit{Paragraphs}} \\
Incorrect in both (14) & $-$3.4 \iv{$-$13.2, 5.7} & +2.3 \iv{$-$4.0, 7.8} & $-$1.1 \iv{$-$4.0, 2.3} \\
Incorrect $\rightarrow$ correct (11) & $-$6.1 \iv{$-$15.0, 0.0} & $-$11.0 \iv{$-$22.2, 1.9} & $-$3.2 \iv{$-$9.0, 2.0} \\
\multicolumn{4}{@{}l}{\textit{Topic blocks}} \\
Incorrect in both (14) & $-$0.6 \iv{$-$7.8, 6.9} & +3.7 \iv{$-$4.8, 10.4} & \textbf{$-$8.8} \iv{$-$16.8, $-$2.1} \\
Incorrect $\rightarrow$ correct (11) & \textbf{$-$12.1} \iv{$-$26.2, $-$4.2} & $-$5.7 \iv{$-$16.4, 5.4} & +2.3 \iv{$-$2.8, 9.5} \\
\bottomrule
\end{tabular*}

\end{table}

\paragraph{Answers written with the source paper.}
On LABBench2, 54 questions belong to the \emph{sourcequality} tag, whose candidate answers were generated with the source paper available. Table~\ref{tab:app-answer-subsets} recomputes $E^{1+}-E^{1-}$ for the twelve open-weight configurations on these questions and on the other 255. On the sourcequality questions the source paper raises accuracy for 10 of the 12 configurations, by up to 79.6~pp. On the other questions it raises accuracy for six configurations and lowers it for four, by up to 31.0~pp for R1 32B. Leaving out the 14 answers that were cut at 2{,}000 characters or the one refusal changes any contrast by at most 0.9~pp. The size and the sign of the paper-level effect therefore differ between the sourcequality questions and the other questions, as they differ between the Slim and Opus5 answer sets above.

\begin{table}[htb]
\centering
\small
\setlength{\tabcolsep}{4pt}
\renewcommand{\arraystretch}{1.1}
\caption{Matched comparison $E^{1+}-E^{1-}$ in accuracy (pp) on LABBench2 for the open-weight judges, on all questions, on the 54 sourcequality questions and on the other 255 (GPT pool, paragraphs), with 95\% bootstrap intervals over questions. Bold marks intervals that exclude zero.}
\label{tab:app-answer-subsets}
\settowidth\ivw{[$-$24.6, $-$10.4]}
\begin{tabular*}{\textwidth}{@{\extracolsep{\fill}}lrrr@{}}
\toprule
Judge & All 309 & Sourcequality (54) & Other questions (255) \\
\midrule
Qwen3.5 4B & $-$5.9 \iv{$-$12.1, 0.3} & \textbf{+37.7} \iv{20.8, 52.8} & \textbf{$-$15.0} \iv{$-$21.3, $-$8.7} \\
Qwen3.5 9B & \textbf{+11.1} \iv{3.6, 18.6} & \textbf{+55.6} \iv{40.7, 70.4} & +1.6 \iv{$-$6.3, 9.5} \\
Qwen3.5 27B & \textbf{+35.1} \iv{27.6, 42.5} & \textbf{+79.6} \iv{64.8, 92.6} & \textbf{+25.6} \iv{17.7, 33.5} \\
Qwen3.5 27B q4 & \textbf{+26.8} \iv{19.6, 33.7} & \textbf{+75.9} \iv{59.3, 90.7} & \textbf{+16.3} \iv{8.7, 23.8} \\
Qwen3.8 27B & \textbf{+39.9} \iv{32.5, 47.2} & \textbf{+69.8} \iv{52.8, 84.9} & \textbf{+33.0} \iv{24.9, 40.8} \\
Qwen3.8 27B q4 & \textbf{+30.7} \iv{23.2, 38.2} & \textbf{+68.5} \iv{51.9, 83.3} & \textbf{+22.2} \iv{14.2, 30.1} \\
Gemma 3 27B & +0.6 \iv{$-$1.0, 2.6} & +5.6 \iv{0.0, 13.0} & $-$0.4 \iv{$-$2.0, 1.2} \\
Gemma 3 27B q4 & $-$1.6 \iv{$-$3.9, 0.6} & +3.7 \iv{0.0, 9.3} & \textbf{$-$2.7} \iv{$-$5.5, $-$0.4} \\
Mistral 24B & \textbf{+12.3} \iv{7.4, 17.2} & \textbf{+31.5} \iv{18.5, 44.4} & \textbf{+8.2} \iv{3.5, 13.3} \\
Mistral 24B q4 & \textbf{+10.0} \iv{5.5, 14.6} & \textbf{+25.9} \iv{13.0, 38.9} & \textbf{+6.7} \iv{2.0, 11.4} \\
R1 32B & \textbf{$-$17.5} \iv{$-$24.6, $-$10.4} & \textbf{+46.3} \iv{31.5, 61.1} & \textbf{$-$31.0} \iv{$-$38.0, $-$23.9} \\
R1 32B q4 & \textbf{$-$11.0} \iv{$-$17.2, $-$4.9} & \textbf{+18.5} \iv{7.4, 29.6} & \textbf{$-$17.3} \iv{$-$23.9, $-$10.6} \\
\bottomrule
\end{tabular*}

\end{table}

\begin{figure}[htb]
\centering
\includegraphics[width=\textwidth]{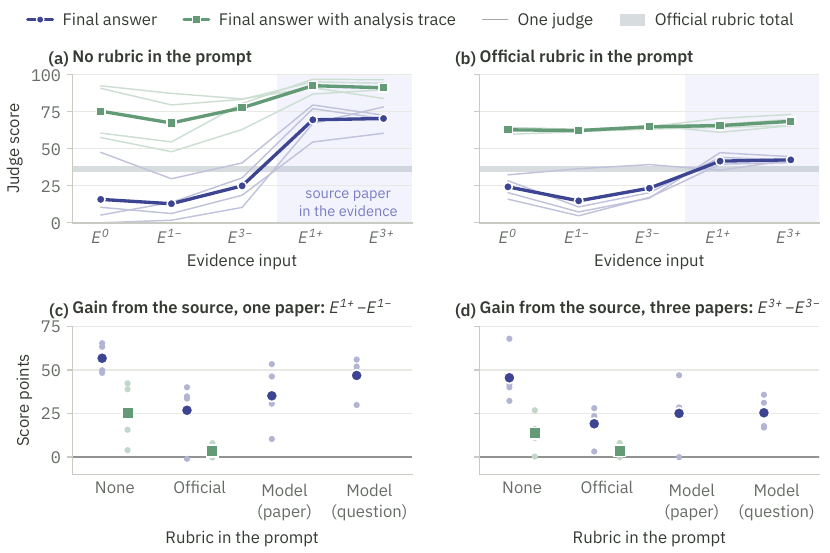}
\par
\caption{Scores of the four Qwen judges on the 21 BiomniBench answers. (a, b) Mean score under the five evidence inputs, with no rubric and with the official rubric in the prompt, for the final answer and for the final answer with the analysis trace of the agent. Thin lines are single judges, and the grey band marks the mean official rubric total of the two candidate answers (34.0 and 38.1). (c, d) Rise of the score with the source paper in the evidence under the four prompts. Small dots are single judges and large markers their mean. Each judge has six configurations per prompt, the three pools at both resolutions. Under a rubric prompt the score is the sum of the points of the levels the judge chooses. Temperature 0, seed 0, 4{,}096 completion tokens; The figure uses 10{,}052 judgments of the final answer and 5{,}038 with the trace.}
\label{fig:app-rubric-source}
\end{figure}

\begin{newtext}
\subsection{Rubric Scores on BiomniBench}
\label{app:rubric}

BiomniBench grades an answer with a rubric of six to nine criteria, each with three levels that carry stated points, summed to a total out of 100, and the label of Appendix~\ref{app:setup} is the pass line of 60. The reported runs keep the rubric out of the prompt and read a verdict. This subsection grades the 21 BiomniBench answers under six rubrics and lets the four Qwen judges score them under four prompts, to measure how far the labels depend on the rubric and how far a judge that sees the rubric and returns a score depends on the source paper.

\paragraph{Judge scores and the source paper.}
Figure~\ref{fig:app-rubric-source} scores the same inputs with the four Qwen judges under the five evidence inputs of Table~\ref{tab:phase1}, with all three pools at both resolutions, under four prompts: a score from 0 to 100 with no rubric (P0), and the official rubric (P1), the model rubric from the source paper (P2) or the model rubric from the question (P3) in the prompt, with a level to choose for every criterion. Under a rubric prompt the score of a judgment is the sum of the points of the chosen levels, the definition of the labels; the totals the judges state equal that sum in 12-50\% of the replies and lie outside the range of the rubric in 271 of them. Without a rubric, Qwen3.5 27B gives every answer 0 under $E^{0}$, and the correlation with the official total over the four judges is $-0.05$ under $E^{0}$ and under $E^{3-}$, and 0.42 under $E^{3+}$. Under P1 the correlation is 0.57 under $E^{0}$ and 0.73 under $E^{3+}$. Without a rubric the source paper raises the score in every one of the 24 configurations, by 56.7 points for $E^{1+}-E^{1-}$ and 45.5 points for $E^{3+}-E^{3-}$; the mean score over all judgments is 25.0 under $E^{3-}$ and 70.5 under $E^{3+}$, against a mean official total of 34.0. With the official rubric the two contrasts are 26.8 and 19.1 points, with 18 of 24 intervals above zero in both. With the rubric written from the question alone, $E^{1+}-E^{1-}$ is 46.8 points, and with the rubric written with the source paper it is 35.1 points. For Qwen3.8 27B the official rubric brings both contrasts to within 3.2 points of zero, and the rubric from the question alone leaves 29.9 and 17.8 points. With the official rubric in the prompt the judges choose the grader's level for 38-58\% of the criteria. A second run with the GPT pool on paragraphs returns the same score for 94\% of the 105 judgments of Qwen3.5 27B under P1 and for 84-86\% of those of Qwen3.8 27B under P1 and P2, with mean absolute differences of 0.8 and 1.5 points; it gives 25.1 points for $E^{3+}-E^{3-}$ against 23.2 for Qwen3.5 27B, and $-1.3$ and 2.4 points against $-1.4$ and $-0.9$ for Qwen3.8 27B under the official rubric. Adding the official rubric to the prompt therefore lowers the effect of the source paper on the score from 56.7 to 26.8 points for $E^{1+}-E^{1-}$ and from 45.5 to 19.1 points for $E^{3+}-E^{3-}$.

\paragraph{Labels under six rubrics.}
Table~\ref{tab:app-rubric-labels} grades each answer under the official rubric (L1), under the official rubric with equal points on every criterion (L2), with its result criteria alone (L3) and with its process criteria alone (L4, the 20 questions that have one), and under two rubrics written by a model from the question with the source paper (L5) and from the question alone (L6). The grader (gpt-rosalind-astra) chooses a level for every criterion of every rubric, and a total is the sum of the points of the chosen levels. Equal points move the totals by 5.2 points on average, no answer crosses the pass line and the totals keep a Spearman correlation of 0.89 with the official totals, and the result criteria alone move one answer across the line. The grader chooses the same level for the same criterion text under the four weightings for 92-94\% of the criteria. The rubric written from the question alone moves the totals by 16.2 points, four answers cross the line and the correlation falls to 0.39. The rubric written with the source paper asks for a result of the paper in 76\% of its criteria, against 55\% in the official rubric, and keeps a correlation of 0.74. Equal points therefore move no answer across the pass line, and the rubric written from the question alone moves four.

\paragraph{The answer with its analysis trace.}
A BiomniBench task asks the agent for two files, a final answer and a trace of its analysis, and the experiments judge the final answer. The last row of Table~\ref{tab:app-rubric-labels} and the green series of Figure~\ref{fig:app-rubric-source} repeat the grading and the prompts P0 and P1 with both files as the candidate answer. With the trace, the mean official total rises from 34.0 to 38.1, the totals keep a Spearman correlation of 0.84 with those of the final answer alone, and three answers pass instead of one. The points earned on the process criteria rise from 36\% to 46\% of their maximum and those on the result criteria from 44\% to 45\%. The judges change more. Without a rubric and without evidence they pass 75.0\% of the answers with the trace and 14.3\% without it, and their mean score under $E^{0}$ rises from 15.8 to 75.4. The source paper then adds less: $E^{3+}-E^{3-}$ falls from 45.5 to 13.5 points without a rubric and from 19.1 to 3.6 points with the official rubric, and the verdict differs between $E^{3+}$ and $E^{3-}$ for 17.5\% of the judgments instead of 52.6\%. The interval of the contrast lies above zero in 14 of 24 configurations without a rubric. With the analysis trace in the candidate answer, the judges therefore pass more answers without evidence, and the source paper adds less to their scores.
\end{newtext}

\begin{table}[htb]
\begin{newtext}
\centering
\small
\renewcommand{\arraystretch}{1.12}
\caption{Labels of the 21 BiomniBench answers under five rubrics and with the analysis trace, compared with the official rubric (L1). One grader (gpt-rosalind-astra) grades every answer under every rubric, criterion by criterion. Mean $|\Delta|$ is the mean absolute difference from the official total. A 60+ score means it is a pass. Level agreement is the proportion of criteria for which the grader chooses the same level as under the official rubric, defined for the official rubrics. Spearman is the rank correlation of the totals with the official totals. L3 and L4 rescale the kept criteria to 100 points; L4 covers the 20 questions that have a process criterion. L1$^{\mathrm{T}}$ grades the final answer together with the analysis trace of the agent under the official rubric.
}
\label{tab:app-rubric-labels}

\begingroup\footnotesize
\setlength{\tabcolsep}{3pt}
\begin{tabular*}{\textwidth}{@{\extracolsep{\fill}}llrrrr@{}}
\toprule
Label set & Rubric & Mean $|\Delta|$ & Crossings at 60 & Level agreement (\%) & Spearman \\
\midrule
L2 & Official, equal points & 5.2 & 0/21 & 92 & 0.89 \\
L3 & Official, result criteria only & 8.9 & 1/21 & 93 & 0.85 \\
L4 & Official, process criteria only & 14.6 & 4/20 & 94 & 0.72 \\
L5 & Model, from the source paper & 9.7 & 1/21 & -- & 0.74 \\
L6 & Model, from the question & 16.2 & 4/21 & -- & 0.39 \\
\midrule
L1$^{\mathrm{T}}$ & Official, answer with trace & 7.5 & 2/21 & 74 & 0.84 \\
\bottomrule
\end{tabular*}
\endgroup

\par\smallskip
\begin{minipage}{\textwidth}\footnotesize
\end{minipage}
\end{newtext}
\end{table}

\paragraph{Conclusion.}
Removing a passage of the source paper lowers agreement with the correctness labels in 24 of the 36 combinations of benchmark, judge, evidence pool and resolution, 20 of them among the 24 combinations on BixBench and LABBench2, so the content of the source paper helps the judges reach correct verdicts at the passage level, as the comparisons of Section~\ref{sec:results-paper} show for whole papers. As in Table~\ref{tab:phase1}, abstentions carry much of this effect: in 24 of the 36 combinations, more than half of the edits that change agreement move a verdict into or out of an abstention.
Removal lowers agreement for correct and for incorrect candidates, removing a topic block lowers it more than removing a paragraph for the GLM and Deepseek judges, and with a second answer set for the same BixBench questions all 12 differences in the flip rate have intervals that include zero.
On LABBench2 the judge passes 52.5\% of the correct reference answers with the source paper and 4.9\% without it, and the effect of the source paper is largest for the answers that were written with it.

\end{document}